\pdfoutput=1
\documentclass[10pt]{article}
\usepackage[preprint]{tmlr}
\usepackage{amsmath,amssymb,amsthm,booktabs,graphicx}
\usepackage{placeins}
\usepackage{algorithm}
\usepackage{algpseudocode}
\usepackage{xurl}
\usepackage[hidelinks]{hyperref}
\hypersetup{pdftitle={Matched Calendar Controls for State-Conditional Conformal Prediction in Periodic Time Series}, pdfauthor={Emanuele Nardone}}
\usepackage[capitalise,noabbrev]{cleveref}
\graphicspath{{figures/}{suppl_figure/}}
\newcommand{\NPerOriginChecks}{132}
\newcommand{\NRunsTotal}{363}
\newcommand{\NRunsCissn}{66}

\newcommand{\PrimaryRel}{-1.07}

\newcommand{\PrimaryOrigins}{206}

\newcommand{\PrimaryBlocks}{14.7}

\newcommand{\ExpCells}{13}
\newcommand{\ExpCellsBetter}{8}
\newcommand{\ExpMeanDelta}{0.0060}
\newcommand{\ExpWilcoxonP}{0.89}
\newcommand{\ExpMeanRel}{+0.12}
\newcommand{\ExpWilcoxonRelP}{0.84}
\newcommand{\ExpDeltaEttTwo}{0.0347}
\newcommand{\ExpDeltaExchange}{-0.0173}
\newcommand{\ExpDeltaWeather}{-0.0065}
\newcommand{\ExpDegenerate}{5}
\newcommand{\ExpReadCells}{8}
\newcommand{\ExpReadBetter}{0}
\newcommand{\ExpReadWorse}{2}
\newcommand{\ExpReadNamesWorse}{ETTh2 $H=24$, ETTh2 $H=192$}

\newcommand{\AllCells}{15}
\newcommand{\CovLowerCells}{15}
\newcommand{\NarrowerCells}{14}
\newcommand{\MaxDevLowerCells}{9}
\newcommand{\BinGapSmallerCells}{4}

\newcommand{\EclWorstBinCov}{0.695}
\newcommand{\EclWorstBinN}{1--15}
\newcommand{\EclWorstBinFlat}{0.696}

\newcommand{\PrimaryWidthRel}{-1.34}
\newcommand{\PrimaryCovCluster}{0.890}
\newcommand{\PrimaryCovFlat}{0.894}

\newcommand{\CovCellsGraded}{15}
\newcommand{\CovCellsInBand}{4}

\newcommand{\ScaledRelMean}{+2.41}
\newcommand{\ScaledCellsBetter}{4}
\newcommand{\CissnBestCells}{0}

\newcommand{\PointCells}{15}
\newcommand{\CissnOverDlinearMedian}{1.12}
\newcommand{\CissnOverDlinearMin}{0.95}
\newcommand{\CissnOverDlinearMax}{1.55}
\newcommand{\CissnBeatsDlinearCells}{3}
\newcommand{\CissnDlinearCells}{15}
\newcommand{\EclMseCissnLong}{0.274}
\newcommand{\EclMseDlinearLong}{0.217}
\newcommand{\EclMsePatchtstLong}{0.194}

\newcommand{\EclCissnOverDlinearLong}{1.26}
\newcommand{\EclCissnOverPatchtstLong}{1.41}

\newcommand{\EclCissnOverDlinearShort}{1.27}
\newcommand{\EclCissnOverPatchtstShort}{1.55}
\newcommand{\HybridSeedsBetter}{0}
\newcommand{\HybridMeanRatio}{+2.19}
\newcommand{\HybridWorstFeature}{+169}
\newcommand{\HybridMaxDrift}{$1.1\times 10^{-6}$}
\newcommand{\RankCissnCentered}{52--55}
\newcommand{\RankHybridCentered}{152--153}
\newcommand{\RankTrueCentered}{189}

\newcommand{\AblationVarRatio}{0.09}
\newcommand{\SelScaleWins}{1/3}
\newcommand{\SelScaleSpread}{0.8}
\newcommand{\SelHybridAnchored}{-3.69}
\newcommand{\SelHybridAnchoredSeeds}{3/3}
\newcommand{\SelHybridLegacy}{-1.29}

\newcommand{\SelHybridAnchoredRevin}{-0.17}

\newcommand{\SelValMseEttTwoRevin}{1.153}
\newcommand{\SelValMseEttTwoPlain}{5.685}
\newcommand{\SelCovEttTwoRevin}{0.921}
\newcommand{\SelCovEttTwoPlain}{0.859}
\newcommand{\SelValMseWeatherRevin}{0.637}
\newcommand{\SelValMseWeatherPlain}{0.684}
\newcommand{\SelCovWeatherRevin}{0.907}
\newcommand{\SelCovWeatherPlain}{0.878}
\newcommand{\CissnTrailsDlinearCells}{12}
\newcommand{\DevRelBest}{-4.7}
\newcommand{\DevRelWorst}{-2.7}

\newcommand{\DiagScalarRel}{+0.5}

\newcommand{\DiagPerCellRel}{-6.4}

\newcommand{\DiagPerSampleShare}{0.7}
\newcommand{\DiagPerCellShare}{19.0}
\newcommand{\SolarOneRel}{-23.1}

\newcommand{\SolarTwoRel}{-25.3}

\newcommand{\SolarBlocks}{29.1}

\newcommand{\SolarCovFlat}{0.856}

\newcommand{\SolarCovCluster}{0.838}

\newcommand{\SolarCovScaled}{0.842}

\newcommand{\SolarWidthRel}{-18.5}

\newcommand{\SolarPhaseMin}{-30.4}
\newcommand{\SolarPhaseMax}{-19.5}
\newcommand{\SolarPhaseBetter}{6/6}
\newcommand{\AciCells}{17}
\newcommand{\AciCellsBetter}{14}

\newcommand{\AciEclRel}{-6.1}

\newcommand{\AciSolarRel}{-1.7}

\newcommand{\AciEclCovFlat}{0.894}
\newcommand{\AciEclCovAci}{0.918}

\newcommand{\AciWeatherMin}{-3.2}
\newcommand{\AciWeatherMax}{+35.5}

\newcommand{\AciUnclippedWeatherShortRel}{+29.9}

\newcommand{\AciClippedWeatherLongLowPct}{5.3}

\newcommand{\AciUnclippedWeatherSevenRel}{+94.6}
\newcommand{\AciClippedWeatherSevenCov}{0.799}

\newcommand{\AciClippedEttTwoLongRel}{-5.2}
\newcommand{\AciUnclippedEttTwoLongRel}{+1.5}

\newcommand{\AciMaxDrift}{$2.1\times 10^{-7}$}

\newcommand{\NRerun}{12}

\newcommand{\FollowupEttTwoShortFlatFullRelFlat}{+23.6}

\newcommand{\FollowupEttTwoShortStateCov}{0.899}

\newcommand{\FollowupEttTwoShortPhaseCoarseCov}{0.911}

\newcommand{\FollowupEttTwoShortVsPhaseRel}{-7.71}

\newcommand{\FollowupEttTwoShortVsPhaseCoarseRel}{-1.95}

\newcommand{\FollowupEttTwoShortProfileCorr}{0.30}

\newcommand{\FollowupEttTwoLongVsPhaseCoarseRel}{-5.20}

\newcommand{\FollowupEttTwoLongProfileCorr}{0.39}

\newcommand{\FollowupExchangeLongBlocks}{3.5}

\newcommand{\FollowupWeatherShortVsPhaseCoarseRel}{+1.24}

\newcommand{\FollowupWeatherLongPhaseCov}{0.949}

\newcommand{\FollowupWeatherLongPhaseRelFlat}{+8.58}

\newcommand{\FollowupWeatherLongVsPhaseCoarseRel}{+1.54}

\newcommand{\FollowupWeatherLongFirstStepResidNmi}{0.019}

\newcommand{\FollowupWeatherLongMeanStepResidNmi}{0.011}

\newcommand{\ClusterEclShortOrigins}{225}

\newcommand{\ClusterEclShortGainCorr}{+0.642}

\newcommand{\ClusterEclLongOrigins}{215}

\newcommand{\ClusterEclLongFlatFullCov}{0.891}

\newcommand{\ClusterEclLongFlatFullWinkler}{2.281}

\newcommand{\ClusterEclLongFlatFullRelFlat}{-4.79}
\newcommand{\ClusterEclLongFlatFullWidthRelFlat}{-6.22}
\newcommand{\ClusterEclLongPhaseCov}{0.870}

\newcommand{\ClusterEclLongPhaseMiss}{0.773}

\newcommand{\ClusterEclLongStateCov}{0.888}

\newcommand{\ClusterEclLongStateMiss}{0.723}

\newcommand{\ClusterEclLongAciRelFlat}{-2.73}

\newcommand{\ClusterEclLongPhaseCoarseCov}{0.882}

\newcommand{\ClusterEclLongPhaseCoarseMiss}{0.734}

\newcommand{\ClusterEclLongVsFlatPairedRel}{-0.78}

\newcommand{\ClusterEclLongVsFlatFullRel}{+4.21}
\newcommand{\ClusterEclLongVsFlatFullLo}{+2.81}
\newcommand{\ClusterEclLongVsFlatFullHi}{+5.76}

\newcommand{\ClusterEclLongVsPhaseRel}{+1.01}

\newcommand{\ClusterEclLongVsPhaseCoarseRel}{+0.99}

\newcommand{\ClusterEclLongNestedRel}{+1.13}

\newcommand{\ClusterEclLongScaleRange}{0.86}

\newcommand{\ClusterEclLongGainCorr}{+0.536}

\newcommand{\ClusterEclLongMFourBlocks}{3.6}
\newcommand{\ClusterEclLongMFourLo}{-1.36}
\newcommand{\ClusterEclLongMFourHi}{+0.13}
\newcommand{\ClusterEclLongMFourRatioLo}{-1.42}
\newcommand{\ClusterEclLongMFourRatioHi}{+0.13}

\newcommand{\ClusterSolarShortGainCorr}{+0.756}

\newcommand{\ClusterSolarShortPatchtstFlatPairedCov}{0.876}

\newcommand{\ClusterSolarShortPatchtstPhaseCov}{0.890}

\newcommand{\ClusterSolarShortPatchtstPhaseRelFlat}{-40.0}
\newcommand{\ClusterSolarShortPatchtstPhaseWidthRelFlat}{-17.6}

\newcommand{\ClusterSolarLongFlatPairedWidth}{1.544}

\newcommand{\ClusterSolarLongFlatFullRelFlat}{-0.12}

\newcommand{\ClusterSolarLongPhaseCov}{0.836}
\newcommand{\ClusterSolarLongPhaseWidth}{1.275}

\newcommand{\ClusterSolarLongPhaseMiss}{0.741}
\newcommand{\ClusterSolarLongPhaseRelFlat}{-35.1}

\newcommand{\ClusterSolarLongStateCov}{0.838}
\newcommand{\ClusterSolarLongStateWidth}{1.259}

\newcommand{\ClusterSolarLongStateMiss}{1.133}
\newcommand{\ClusterSolarLongStateRelFlat}{-23.1}

\newcommand{\ClusterSolarLongPhaseCoarseCov}{0.834}

\newcommand{\ClusterSolarLongPhaseCoarseRelFlat}{-26.9}

\newcommand{\ClusterSolarLongPhaseCoarseStateCov}{0.824}

\newcommand{\ClusterSolarLongFlatScaledRelFlat}{-0.13}

\newcommand{\ClusterSolarLongVsPhaseRel}{+18.6}

\newcommand{\ClusterSolarLongVsPhaseCoarseRel}{+5.24}

\newcommand{\ClusterSolarLongNestedRel}{-3.81}

\newcommand{\ClusterSolarLongClusterPhaseNmiThree}{0.417}
\newcommand{\ClusterSolarLongScaleRange}{1.00 to 1.02}

\newcommand{\ClusterSolarLongClusterResidNmi}{0.026}

\newcommand{\ClusterSolarLongGainCorr}{+0.616}

\newcommand{\ClusterSolarLongPhaseAlphaZeroFiveCov}{0.899}
\newcommand{\ClusterSolarLongPhaseAlphaZeroFiveWidth}{1.539}
\newcommand{\ClusterSolarLongPhaseAlphaZeroFiveWinkler}{2.360}

\newcommand{\ClusterSolarLongStateAlphaZeroFiveWinkler}{2.969}

\newcommand{\ClusterSolarLongPhaseCoarseAlphaZeroFiveWinkler}{2.796}

\newcommand{\ClusterSolarLongPatchtstFlatPairedCov}{0.847}

\newcommand{\ClusterSolarLongPatchtstPhaseCov}{0.873}

\newcommand{\ClusterSolarLongPatchtstPhaseRelFlat}{-43.5}
\newcommand{\ClusterSolarLongPatchtstPhaseWidthRelFlat}{-19.5}

\newcommand{\ClusterCalendarFallbacks}{0}
\newcommand{\ClusterReproScoreDrift}{$1.9\times 10^{-5}$}
\newcommand{\ClusterReproCoverageDrift}{$1.2\times 10^{-4}$}
\newcommand{\ClusterEclLongReproOrigins}{9}
\newcommand{\ClusterEclShortReproOrigins}{10}

\newcommand{\OriginEclThirdOne}{-0.18}
\newcommand{\OriginEclThirdTwo}{-0.58}
\newcommand{\OriginEclThirdThree}{-2.46}
\newcommand{\OriginSolarThirdOne}{-26.4}
\newcommand{\OriginSolarThirdTwo}{-20.1}
\newcommand{\OriginSolarThirdThree}{-22.8}

\newcommand{\PhaseSixEclPrimaryMFourBlocks}{3.7}
\newcommand{\PhaseSixEclPrimaryMFourLo}{-1.61}
\newcommand{\PhaseSixEclPrimaryMFourHi}{-0.22}
\newcommand{\PhaseSixEclPrimaryMFourRatioLo}{-1.69}
\newcommand{\PhaseSixEclPrimaryMFourRatioHi}{-0.21}
\newcommand{\PhaseSixEclPrimaryRel}{-1.07}

\newcommand{\PhaseSixSolarEOneMFourBlocks}{7.6}

\newcommand{\PhaseSixSolarEOneMFourRatioLo}{-23.8}
\newcommand{\PhaseSixSolarEOneMFourRatioHi}{-21.3}
\newcommand{\PhaseSixSolarEOneRel}{-23.1}

\newcommand{\PhaseSixSolarETwoMFourRatioLo}{-26.6}
\newcommand{\PhaseSixSolarETwoMFourRatioHi}{-23.0}
\newcommand{\PhaseSixSolarETwoRel}{-25.3}

\newcommand{\FollowupTotalCells}{18}
\newcommand{\StableCellsCount}{14}

\newcommand{\StableCellsCoarseCiPos}{13}
\newcommand{\StableCoarseMinRel}{+0.71}
\newcommand{\StableCoarseMaxRel}{+10.2}
\newcommand{\StableMinProfileCorr}{0.85}
\newcommand{\UnstableMaxProfileCorr}{0.39}
\newcommand{\StableAllAlphaTotal}{42}
\newcommand{\StableAllAlphaCoarseWins}{42}

\newcommand{\SolarCondCoarseAmiMin}{0.068}
\newcommand{\SolarCondCoarseAmiMax}{0.155}
\newcommand{\WeatherCondCoarseAmiMin}{0.018}
\newcommand{\WeatherCondCoarseAmiMax}{0.019}

\newcommand{\SolarFirstStepResidNmiMin}{0.230}
\newcommand{\SolarFirstStepResidNmiMax}{0.333}

\newcommand{\SolarBaselineRuns}{12}
\newcommand{\SolarBaselineSeeds}{3}
\newcommand{\SolarBaselineNominalCoverage}{0.90}

\newtheorem{proposition}{Proposition}
\newcommand{\rel}[1]{$#1\%$}
\title{Matched Calendar Controls for State-Conditional Conformal Prediction in Periodic Time Series}
\author{\name Emanuele Nardone \email emanuele.nardone@uef.fi \\
        \addr Department of Physics and Mathematics, University of Eastern Finland (UEF), Joensuu, Finland}
\begin{document}
\maketitle
\begin{abstract}
Forecast errors often vary with time of day, so a learned state can improve prediction intervals simply by encoding the daily cycle. This study tests whether grouping forecasts by learned state yields lower Winkler scores than grouping them into the same number of calendar bins. Experiments compare calibrators for the Conformal Interval State-Space Network (CISSN) on identical forecast errors across six public datasets. Matched calendar bins scored lower in all \StableCellsCount{} settings where daily error profiles stayed stable across the two calibration halves. Those settings spanned three series and included DLinear and PatchTST-lite forecasts. These findings are descriptive because the stability threshold followed inspection of the comparisons and the evaluation reused test splits. State clusters were also evaluated against flat conformal intervals of constant width for each lead and channel. At horizon $H=336$ and nominal coverage $0.90$, relative score changes were \rel{\PrimaryRel} for Electricity Consuming Load (ECL) forecasts issued at the same hour each day and \rel{\SolarOneRel} for solar power (Solar) forecasts. Coverage fell from \PrimaryCovFlat{} to \PrimaryCovCluster{} on ECL and from \SolarCovFlat{} to \SolarCovCluster{} on Solar. For ECL forecasts issued across all hours at $H=336$, flat calibration over both calibration halves gave the lowest score. A quantile regret decomposition explains how encoding calendar phase alone can beat flat calibration.
\end{abstract}

\section{Introduction}
\label{sec:intro}

Two solar power forecasts with the same lead time may call for different interval widths. Errors are small at night and larger around sunrise, yet a constant-width interval must cover both distributions even though the target time is known when the forecast is issued.

Split conformal prediction (CP) calibrates a fixed point forecaster using empirical quantiles of held-out residuals \citep{vovk2005algorithmic,lei2018distribution}. Under exchangeability, the standard conformal rank guarantees marginal coverage of at least $1-\alpha$, where $\alpha\in(0,1)$ is the target miscoverage rate. Constant half-widths across forecast origins for each lead time and channel define \emph{flat CP}.

Adaptive calibration lets interval width depend on a local scale estimate \citep{papadopoulos2002inductive,lei2018distribution}, a discrete group \citep{vovk2005algorithmic}, or a learned representation \citep{auer2023conformal,chen2024ctssf,neglia2026rescp}. The Winkler score adds a miss penalty to the interval width \citep{winkler1972decision}. On a periodic series, a learned state can lower this score simply by separating night from day. Two questions guide this evaluation: whether clusters of learned states improve on calendar bins with the same group count, and whether those clusters distinguish forecasts with different error magnitudes at the same time of day.

To address both questions, the experiments evaluate the Conformal Interval State-Space Network (CISSN), a recurrent forecaster whose five-dimensional state includes a rotation initialized to the series period. CISSN applies reversible instance normalization (RevIN) to standardize each input window and reverse the transform on its forecasts \citep{kim2022reversible}. Final states are partitioned via Euclidean K-means (starting at $K=5$) to estimate a conformal quantile per cluster.

The analysis rests on the quantile-score regret identity \citep{gneiting2007strictly,ehm2016quantiles}. Suppose that, given the calendar phase, the cluster label carries no further information about error magnitude. At population quantiles, clusters still beat flat CP whenever the gain from knowing the phase exceeds the loss from approximating it with a cluster. \Cref{prop:winkler} states this decomposition for symmetric intervals and residual distributions with point masses.

The evaluation spans six public datasets (\cref{sec:protocol}). In the calendar comparisons, forecast errors stay fixed while state clusters compete against exact calendar phase and equal-cardinality calendar bins (\cref{alg:calibration}). Matched bins gave lower Winkler scores in all \StableCellsCount{} settings where daily error profiles recurred across calibration halves, including DLinear and PatchTST-lite residuals paired with CISSN clusters. These results remain descriptive because the comparisons reuse test splits and set the stability threshold post hoc. This study makes three contributions. First, it defines a matched-control protocol that fixes the point forecaster, quantile sample, and group count (\cref{sec:protocol,alg:calibration}). Second, it gives a population Winkler regret identity that splits state gains into phase recovery and approximation loss (\cref{prop:winkler}). Third, it provides descriptive evidence across three series and three forecaster families on when calendar bins beat learned clusters, and shows how calibration period and delayed-feedback updates shift rankings (\cref{sec:results,sec:discussion}).

\section{Related work}
\label{sec:related}

Split conformal prediction calibrates a fixed predictor on held-out scores \citep{vovk2005algorithmic,lei2018distribution,angelopoulos2023gentle}. Normalizing those scores by a local scale estimate allows interval widths to vary across inputs \citep{papadopoulos2002inductive,lei2018distribution}. Conformalized quantile regression adjusts two predicted quantile boundaries with a conformal margin \citep{romano2019conformalized}. Mondrian CP calibrates a separate quantile within each group \citep{vovk2005algorithmic}. Normalized scores test state-dependent scales, whereas Mondrian CP varies the partition while keeping the quantile rule fixed. The limits of distribution-free conditional coverage motivate reporting within-group coverage as a diagnostic \citep{barber2021limits}.

Localized conformal methods select or weight calibration residuals using similarity between inputs \citep{guan2023localized}. Time-series variants define that similarity with encoded lookback windows or perturbed latent states \citep{auer2023conformal,chen2024ctssf}. Other methods condition on past errors through kernel quantile regression or a recurrent reservoir \citep{lee2025kowcpi,neglia2026rescp}. In a periodic series, similar windows may simply occur at similar times of day. Calendar phase controls for this source of similarity while holding the forecaster and calibration errors fixed.

Overlapping forecasts share targets, and their errors become available only as those targets are observed. \citet{barber2023beyond} bound coverage loss under non-exchangeability with weighted quantiles. Sequential methods can use outcomes as they become available. Adaptive conformal inference (ACI) adjusts the miscoverage parameter \citep{gibbs2021adaptive}, while EnbPI updates ensemble residuals and SPCI forecasts residual quantiles \citep{xu2021conformal,xu2023sequential}. The ACI comparison accounts for the time required to observe the targets of a multi-step forecast. The intervals studied here target marginal coverage for each horizon and channel. Methods for joint trajectory coverage address a different prediction target \citep{stankeviciute2021conformal,sun2024copula}.

\section{Forecaster and conformal calibration}
\label{sec:method}

\label{sec:forecaster}
Let $z_t\in\mathbb{R}^D$ be a $D$-channel time series. Each forecast origin $t$ pairs a lookback window $x_t=z_{t-L+1:t}\in\mathbb{R}^{L\times D}$ ($L=96$) with a multi-step target $y_t=z_{t+1:t+H}\in\mathbb{R}^{H\times D}$ at horizon $H$.

A fixed point forecaster produces $\hat y_t$ with absolute residuals $r_t=|y_t-\hat y_t|$. Point accuracy is measured by mean squared error (MSE) and mean absolute error (MAE). Each horizon--channel cell $(h,d)$ receives a symmetric prediction interval $\hat y_{t,h,d}\pm q_{t,h,d}$ with target marginal coverage $1-\alpha$. The default is $\alpha=0.1$. Intervals are scored by the mean cellwise Winkler score $S_\alpha([l,u],y)=(u-l)+\frac{2}{\alpha}[(l-y)_++(y-u)_+]$ \citep{winkler1972decision}, where $(v)_+=\max(v,0)$. A miss adds a penalty proportional to the distance from the nearer boundary. Narrower intervals can score better even if they miss more targets, provided the reduction in width exceeds the increase in miss cost. Width and coverage are reported alongside the score to distinguish these effects.

CISSN is trained to produce point forecasts from its final state, and that same state then groups forecast windows. Evaluating that state tests whether a representation trained for point accuracy also distinguishes forecasts by error magnitude.

CISSN maps each lookback step $x_{t,k}\in\mathbb{R}^D$ through a linear layer ($D\to 64$), layer normalization (LayerNorm), Gaussian error linear unit (GELU) activation, and dropout ($0.05$) to $u_k\in\mathbb{R}^{64}$. Starting from $s_0=0$, it updates a five-dimensional state $s_k\in\mathbb{R}^5$ via
\begin{equation}
\tilde s_k = A s_{k-1} + B u_k + b_{\mathrm{in}},\qquad
s_k = \tilde s_k + \kappa\tanh\!\bigl(f([\tilde s_k; u_k])\bigr),\qquad
A = \operatorname{blkdiag}\!\bigl(a_L,\, a_T,\, \gamma_{\mathrm{rot}} R(-\omega),\, a_R\bigr),
\label{eq:cissn}
\end{equation}
where $B\in\mathbb{R}^{5\times 64}$ and $b_{\mathrm{in}}\in\mathbb{R}^5$ parameterize the linear innovation, and $f$ is a two-layer, spectrally normalized width-64 GELU multilayer perceptron (MLP) without dropout. The learned scale $\kappa>0$ starts near $0.01$ via $\operatorname{softplus}(-4.6)$. The $2\times 2$ rotation matrix $R(\omega)=\bigl(\begin{smallmatrix}\cos\omega & -\sin\omega\\ \sin\omega & \cos\omega\end{smallmatrix}\bigr)$ acts on a two-dimensional seasonal block whose learnable frequency $\omega$ starts at $2\pi/T$ for dataset period $T$. Sigmoid bounds restrict the scalar decays $(a_L,a_T,\gamma_{\mathrm{rot}},a_R)$ to $(0.85,1)$, $(0.70,0.95)$, $(0.80,1)$, and $(0,0.40)$. The forecast head maps the final state $s=s_L$ to $\hat y=Ws+b+\beta_{\mathrm{ref}} m(s)$, with $W\in\mathbb{R}^{(HD)\times 5}$ (reshaped to $\mathbb{R}^{H\times D}$) and $b\in\mathbb{R}^{H\times D}$. Here $m$ is a 32-unit GELU residual MLP with dropout $0.05$ and initial scale $\beta_{\mathrm{ref}}=0.1$. Training minimizes MSE plus an off-diagonal state-correlation penalty ($\lambda_{\mathrm{cov}}=1$) and a temporal smoothness penalty ($\lambda_{\mathrm{temp}}=0.5$) (\cref{app:model}).

CISSN applies RevIN \citep{kim2022reversible} to standardize each channel $d$ by window mean $\mu_{t,d}$ and population standard deviation $\sigma_{t,d}=\sqrt{\operatorname{Var}_\tau(x_{t,\tau,d})+\varepsilon}$ ($\varepsilon=10^{-5}$). It then applies shared affine parameters $(\gamma_d,\beta_d)$ across origins and inverts the transform on $\hat y_t$. Encoder inputs are thus invariant to window level and nearly invariant to scale when window variance dominates $\varepsilon$, while denormalization restores window scale to forecast errors.

\subsection{Interval calibrators}
\label{sec:calibrators}
For each lead and channel, intervals center at $\hat y_{t,h,d}$ with half-widths estimated from past absolute errors (\cref{alg:calibration}). Calibration uses the final 20\% of training rows ($N_{\mathrm{cal}}$ windows), split chronologically at $\lfloor N_{\mathrm{cal}}/2\rfloor$ into a \emph{conditioning half} $\mathcal{D}_{\mathrm{fit}}$ and a \emph{quantile half} $\mathcal{D}_{\mathrm{q}}$ ($n=\lceil N_{\mathrm{cal}}/2\rceil$). Adjacent windows across the split can share up to $H-1$ target steps and $L-1=95$ lookback steps. Every split calibrator takes the empirical order statistic at rank $k=\min(\lceil(n_g+1)(1-\alpha)\rceil,\, n_g)$ over $n_g$ eligible windows for $\alpha\in\{0.05,0.10,0.20\}$. Capping $k$ at $n_g$ would forfeit finite-sample guarantees when $n_g < 1/\alpha - 1$. Here, active groups require $n_g \ge m = \max(5,\lceil 1/\alpha\rceil)$, so the cap never activates for split calibrators, though window overlap and temporal drift still break exchangeability.

Three flat baselines share identical residuals: \emph{Flat paired} pools $\mathcal{D}_{\mathrm{q}}$ per cell; \emph{Flat full} pools all $N_{\mathrm{cal}}$ windows; and \emph{Flat scaled} multiplies Flat paired half-widths by a global factor $\rho\in\{0.80,0.82,\dots,1.20\}$ that minimizes Winkler score on $\mathcal{D}_{\mathrm{fit}}$ (breaking ties toward $1.00$).

\emph{Cluster state-conditional conformal prediction} (cluster SCCP, labeled \emph{State} in tables) standardizes $s_L$ on $\mathcal{D}_{\mathrm{fit}}$ and fits Euclidean K-means from $K=5$ downward until every cluster holds at least ten conditioning windows. This yields $G\le K=5$ clusters reused across all $\alpha$. Each $\mathcal{D}_{\mathrm{q}}$ or test window receives a label solely from its lookback state, and clusters with fewer than $m=\max(5,\lceil 1/\alpha\rceil)$ windows in $\mathcal{D}_{\mathrm{q}}$ fall back to Flat paired. \emph{State-scaled CP} fits slope-only ridge regression (penalty $10^{-3}$) on $\mathcal{D}_{\mathrm{fit}}$ for $\log\sigma(s)$, flooring residuals at the first positive percentile and bounding $\sigma(s)\ge 10^{-3}$. It then calibrates $r/\sigma(s)$ on $\mathcal{D}_{\mathrm{q}}$ using either one scalar per origin or one scale per cell (evaluated on Solar and ETTh1).

Calendar controls group origins by the first target step's seasonal phase $p\in\{0,\dots,T-1\}$: hours ($T=24$), 10-minute slots ($T=144$, indexed by observation order on Solar), or weekdays on Exchange ($T=7$). \emph{Phase} keeps all $T$ slots, whereas \emph{Coarse phase} matches cluster SCCP's group count $G$ via bins $\lfloor pG/T\rfloor$ (differing in size by at most one slot). Any calendar group with fewer than $m$ windows in $\mathcal{D}_{\mathrm{q}}$ falls back to Flat paired. \emph{Phase+State} and \emph{Coarse phase+State} cross each calendar partition with the fixed cluster labels. If a crossed group has fewer than $m$ windows in $\mathcal{D}_{\mathrm{q}}$, it uses its parent calendar quantile, which falls back to Flat paired if the parent group also has fewer than $m$ windows.

All split calibrators are fixed before the test period. Delayed-feedback \emph{ACI} \citep{gibbs2021adaptive} also updates each cell using resolved prior test forecasts ($t_i+H\le t_j$) with $\eta=0.005$ and $\alpha_0=\alpha$ (\cref{alg:calibration}). ECL results use the unclipped update because they were scored before clipping was added and were not rescored (\cref{tab:aci}); Solar and the remaining series clip $\alpha_t$ to $[0,1]$. Setting $\eta=0$ recovers Flat paired.

\begin{algorithm}[t]
\caption{Matched-control conformal calibration and delayed-feedback ACI}
\label{alg:calibration}
\small
\begin{algorithmic}[1]
\Require Chronological calibration halves $\mathcal{D}_{\mathrm{fit}}$ and $\mathcal{D}_{\mathrm{q}}$ ($n=\lceil N_{\mathrm{cal}}/2\rceil$), states $s_L$, residuals $r=|y-\hat y|$, seasonal period $T$, miscoverage $\alpha\in(0,1)$, minimum group count $m=\max(5,\lceil 1/\alpha\rceil)$.
\State \textbf{Quantile rule:} For group residuals $R_g$ of size $n_g$, let $Q_\alpha(R_g)$ be the $k$-th order statistic with $k=\min(\lceil(n_g+1)(1-\alpha)\rceil,\, n_g)$. Compute $q^{\mathrm{flat}}=Q_\alpha(R_{\mathcal{D}_{\mathrm{q}}})$ (\emph{Flat paired}) and $q^{\mathrm{full}}=Q_\alpha(R_{\mathcal{D}_{\mathrm{fit}}\cup\mathcal{D}_{\mathrm{q}}})$ (\emph{Flat full}).
\State \textbf{Cluster SCCP:} Standardize $s_L$ on $\mathcal{D}_{\mathrm{fit}}$ and fit Euclidean K-means starting at $K=5$, decrementing $K$ until every cluster has $\ge 10$ windows in $\mathcal{D}_{\mathrm{fit}}$ to obtain $G\le 5$ clusters. For cluster $c\in\{0,\dots,G-1\}$ on $\mathcal{D}_{\mathrm{q}}$, set $q^{\mathrm{state}}_c = Q_\alpha(R_{\mathcal{D}_{\mathrm{q},c}})$ if $|\mathcal{D}_{\mathrm{q},c}|\ge m$, else $q^{\mathrm{flat}}$.
\State \textbf{Matched calendar controls:} Map first-target phase $p\in\{0,\dots,T-1\}$ to $b(p)=p$ (\emph{Phase}, $T$ bins) or $b(p)=\lfloor pG/T\rfloor$ (\emph{Coarse phase}, $G$ bins). For bin $b$, set $q^{\mathrm{cal}}_b = Q_\alpha(R_{\mathcal{D}_{\mathrm{q},b}})$ if $|\mathcal{D}_{\mathrm{q},b}|\ge m$, else $q^{\mathrm{flat}}$.
\State \textbf{Crossed partitions:} For $(b,c)$, set $q^{\mathrm{cross}}_{b,c} = Q_\alpha(R_{\mathcal{D}_{\mathrm{q},b,c}})$ if $|\mathcal{D}_{\mathrm{q},b,c}|\ge m$, else $q^{\mathrm{cal}}_b$ (nested fallback).
\State \textbf{Delayed-feedback ACI:} Initialize $\alpha_{h,d}=\alpha$ per cell $(h,d)$ and sort $\mathcal{D}_{\mathrm{q}}$ residuals $r_{(1),h,d}\le\dots\le r_{(n),h,d}$. At test origin $t_j$:
\For{each prior origin $t_i$ with $t_i+H \le t_j$ not yet processed}
    \State $\alpha_{h,d} \leftarrow \alpha_{h,d} + \eta(\alpha - \mathbf{1}[r_{t_i,h,d} > q^{\mathrm{ACI}}_{t_i,h,d}])$ \quad (clip to $[0,1]$ for clipped ACI; $\eta=0.005$)
\EndFor
\State With $k=\lceil(n+1)(1-\alpha_{h,d})\rceil$, set $q^{\mathrm{ACI}}_{t_j,h,d}=0$ if $k\le 0$, $r_{(n),h,d}$ if $k>n$, else $r_{(k),h,d}$ ($1\le k\le n$).
\end{algorithmic}
\end{algorithm}

\subsection{Winkler regret for state and calendar partitions}
\label{sec:theory}
For a symmetric interval $\hat Y\pm q$ ($q\ge 0$) and absolute residual $R=|Y-\hat Y|\ge 0$, write $S_\alpha(q,R)=2q+\frac{2}{\alpha}(R-q)_+$. With the $(1-\alpha)$-pinball loss $\rho_{1-\alpha}(e)=(1-\alpha)e_++\alpha(-e)_+$, direct algebra gives $S_\alpha(q,R)=\frac{2}{\alpha}\rho_{1-\alpha}(R-q)+2R$. The width-independent offset $2R$ cancels in every score difference. \Cref{prop:winkler} states the standard quantile-score regret identity \citep{gneiting2007strictly,ehm2016quantiles} in a form that allows point masses and compares calendar and state partitions.

\begin{proposition}[Winkler regret identity for matched partitions]
\label{prop:winkler}
Let $R\ge 0$ satisfy $\mathbb{E}[R]<\infty$, $\alpha\in(0,1)$, and let $P$ and $C$ be random variables on the same probability space. For any sub-$\sigma$-algebra $\mathcal{G}$, let $F_{R\mid\mathcal{G}}$ be a regular conditional cumulative distribution function (CDF) with lower quantile $q^\star(\mathcal{G}):=\inf\{u\ge 0:F_{R\mid\mathcal{G}}(u)\ge 1-\alpha\}$. For every $\mathcal{G}$-measurable $q\ge 0$ with $\mathbb{E}[q]<\infty$,
\begin{equation}
\mathbb{E}\bigl[S_\alpha(q,R)-S_\alpha(q^\star(\mathcal{G}),R)\bigr]
= \frac{2}{\alpha}\,\mathbb{E}\!\left[\int_{q^\star(\mathcal{G})}^{q}
\bigl(F_{R\mid\mathcal{G}}(u)-(1-\alpha)\bigr)\,du\right] \ge 0.
\label{eq:regret}
\end{equation}
Write $q^\star(P)$, $q^\star(C)$, and $q^\star(P,C)$ for the quantiles conditional on the corresponding variables. Define $q^{\mathrm{flat}}:=q^\star(\{\emptyset,\Omega\})$ and the non-negative population regrets $\Delta_{\mathrm{cal}}:=\mathbb{E}[S_\alpha(q^{\mathrm{flat}},R)-S_\alpha(q^\star(P),R)]$, $\Delta_{C\mid P}:=\mathbb{E}[S_\alpha(q^\star(P),R)-S_\alpha(q^\star(P,C),R)]$, and $\Delta_{P\mid C}:=\mathbb{E}[S_\alpha(q^\star(C),R)-S_\alpha(q^\star(P,C),R)]$. Then
\begin{align}
\mathbb{E}\bigl[S_\alpha(q^{\mathrm{flat}},R)-S_\alpha(q^\star(C),R)\bigr]
&= \Delta_{\mathrm{cal}} - \Delta_{P\mid C} + \Delta_{C\mid P}, \nonumber\\
\mathbb{E}\bigl[S_\alpha(q^\star(C),R)-S_\alpha(q^\star(P),R)\bigr]
&= \Delta_{P\mid C} - \Delta_{C\mid P}.
\label{eq:decomp}
\end{align}
\end{proposition}

\emph{Proof sketch.} The identity $S_\alpha(b,r)-S_\alpha(a,r)=\frac{2}{\alpha}\int_a^b(\mathbf{1}\{r\le u\}-(1-\alpha))\,du$ holds pointwise, so the resulting regret identity also applies to Solar's nighttime point mass at $R=0$. Conditional Fubini gives \cref{eq:regret}. Applying \cref{eq:regret} to the nested $\sigma$-algebras $\{\emptyset,\Omega\}\subset\sigma(P)\subset\sigma(P,C)$ and $\sigma(C)\subset\sigma(P,C)$ proves non-negativity and yields \cref{eq:decomp} (full proof in \cref{app:proof_prop1}).

Consider a cluster that spans several hours around sunrise. If the error quantile changes across those hours, a single cluster width loses some of the benefit of knowing the hour. Conversely, if the quantile varies across clusters at the same hour, the cluster label can help refine the width. The second line of \cref{eq:decomp} gives the score cost of discarding each source of information in turn.

When $R\perp C\mid P$, the state regret $\Delta_{C\mid P}$ is zero. At population quantiles, a phase proxy $C$ improves on flat CP whenever $\Delta_{P\mid C}<\Delta_{\mathrm{cal}}$. Its excess score relative to Phase is $\Delta_{P\mid C}\ge 0$. The empirical score difference between State and Phase also reflects estimation error in the quantiles and any shift between calibration and test distributions.

Flat scaled tests whether a uniform change in width can account for a gain over Flat paired. The test risk $g(q):=\mathbb{E}_{\mathrm{test}}[S_\alpha(q,R)]$ is convex on $[0,\infty)$ with right derivative $\partial_+ g(q)=\frac{2}{\alpha}(\Pr_{\mathrm{test}}(R\le q)-(1-\alpha))$ ($q\ge 0$) and left derivative $\partial_- g(q)=\frac{2}{\alpha}(\Pr_{\mathrm{test}}(R<q)-(1-\alpha))$ ($q>0$). For fixed cell half-widths $q_{h,d}\ge 0$ scaled by $\rho>0$, let $\bar S_\alpha(\rho):=\frac{1}{HD}\sum_{h,d}\mathbb{E}_{\mathrm{test}}[S_\alpha(\rho q_{h,d},R_{h,d})]$. Its right derivative weights each cell by its half-width, $\partial_+\bar S_\alpha(\rho)=\frac{2}{\alpha HD}\sum_{h,d}q_{h,d} (\Pr_{\mathrm{test}}(R_{h,d}\le\rho q_{h,d})-(1-\alpha))$. If the width-weighted sum is negative at $\rho=1$, convexity implies that uniform narrowing ($\rho<1$) increases the expected Winkler score. Aggregate coverage alone does not determine the sign of that sum.

Finer calendar bins lead to fewer errors per group and alter the conformal rank. With $n_g=24$ and $\alpha=0.1$, the rank is $k=\lceil25\times0.9\rceil=23$, or $23/24=95.8\%$ of the residuals. Under exchangeability, the corresponding coverage bound is $23/25=92.0\%$. With $n_g=700$, representative of five coarse bins, the empirical fraction is $631/700=90.14\%$, and the exchangeable bound is $0.014$ percentage points above $90\%$. In the smaller group, the second-largest error sets the width, so a few large errors can have considerable influence.

\section{Experimental design}
\label{sec:protocol}

\subsection{Datasets and training}
\label{sec:datasets}
\label{sec:selection}
The benchmark covers Electricity Consuming Load (ECL), solar power production (Solar), and daily foreign exchange rates (Exchange) \citep{lai2018modeling}, two hourly Electricity Transformer Temperature datasets (ETTh1 and ETTh2) \citep{zhou2021informer}, and Weather \citep{wu2021autoformer}. Splits follow chronological order $\text{Train}\to\text{Calibration}\to\text{Validation}\to\text{Test}$ (\cref{tab:datasets}): calibration takes the final 20\% of pre-validation training rows so Validation and Test stay chronologically after Calibration. Each channel is standardized on pre-calibration training rows. Initial calibration, validation, and test windows draw their 96-step lookbacks from the end of the preceding split while keeping targets disjoint. Overlap between adjacent windows induces dependence within each split.

\begin{table}[t]
\centering
\caption{Dataset characteristics and stride-one window counts at $H=336$.}
\label{tab:datasets}
\footnotesize
\renewcommand{\arraystretch}{0.79}
\begin{tabular}{lrlrrrr}
\toprule
Dataset & Channels & Frequency & Train & Calibration & Validation & Test \\
\midrule
ECL & 321 & 1 h & 14299 & 3347 & 2295 & 4927 \\
Solar & 137 & 10 min & 29003 & 7023 & 4921 & 10177 \\
ETTh1 & 7 & 1 h & 6481 & 1393 & 2545 & 2545 \\
ETTh2 & 7 & 1 h & 6481 & 1393 & 2545 & 2545 \\
Weather & 21 & 10 min & 29079 & 7042 & 4934 & 10205 \\
Exchange & 8 & 1 day & 3818 & 727 & 423 & 1184 \\
\bottomrule
\end{tabular}
\end{table}

CISSN trains with Adam (initial learning rate $10^{-3}$, cosine decay to $10^{-5}$), batch size 128, dropout $0.05$, gradient norm clipping at $1.0$, and zero weight decay. Training runs for at most 20 epochs with patience five and keeps the checkpoint with lowest validation loss. Training ran on two GPU types: NVIDIA~GeForce RTX~5080 Laptop GPUs (Machine~A) trained 54 CISSN and 54 DeepState-lite benchmark runs plus 12 separate Solar baselines, while NVIDIA~H100 GPUs (Machine~B) trained the remaining 255 benchmark runs (including the 12 ECL and Solar CISSN fits) and 12 Solar DLinear and PatchTST-lite fits used in the 36 matched ECL and Solar comparisons. Follow-up comparisons on ETTh2, Weather, and Exchange reloaded 18 Machine~A CISSN checkpoints without retraining (\cref{app:provenance}). Each setting uses three random seeds ($42$, $123$, and $456$), producing three independent fits with stride 1 for training and calibration. Forecast horizons are $H\in\{24,96,192,336,720\}$ for ETTh1 and ETTh2, $H\in\{96,192,336,720\}$ for Weather and Exchange, and $H\in\{96,336\}$ for ECL and Solar.

Validation loss and coverage guided forecaster and calibration choices. On the ETTh1 validation split, per-cell state scaling scored below both flat CP and cluster SCCP in \SelScaleWins{} of fits, with all three within \SelScaleSpread\%, so cluster SCCP stayed the main state calibrator. RevIN improved validation MSE and coverage on ETTh2 and Weather. Point comparators include DLinear \citep{zeng2023transformers} and PatchTST-lite, a three-layer pre-normalized Transformer with model dimension 64, patch length 16, and stride 8 \citep{nie2023time}. Additional baselines include DeepState-lite without RevIN \citep{rangapuram2018deep}, Monte Carlo dropout \citep{gal2016dropout}, and a three-member CISSN ensemble \citep{lakshminarayanan2017simple} (\cref{sec:point,app:ablations_root}).

\subsection{Paired comparisons and statistical analysis}
\label{sec:analysis}
\label{sec:followupdesign}
\label{sec:deviations}
At each forecast origin and fit, intervals share identical point predictions and targets and differ only in half-width. Paired Winkler differences average over the three fits per origin, then over origins, and are reported as percentages of the reference score. Percentile confidence intervals (CIs) use 5000 moving-block bootstrap resamples with non-circular blocks of $\lceil mH/\text{stride}\rceil$ origins to retain target overlap across adjacent forecasts \citep{kunsch1989jackknife}. Primary estimates set $m=1$; sensitivity checks vary $m\in\{2,4\}$ and resample the reference score and paired difference jointly (\cref{sec:confirmatory,app:secondary}).

Before evaluating each series at $H=336$, the comparisons against Flat paired were prespecified as cluster SCCP for ECL and both cluster SCCP and per-cell state-scaled CP for Solar. The two Solar comparisons used a Holm step-down procedure starting with 97.5\% CIs and evaluating the remaining comparison at 95\% if exactly one upper bound fell below zero. A 1\% decrease in Winkler score was the margin for a material improvement. Proximity to $0.90$ coverage was checked by testing whether the coverage CI lay entirely within $[0.87,0.93]$, alongside coverage breakdowns by state norm and by four-hour bins on Solar.

The prespecified ECL comparison against Flat paired used stride 24, so every forecast started at the same hour on successive days. Errors across leads still span the daily cycle, but origin hour cannot separate one forecast window from the next. Calendar comparisons used stride 23 to sample all 24 hours (\ClusterEclLongOrigins{} origins at $H=336$, including \ClusterEclLongReproOrigins{} shared with stride 24, and \ClusterEclShortOrigins{} at $H=96$). Solar used stride 25, visiting all 144 daily slots because $\gcd(25,144)=1$. ETTh1, ETTh2, Weather, and Exchange used stride 1. Calibrators were evaluated at $H\in\{96,336\}$ and $\alpha\in\{0.05,0.10,0.20\}$ wherever calendar controls were available. On ECL and Solar, DLinear and PatchTST-lite residuals were paired with CISSN states from matching fits across 36 point-forecaster fits in total. Before checking Flat scaled, each paired score CI was inspected for whether it favored clusters over both calendar controls, and coverage shifts above one percentage point were flagged.

Daily error stability is measured by the \emph{calibration profile correlation} (\emph{Prof.\ $r$}). On each calibration half ($\mathcal{D}_{\mathrm{fit}}$ and $\mathcal{D}_{\mathrm{q}}$), absolute residuals are averaged over channels and origins within each phase to form a $T\times H$ matrix. Each matrix is centered by subtracting the phase-wise mean at each horizon step, and \emph{Prof.\ $r$} is the Pearson correlation between the two flattened matrices. A high correlation means the same phases carry larger errors at a given lead in both halves. Profiles with $r\geq 0.80$ are labeled stable; $r$ uses calibration errors alone, whereas the cutoff followed inspection of the score comparisons. On these matrices, the share of between-phase residual variance on $\mathcal{D}_{\mathrm{q}}$ explained by Coarse phase is compared against calendar K-means on the $T\times H$ rows and groups ranked by horizon-averaged error, with both alternative partitions fitted on $\mathcal{D}_{\mathrm{fit}}$.

Solar was selected after reviewing the ECL results, and its comparisons were prespecified before examining Solar test scores. Earlier experiments without RevIN used the ETTh2, Weather, and Exchange test splits, while the ETTh1 test split was used during development and is reported as a development diagnostic. Because the calendar and level comparisons reuse test splits, they are treated as descriptive with unadjusted CIs. The signed-rank comparison summarizes related horizons from three series.

\section{Results}
\label{sec:results}
Unless stated otherwise, forecasters include RevIN, and paired Winkler differences are reported as percentages of the reference score with 95\% moving-block bootstrap CIs. Negative differences favor the method under evaluation.

\subsection{State conditioning relative to flat conformal prediction}
\label{sec:confirmatory}
\label{sec:secondary}
At $H=336$, cluster SCCP achieved lower Winkler scores than Flat paired on ECL forecasts issued at the same hour each day and on Solar, with narrower intervals and lower coverage (\cref{tab:confirmatory}). On ECL, score changed by \rel{\PrimaryRel}, width changed by \rel{\PrimaryWidthRel}, and coverage fell from \PrimaryCovFlat{} to \PrimaryCovCluster{}. The 95\% CI lay below zero, although it included reductions smaller than the prespecified 1\% margin.

On Solar, cluster SCCP changed the score by \rel{\SolarOneRel} and per-cell State-scaled CP by \rel{\SolarTwoRel}, with both Holm-adjusted CIs supporting reductions beyond 1\%. Cluster SCCP changed mean width by \rel{\SolarWidthRel} and scored lower in \SolarPhaseBetter{} four-hour bins (\rel{\SolarPhaseMin} to \rel{\SolarPhaseMax}). All three calibrators fell below nominal $0.90$ coverage (\SolarCovFlat{} Flat paired, \SolarCovCluster{} cluster SCCP, and \SolarCovScaled{} per-cell State-scaled CP).

\begin{table}[t]
\centering
\caption{Paired Winkler differences relative to Flat paired on ECL (stride 24) and Solar (stride 25). Negative differences favor the evaluated calibrator. CIs use $\lceil H/\text{stride}\rceil$-origin blocks (95\%, or $^\dagger$Holm-adjusted 97.5\% on Solar at $H=336$). The $H=96$ comparisons are descriptive.}
\label{tab:confirmatory}
\footnotesize
\renewcommand{\arraystretch}{0.80}
\setlength{\tabcolsep}{2.4pt}
\resizebox{\linewidth}{!}{%
\begin{tabular}{llrrrllcl}
\toprule
Dataset & Calibrator & $H$ & Origins (blk.) & Flat & Rel. & CI (\%) & Cov. (Flat $\to$ Eval.) & Fits (range \%) \\
\midrule
ECL & Cluster SCCP & 336 & 206 (14.7) & 2.394 & $-1.07\%$ & [$-1.57$, $-0.51$] & 0.894 $\to$ 0.890 & 3/3 ([$-1.19$, $-0.84$]) \\
ECL & Cluster SCCP & 96 & 216 (54.0) & 2.255 & $-2.05\%$ & [$-2.47$, $-1.66$] & 0.896 $\to$ 0.891 & 3/3 ([$-3.49$, $-0.78$]) \\
Solar & Cluster SCCP & 336 & 408 (29.1) & 3.108 & $-23.1\%$ & [$-26.0$, $-19.6$]$^\dagger$ & 0.856 $\to$ 0.838 & 3/3 ([$-25.0$, $-21.6$]) \\
Solar & Per-cell State-scaled CP & 336 & 408 (29.1) & 3.108 & $-25.3\%$ & [$-29.2$, $-21.0$]$^\dagger$ & 0.856 $\to$ 0.842 & 3/3 ([$-25.7$, $-24.7$]) \\
Solar & Cluster SCCP & 96 & 417 (104.2) & 2.687 & $-21.0\%$ & [$-23.8$, $-18.4$] & 0.870 $\to$ 0.853 & 3/3 ([$-21.7$, $-20.0$]) \\
Solar & Per-cell State-scaled CP & 96 & 417 (104.2) & 2.687 & $-20.9\%$ & [$-24.9$, $-17.1$] & 0.870 $\to$ 0.858 & 3/3 ([$-23.0$, $-18.8$]) \\
\bottomrule
\end{tabular}%
}
\end{table}

At $H=336$, all three upper confidence bounds remained below zero across block-length variations and joint resampling of the reference score (\cref{tab:phase6_sensitivity}). With block multiplier $m=4$, the ECL CI was \rel{\PhaseSixEclPrimaryMFourLo} to \rel{\PhaseSixEclPrimaryMFourHi} (\PhaseSixEclPrimaryMFourBlocks{} blocks), or \rel{\PhaseSixEclPrimaryMFourRatioLo} to \rel{\PhaseSixEclPrimaryMFourRatioHi} under joint resampling. On Solar, joint resampling gave \rel{\PhaseSixSolarEOneMFourRatioLo} to \rel{\PhaseSixSolarEOneMFourRatioHi} for cluster SCCP and \rel{\PhaseSixSolarETwoMFourRatioLo} to \rel{\PhaseSixSolarETwoMFourRatioHi} for per-cell State-scaled CP. ECL gains concentrated in the final test third (\cref{fig:origin_difference}, \rel{\OriginEclThirdOne}, \rel{\OriginEclThirdTwo}, \rel{\OriginEclThirdThree}), which non-circular blocks downweight relative to unweighted third means; Solar varied less across thirds (\rel{\OriginSolarThirdOne}, \rel{\OriginSolarThirdTwo}, \rel{\OriginSolarThirdThree}).

Across \ExpCells{} dataset--horizon settings on ETTh2, Weather, and Exchange, cluster SCCP beat Flat paired in \ExpCellsBetter{} settings (\cref{tab:exposed,fig:forest}). Mean differences were $\ExpMeanDelta$ on the original scale ($\ExpDeltaEttTwo$ ETTh2, $\ExpDeltaWeather$ Weather, $\ExpDeltaExchange$ Exchange), with a mean relative difference of \rel{\ExpMeanRel}. Descriptive two-sided Wilcoxon signed-rank summaries across these correlated horizons gave $p=\ExpWilcoxonP$ (original scale) and $p=\ExpWilcoxonRelP$ (relative) \citep{wilcoxon1945individual}. Among the \ExpReadCells{} settings with at least 10 blocks, \ExpReadBetter{} CIs lay below zero and \ExpReadWorse{} lay above (\ExpReadNamesWorse); the remaining \ExpDegenerate{} settings had fewer blocks.

Across the \AllCells{} settings on ECL, ETTh2, Weather, and Exchange, cluster SCCP narrowed intervals in \NarrowerCells{} settings and lowered coverage in \CovLowerCells{} (\cref{tab:trade,fig:trade}). Grouped by state norm, it reduced the worst-group shortfall below marginal coverage in \BinGapSmallerCells{} of \AllCells{} settings and the largest deviation from $0.90$ in \MaxDevLowerCells{} of \AllCells{}. Worst-group coverage was lowest on ECL at $H=96$ (\EclWorstBinCov{} cluster SCCP vs.\ \EclWorstBinFlat{} Flat paired, \EclWorstBinN{} origins per fit). Across those \CovCellsGraded{} settings, \CovCellsInBand{} cluster SCCP coverage CIs lay inside $[0.87,0.93]$.

Scalar State-scaled CP changed mean Winkler score by \rel{\ScaledRelMean} across those \CovCellsGraded{} settings, improving \ScaledCellsBetter{} (\cref{tab:interval_summary}). In the ETTh1 development diagnostic (reusing its test split, \cref{sec:deviations}), \DiagPerSampleShare\% of residual variance lay between windows and \DiagPerCellShare\% between cells. Scalar and per-cell State-scaled CP changed Winkler scores by \rel{\DiagScalarRel} and \rel{\DiagPerCellRel} relative to Flat paired, while cluster SCCP ranged from \rel{\DevRelBest} to \rel{\DevRelWorst} across horizons.

\subsection{Calendar and level controls}
\label{sec:followup}
\label{sec:followup_exposed}
The next comparisons evaluate cluster SCCP against Phase and group-matched Coarse phase on identical residuals, reusing test splits. Phase and Coarse phase fell back to Flat paired \ClusterCalendarFallbacks{} times, and Flat scaled multipliers for ECL and Solar stayed inside the grid (\cref{tab:cluster_scores,tab:controls}).

\begin{figure}[t]
\centering
\includegraphics[width=0.86\linewidth]{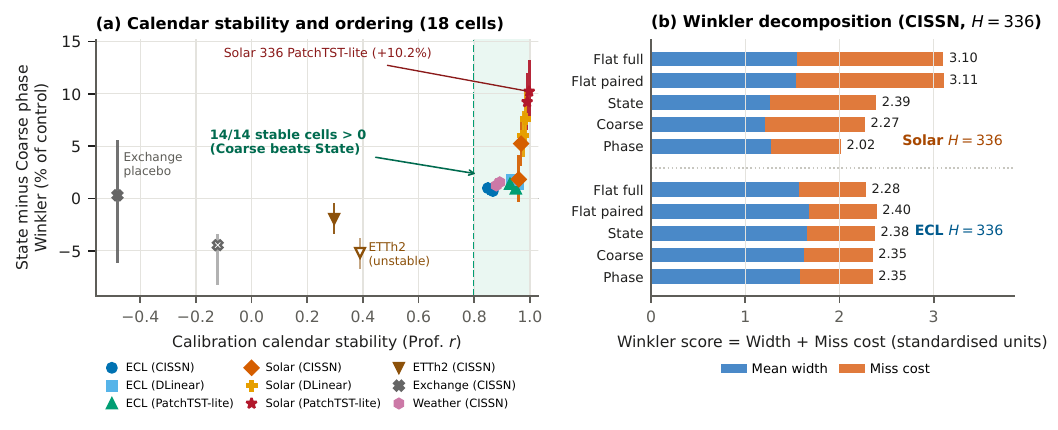}
\caption{Calibration profile stability and Winkler score components. (a)~Paired score differences across \FollowupTotalCells{} settings at $\alpha=0.1$. The dashed line at $r=0.80$ marks a threshold chosen after inspection. It lies between $\UnstableMaxProfileCorr$ and $\StableMinProfileCorr$. Hollow markers represent fewer than 10 blocks. Horizontal offsets of at most $0.026$ separate overlapping markers near $r=1$. (b)~Mean width and miss cost for CISSN at $H=336$.}
\label{fig:stability_decomp}
\end{figure}

On Solar at $H=336$, Phase and Coarse phase beat cluster SCCP in every fit (\cref{fig:stability_decomp,tab:cluster_scores}). Relative to Flat paired, scores changed by \rel{\ClusterSolarLongPhaseRelFlat} (Phase), \rel{\ClusterSolarLongPhaseCoarseRelFlat} (Coarse phase), and \rel{\ClusterSolarLongStateRelFlat} (cluster SCCP). Cluster SCCP therefore scored \rel{\ClusterSolarLongVsPhaseRel} above Phase and \rel{\ClusterSolarLongVsPhaseCoarseRel} above Coarse phase, with paired CIs excluding zero (\cref{sec:supp_ci}). Coverage at $\alpha=0.10$ stayed below $0.90$ (\ClusterSolarLongPhaseCov{} Phase, \ClusterSolarLongPhaseCoarseCov{} Coarse phase, \ClusterSolarLongStateCov{} cluster SCCP, \SolarCovFlat{} Flat paired), with mean widths \ClusterSolarLongPhaseWidth{} (Phase) vs.\ \ClusterSolarLongStateWidth{} (cluster SCCP). Phase cut miss cost from \ClusterSolarLongStateMiss{} to \ClusterSolarLongPhaseMiss{}, which more than offset its slightly wider intervals.

At $\alpha=0.05$, Phase reached \ClusterSolarLongPhaseAlphaZeroFiveCov{} coverage and score \ClusterSolarLongPhaseAlphaZeroFiveWinkler{}. It beat Flat paired at $\alpha=0.10$ in both coverage and width (\ClusterSolarLongPhaseAlphaZeroFiveWidth{} vs.\ \ClusterSolarLongFlatPairedWidth{}). Cluster SCCP and Coarse phase scored higher (\ClusterSolarLongStateAlphaZeroFiveWinkler{} and \ClusterSolarLongPhaseCoarseAlphaZeroFiveWinkler{}, \cref{sec:supp_alpha}). Flat scaled picked multipliers near one (\ClusterSolarLongScaleRange{}) and changed score by \rel{\ClusterSolarLongFlatScaledRelFlat} at $\alpha=0.10$.

\begin{table}[t]
\centering
\caption{Winkler score, width, miss cost, and coverage on shared CISSN residuals ($H=336$, $\alpha=0.1$, mean over three fits). $\Delta\%$ denotes the difference relative to Flat paired. Bold marks the lowest Winkler score. Delayed-feedback ACI caps the quantile rank on both datasets and clips $\alpha_t$ on Solar (\cref{sec:aci}).}
\label{tab:cluster_scores}
\footnotesize
\renewcommand{\arraystretch}{0.79}
\setlength{\tabcolsep}{3.2pt}
\resizebox{\linewidth}{!}{%
\begin{tabular}{lrrrrr@{\hspace{10pt}}rrrrr}
\toprule
 & \multicolumn{5}{c}{ECL ($H=336$, stride 23)} & \multicolumn{5}{c}{Solar ($H=336$, stride 25)} \\
\cmidrule(lr){2-6}\cmidrule(lr){7-11}
Calibrator & Cov. & Width & Winkler & Miss & $\Delta\%$ & Cov. & Width & Winkler & Miss & $\Delta\%$ \\
\midrule
Flat paired & 0.894 & 1.679 & 2.395 & 0.716 & $+0.00$ & 0.856 & 1.544 & 3.108 & 1.564 & $+0.00$ \\
Flat full & 0.891 & 1.575 & \textbf{2.281} & 0.706 & $-4.79$ & 0.857 & 1.550 & 3.104 & 1.554 & $-0.12$ \\
Flat scaled & 0.854 & 1.444 & 2.398 & 0.954 & $+0.10$ & 0.857 & 1.554 & 3.104 & 1.550 & $-0.13$ \\
State & 0.888 & 1.654 & 2.377 & 0.723 & $-0.78$ & 0.838 & 1.259 & 2.391 & 1.133 & $-23.1$ \\
Coarse phase & 0.882 & 1.619 & 2.353 & 0.734 & $-1.75$ & 0.834 & 1.212 & 2.272 & 1.060 & $-26.9$ \\
Phase & 0.870 & 1.580 & 2.353 & 0.773 & $-1.77$ & 0.836 & 1.275 & \textbf{2.016} & 0.741 & $-35.1$ \\
Coarse phase+State & 0.881 & 1.649 & 2.380 & 0.731 & $-0.63$ & 0.824 & 1.187 & 2.186 & 0.999 & $-29.7$ \\
Phase+State & 0.877 & 1.686 & 2.413 & 0.727 & $+0.75$ & 0.836 & 1.279 & 2.020 & 0.741 & $-35.0$ \\
ACI & 0.906 & 1.696 & 2.330 & 0.634 & $-2.73$ & 0.882 & 1.804 & 3.054 & 1.250 & $-1.74$ \\
\bottomrule
\end{tabular}%
}
\end{table}

For ECL forecasts issued across all hours ($H=336$), cluster SCCP scored \rel{\ClusterEclLongVsPhaseCoarseRel} above Coarse phase (CI above zero) and \rel{\ClusterEclLongVsPhaseRel} above Phase (CI included zero). Its score changed by \rel{\ClusterEclLongVsFlatPairedRel} relative to Flat paired, and the CI crossed zero at block multiplier $m=4$ (\ClusterEclLongMFourBlocks{} blocks, \rel{\ClusterEclLongMFourLo} to \rel{\ClusterEclLongMFourHi}). The corresponding CI with joint resampling was \rel{\ClusterEclLongMFourRatioLo} to \rel{\ClusterEclLongMFourRatioHi}. For both Phase and Coarse phase, the lower scores coincided with narrower intervals and lower coverage (\ClusterEclLongPhaseCov{} and \ClusterEclLongPhaseCoarseCov{} versus \ClusterEclLongStateCov{} for cluster SCCP). Miss costs were slightly higher (\ClusterEclLongPhaseMiss{} and \ClusterEclLongPhaseCoarseMiss{} versus \ClusterEclLongStateMiss{}, \cref{tab:cluster_scores}).

At $H=336$, Flat full achieved the lowest score for each forecaster on ECL at stride 23. On CISSN residuals, the score was \ClusterEclLongFlatFullWinkler{}, a difference of \rel{\ClusterEclLongFlatFullRelFlat} relative to Flat paired. Interval width changed by \rel{\ClusterEclLongFlatFullWidthRelFlat}, and coverage was \ClusterEclLongFlatFullCov{}. Cluster SCCP scored \rel{\ClusterEclLongVsFlatFullRel} higher than Flat full (95\% CI \rel{\ClusterEclLongVsFlatFullLo} to \rel{\ClusterEclLongVsFlatFullHi}). Flat scaled selected $\rho=\ClusterEclLongScaleRange$ in all three fits, consistent with smaller residuals in $\mathcal{D}_{\mathrm{fit}}$ than in $\mathcal{D}_{\mathrm{q}}$. On Solar, where the multiplier was near one, Flat full differed from Flat paired by \rel{\ClusterSolarLongFlatFullRelFlat}.

\begin{table}[t]
\centering
\caption{Paired score differences between cluster SCCP and each control at $\alpha=0.1$, expressed as percentages of the control's mean Winkler score, with 95\% CIs. Positive differences favor the control. Prof.\ $r$ is the calibration profile correlation. $^\ast$Fewer than 10 blocks. $^\dagger$Flat scaled reached a grid boundary, $\rho=1.20$ on ETTh2 and $\rho=0.80$ on Exchange at $H=96$.}
\label{tab:controls}
\footnotesize
\renewcommand{\arraystretch}{0.78}
\setlength{\tabcolsep}{2.8pt}
\resizebox{\linewidth}{!}{%
\begin{tabular}{lrlrrllll}
\toprule
Dataset & $H$ & Forecaster & Blocks & Prof.\ $r$ & Flat paired & Flat scaled & Phase & Coarse phase \\
\midrule
ECL & 96 & CISSN & 45.0 & 0.87 & $-1.46$ [$-1.95$, $-1.02$] & $-1.58$ [$-2.32$, $-0.82$] & $+0.81$ [$+0.19$, $+1.45$] & $+0.71$ [$+0.39$, $+1.05$] \\
ECL & 96 & DLinear & 45.0 & 0.96 & $-2.49$ [$-2.79$, $-2.15$] & $-2.14$ [$-2.93$, $-1.36$] & $+1.70$ [$+1.20$, $+2.27$] & $+1.33$ [$+1.07$, $+1.64$] \\
ECL & 96 & PatchTST-lite & 45.0 & 0.95 & $-1.79$ [$-2.01$, $-1.53$] & $-1.93$ [$-2.72$, $-1.16$] & $+1.09$ [$+0.65$, $+1.61$] & $+0.95$ [$+0.73$, $+1.20$] \\
ECL & 336 & CISSN & 14.3 & 0.85 & $-0.78$ [$-1.34$, $-0.18$] & $-0.88$ [$-1.59$, $+0.01$] & $+1.01$ [$-0.24$, $+2.08$] & $+0.99$ [$+0.43$, $+1.48$] \\
ECL & 336 & DLinear & 14.3 & 0.95 & $-1.18$ [$-1.40$, $-0.81$] & $-0.84$ [$-1.72$, $+0.30$] & $+1.71$ [$+1.03$, $+2.21$] & $+1.72$ [$+1.34$, $+2.08$] \\
ECL & 336 & PatchTST-lite & 14.3 & 0.95 & $-0.92$ [$-1.10$, $-0.63$] & $-0.78$ [$-1.49$, $+0.18$] & $+1.32$ [$+0.70$, $+1.75$] & $+1.38$ [$+1.04$, $+1.65$] \\
Solar & 96 & CISSN & 104.2 & 0.99 & $-21.0$ [$-23.8$, $-18.4$] & $-20.6$ [$-23.2$, $-18.3$] & $+10.3$ [$+6.49$, $+14.6$] & $+1.82$ [$-0.25$, $+4.05$] \\
Solar & 96 & DLinear & 104.2 & 0.99 & $-20.4$ [$-23.6$, $-17.5$] & $-20.4$ [$-23.6$, $-17.5$] & $+14.6$ [$+10.3$, $+19.4$] & $+6.00$ [$+4.07$, $+8.23$] \\
Solar & 96 & PatchTST-lite & 104.2 & 0.99 & $-26.8$ [$-29.6$, $-24.1$] & $-26.8$ [$-29.6$, $-24.1$] & $+22.0$ [$+17.5$, $+26.7$] & $+9.21$ [$+6.70$, $+11.8$] \\
Solar & 336 & CISSN & 29.1 & 0.99 & $-23.1$ [$-25.6$, $-20.0$] & $-23.0$ [$-25.5$, $-20.0$] & $+18.6$ [$+13.7$, $+24.0$] & $+5.24$ [$+3.25$, $+7.68$] \\
Solar & 336 & DLinear & 29.1 & 0.99 & $-23.4$ [$-26.0$, $-20.3$] & $-23.1$ [$-25.6$, $-20.2$] & $+22.1$ [$+16.6$, $+28.1$] & $+7.60$ [$+5.58$, $+10.2$] \\
Solar & 336 & PatchTST-lite & 29.1 & 0.99 & $-28.5$ [$-31.1$, $-25.7$] & $-28.0$ [$-30.4$, $-25.4$] & $+26.5$ [$+20.0$, $+33.0$] & $+10.2$ [$+7.59$, $+13.1$] \\
\midrule
ETTh2 & 96 & CISSN & 29.0 & 0.30 & $-1.35$ [$-2.83$, $+0.29$] & --$^\dagger$ & $-7.71$ [$-10.1$, $-4.77$] & $-1.95$ [$-3.30$, $-0.54$] \\
ETTh2 & 336 & CISSN & 7.6$^\ast$ & 0.39 & $-2.21$ [$-3.31$, $-1.07$] & --$^\dagger$ & $-6.62$ [$-8.23$, $-5.31$] & $-5.20$ [$-6.62$, $-3.95$] \\
Exchange & 96 & CISSN & 14.8 & $-0.48$ & $+1.48$ [$-4.86$, $+6.61$] & --$^\dagger$ & $+0.30$ [$-6.04$, $+5.42$] & $+0.30$ [$-6.04$, $+5.43$] \\
Exchange & 336 & CISSN & 3.5$^\ast$ & $-0.12$ & $-3.13$ [$-6.72$, $-2.22$] & $+2.58$ [$-0.65$, $+3.39$] & $-4.84$ [$-8.48$, $-3.91$] & $-4.46$ [$-8.09$, $-3.54$] \\
Weather & 96 & CISSN & 108.8 & 0.88 & $-0.50$ [$-1.14$, $+0.10$] & $-6.06$ [$-6.91$, $-5.14$] & $-10.7$ [$-12.1$, $-9.19$] & $+1.24$ [$+0.59$, $+1.86$] \\
Weather & 336 & CISSN & 30.4 & 0.88 & $-0.15$ [$-0.69$, $+0.33$] & $-4.94$ [$-6.56$, $-3.22$] & $-8.04$ [$-9.87$, $-6.16$] & $+1.54$ [$+1.14$, $+1.90$] \\
\bottomrule
\end{tabular}%
}
\end{table}

The two flat baselines explain why the ranking on ECL changed (\cref{tab:cluster_scores}). At $H=336$ and stride 23, cluster SCCP narrowed intervals enough to offset the higher miss cost relative to Flat paired. Adding the earlier calibration windows reduced both width and miss cost for Flat full. Thus grouping improved the score on the shared quantile sample, but pooling all calibration errors gave a lower score than either grouping rule.

Across the \FollowupTotalCells{} settings, no calibration profile correlations fell between $\UnstableMaxProfileCorr$ and $\StableMinProfileCorr$ (\cref{fig:stability_decomp}a). Coarse phase beat cluster SCCP in all \StableCellsCount{} settings above the gap (ECL and Solar across all three forecasters, plus Weather with CISSN), with cluster SCCP excess scores from \rel{\StableCoarseMinRel} to \rel{\StableCoarseMaxRel} and CIs above zero in \StableCellsCoarseCiPos{} of \StableCellsCount{} settings. Across $\alpha\in\{0.05,0.10,0.20\}$, Coarse phase scored lower in \StableAllAlphaCoarseWins{} of \StableAllAlphaTotal{} comparisons (\cref{sec:supp_alpha,sec:supp_ci}). On calibration residuals, the variance share explained by five Coarse phase bins differed from calendar K-means by at most $0.028$ across the \StableCellsCount{} stable settings and $0.009$ in the seven at $H=336$ (\cref{tab:supp_calendar}).

On Weather, Coarse phase beat cluster SCCP at both horizons (\rel{\FollowupWeatherShortVsPhaseCoarseRel} at $H=96$ and \rel{\FollowupWeatherLongVsPhaseCoarseRel} at $H=336$, both CIs above zero). By contrast, 144-bin Phase raised the score by \rel{\FollowupWeatherLongPhaseRelFlat} relative to Flat paired at $H=336$ (coverage \FollowupWeatherLongPhaseCov{}), consistent with small-group quantile inflation (\cref{sec:theory}).

ETTh2 showed lower profile correlations ($r=\FollowupEttTwoShortProfileCorr$--$\FollowupEttTwoLongProfileCorr$). At $H=96$ and $\alpha=0.10$, cluster SCCP scored \rel{\FollowupEttTwoShortVsPhaseCoarseRel} relative to Coarse phase and \rel{\FollowupEttTwoShortVsPhaseRel} relative to Phase (CI vs.\ Flat paired included zero; coverage \FollowupEttTwoShortPhaseCoarseCov{} Coarse phase vs.\ \FollowupEttTwoShortStateCov{} cluster SCCP). The Coarse phase difference at $H=336$ was \rel{\FollowupEttTwoLongVsPhaseCoarseRel} (under 10 blocks). At $\alpha=0.20$, cluster SCCP scored above all three controls at both horizons (\cref{sec:supp_alpha}); pooling both halves at $H=96$ increased Flat full by \rel{\FollowupEttTwoShortFlatFullRelFlat} over Flat paired.

On Exchange, weekday profiles correlated negatively across calibration halves. At $H=96$, CIs against Flat paired, Phase, and Coarse phase included zero; $H=336$ had only $\FollowupExchangeLongBlocks$ blocks. Because Flat scaled reached grid boundaries on Exchange ($H=96$) and ETTh2, those comparisons are omitted from \cref{tab:controls}.

A cluster may distinguish errors within a calendar bin even when the calendar yields a lower mean score. Two checks test how closely cluster labels tracked error magnitude and whether splitting calendar bins by cluster improved the score.

Two diagnostics compare cluster labels with calendar phase and with residual tertiles whose cutoffs come from $\mathcal{D}_{\mathrm{q}}$ (\cref{tab:supp_calendar,fig:cluster_phase}). On Solar at $H=336$, normalized mutual information (NMI) was \ClusterSolarLongClusterResidNmi{} between clusters and origin-mean residual tertiles, versus \ClusterSolarLongClusterPhaseNmiThree{} between clusters and phase. Using first-step residuals rather than horizon averages raised Solar cluster--residual NMI to \SolarFirstStepResidNmiMin{}--\SolarFirstStepResidNmiMax{}. Weather had first-step NMI \FollowupWeatherLongFirstStepResidNmi{} and step-averaged NMI \FollowupWeatherLongMeanStepResidNmi{}.

Because arithmetic-mean normalization depends on the entropy of both labels, groups of equal cardinality were also compared. Cluster labels had higher first-step residual NMI than the five Coarse phase bins in four of six Solar settings. Within the coarse bins, stratum-weighted adjusted mutual information with first-step residual tertiles was \WeatherCondCoarseAmiMin{}--\WeatherCondCoarseAmiMax{} on Weather and \SolarCondCoarseAmiMin{}--\SolarCondCoarseAmiMax{} on Solar. The exact-phase estimate on Solar had fewer than three test origins per phase on average.

For each fit, Pearson correlation measured agreement between the per-origin score differences (relative to Flat paired) of cluster SCCP and Phase. Mean correlations across fits were $\ClusterSolarLongGainCorr$ and $\ClusterSolarShortGainCorr$ on Solar and $\ClusterEclLongGainCorr$ and $\ClusterEclShortGainCorr$ on ECL ($H=336$ and $96$, respectively). ETTh2 and Exchange had near-zero or negative correlations (\cref{tab:supp_calendar}). Subdividing Coarse phase bins by cluster changed score relative to Coarse phase by \rel{\ClusterEclLongNestedRel} on ECL and \rel{\ClusterSolarLongNestedRel} on Solar (\cref{tab:supp_rel_other}).

The crossed partition allows up to 25 groups. On Solar, a cluster can still separate two time slots inside the same coarse bin, so a gain can reflect the daily cycle. Isolating state information within a slot requires enough windows sharing both phase and cluster label. At $H=336$, Solar Phase+State fell back to the Phase quantile in 570--575 of 720 crossed groups, so the test cannot separate within-slot state skill (\cref{tab:supp_counts}).

\subsection{Other forecasters and sequential calibration}
\label{sec:strong_forecaster}
\label{sec:aci}
Across \PointCells{} evaluated settings on ECL, ETTh2, Weather, and Exchange, CISSN had a higher mean squared error than DLinear in \CissnTrailsDlinearCells{} of the \CissnDlinearCells{} settings with paired forecasts. It achieved the lowest error among the compared forecasters in \CissnBestCells{} of \PointCells{} settings (\cref{tab:point}). On ECL with stride 23, CISSN had higher MSE than both DLinear and PatchTST-lite at both horizons. On Solar, CISSN had lower MSE than DLinear at both horizons, and PatchTST-lite had the lowest MSE (\cref{tab:strong_paired}). On ECL, a five-state correction without RevIN increased the MSE of fixed DLinear by \rel{\HybridMeanRatio} and did not improve any of the three fits (\cref{sec:point}).

To test whether the calendar advantage depended on CISSN's forecast errors, CISSN cluster assignments were kept fixed while calibrating DLinear and PatchTST-lite residuals. Across eight settings on ECL and Solar, both Phase and Coarse phase scored below cluster SCCP, with all 16 paired CIs above zero for the difference between cluster SCCP and the calendar control (\cref{tab:controls}). On Solar with PatchTST-lite, Phase changed the score relative to Flat paired by \rel{\ClusterSolarShortPatchtstPhaseRelFlat} at $H=96$ and \rel{\ClusterSolarLongPatchtstPhaseRelFlat} at $H=336$. Coverage rose from \ClusterSolarShortPatchtstFlatPairedCov{} to \ClusterSolarShortPatchtstPhaseCov{} and from \ClusterSolarLongPatchtstFlatPairedCov{} to \ClusterSolarLongPatchtstPhaseCov{}, respectively. Mean width changed by \rel{\ClusterSolarShortPatchtstPhaseWidthRelFlat} and \rel{\ClusterSolarLongPatchtstPhaseWidthRelFlat}.

\begin{table}[t]
\centering
\caption{Point error and interval scores for CISSN, DLinear, and PatchTST-lite on ECL (stride 23) and Solar (stride 25), averaged across three fits at $\alpha=0.1$. Interval columns give Winkler score and coverage. The Phase column also shows the mean width, and Phase $\Delta\%$ is relative to Flat paired.}
\label{tab:strong_paired}
\footnotesize
\renewcommand{\arraystretch}{0.79}
\setlength{\tabcolsep}{3.0pt}
\resizebox{\linewidth}{!}{%
\begin{tabular}{lrlrrrrrr}
\toprule
Dataset & $H$ & Forecaster & MSE & Flat paired & State & Coarse phase & Phase (Cov. / Width) & Phase $\Delta\%$ \\
\midrule
ECL & 96 & CISSN & 0.250 & 2.234 (0.899) & 2.201 (0.891) & 2.186 (0.887) & 2.184 (0.881 / 1.513) & $-2.24$ \\
ECL & 96 & DLinear & 0.203 & 2.053 (0.898) & 2.002 (0.895) & 1.976 (0.893) & 1.969 (0.896 / 1.354) & $-4.12$ \\
ECL & 96 & PatchTST-lite & 0.166 & 1.893 (0.889) & 1.859 (0.885) & 1.842 (0.882) & 1.839 (0.885 / 1.198) & $-2.85$ \\
ECL & 336 & CISSN & 0.274 & 2.395 (0.894) & 2.377 (0.888) & 2.353 (0.882) & 2.353 (0.870 / 1.580) & $-1.77$ \\
ECL & 336 & DLinear & 0.220 & 2.230 (0.893) & 2.204 (0.890) & 2.166 (0.887) & 2.167 (0.884 / 1.439) & $-2.84$ \\
ECL & 336 & PatchTST-lite & 0.196 & 2.130 (0.886) & 2.110 (0.883) & 2.081 (0.879) & 2.083 (0.875 / 1.334) & $-2.21$ \\
\midrule
Solar & 96 & CISSN & 0.276 & 2.687 (0.870) & 2.122 (0.853) & 2.084 (0.836) & 1.924 (0.845 / 1.283) & $-28.4$ \\
Solar & 96 & DLinear & 0.297 & 2.747 (0.884) & 2.186 (0.867) & 2.062 (0.853) & 1.907 (0.858 / 1.366) & $-30.6$ \\
Solar & 96 & PatchTST-lite & 0.198 & 2.315 (0.876) & 1.695 (0.880) & 1.552 (0.871) & 1.390 (0.890 / 1.047) & $-40.0$ \\
Solar & 336 & CISSN & 0.344 & 3.108 (0.856) & 2.391 (0.838) & 2.272 (0.834) & 2.016 (0.836 / 1.275) & $-35.1$ \\
Solar & 336 & DLinear & 0.374 & 3.231 (0.863) & 2.475 (0.841) & 2.300 (0.834) & 2.027 (0.838 / 1.342) & $-37.3$ \\
Solar & 336 & PatchTST-lite & 0.243 & 2.631 (0.847) & 1.881 (0.854) & 1.707 (0.851) & 1.487 (0.873 / 1.048) & $-43.5$ \\
\bottomrule
\end{tabular}%
}
\end{table}

Delayed-feedback ACI with step size $\eta=0.005$ reduced the mean Winkler score relative to Flat paired in \AciCellsBetter{} of \AciCells{} settings. On ECL, intervals were updated without clipping $\alpha_t$. When the requested quantile rank exceeded the calibration sample size, the half-width was the largest calibration residual. On ECL at $H=336$, ACI changed the score by \rel{\AciEclRel} at stride 24 and \rel{\ClusterEclLongAciRelFlat} at stride 23. At stride 24, coverage changed from \AciEclCovFlat{} to \AciEclCovAci{}. At stride 23, the half-width reached the largest calibration residual in $1.80\%$--$1.88\%$ of origin--cell pairs across the nine fits of the three forecasters (\cref{tab:aci}).

On Solar at $H=336$, clipping $\alpha_t$ left the relative score change at \rel{\AciSolarRel}. Clipping had a larger effect on the longer stride-one test sequences. Across Weather horizons, clipping changed the range of relative scores from \rel{\AciUnclippedWeatherShortRel}--\rel{\AciUnclippedWeatherSevenRel} to \rel{\AciWeatherMin}--\rel{\AciWeatherMax}. The lower clip applied to \AciClippedWeatherLongLowPct{}\% of updates at $H=336$. At $H=720$, coverage was \AciClippedWeatherSevenCov{}. On ETTh2 at $H=336$, clipping changed the score relative to Flat paired from \rel{\AciUnclippedEttTwoLongRel} to \rel{\AciClippedEttTwoLongRel}. The ACI comparison is descriptive and uses a common step size with sequential access to observed test outcomes.

\section{Discussion}
\label{sec:discussion}

Matched calendar bins scored below state clusters in all \StableCellsCount{} settings with stable daily error profiles when group count, forecast errors, and quantile rule stayed fixed (\cref{sec:followup}). That ordering also held when pairing DLinear or PatchTST-lite residuals with CISSN cluster labels.

The regret decomposition shows how clusters beat flat calibration by capturing part of the daily cycle (\cref{prop:winkler}). Finer calendar bins helped only where group sizes stayed large enough. On Solar at $H=336$, Phase cut miss cost below both cluster SCCP and Flat paired; on Weather, Coarse phase beat both Phase and cluster SCCP because 144 slots shrank group sizes and raised empirical quantile ranks. Two CISSN choices likely pull clusters toward calendar phase (RevIN removes level and scale shifts, and the rotation starts at the series period), though neither factor was isolated. Within Solar coarse bins, residual association with clusters can arise from separating slots inside the same bin. At exact phase, 570--575 of 720 crossed groups fell back to Phase, so sample size is too small to isolate within-slot state information.

On ECL at $H=336$, Flat full pooled 3347 windows versus 1674 for Flat paired, which changed the quantile rank by $0.03$ percentage points. Together with $\rho=\ClusterEclLongScaleRange$ from Flat scaled, this points to smaller errors in $\mathcal{D}_{\mathrm{fit}}$ than in $\mathcal{D}_{\mathrm{q}}$. Pooling halves on ETTh2 at $H=96$ raised the score instead. Calibration period choice can therefore alter rankings even for one fixed forecaster.

Several limitations bound these conclusions. The results cover Euclidean K-means on a five-dimensional RevIN state trained for point accuracy. On ETTh2 ($\alpha=0.10$), cluster rankings varied across controls with lower coverage than Coarse phase, and at $\alpha=0.20$ clusters lost to all three controls. Because $r\ge 0.80$ was chosen post hoc and the \StableCellsCount{} stable settings span three series with shared state fits and reused test splits, all CIs are descriptive. Averaging the three fits before resampling excludes retraining variance. The $H=336$ flat-baseline comparisons have only \PrimaryBlocks{} (ECL) and \SolarBlocks{} (Solar) blocks, and the stride-23 ECL CI crossed zero at $m=4$. Window overlap and contiguous calibration halves violate exchangeability, so coverage is reported empirically per cell. Finally, per-cell State-scaled CP lacked a matched calendar control, calendar controls were not calibrated on both halves, and the ACI step size and delay were not varied.

\section{Conclusion}
\label{sec:conclusion}

Five calendar bins beat five CISSN clusters on ECL and Solar at $H=336$ and $\alpha=0.10$ under identical forecast errors and quantile windows. The same ordering held when DLinear and PatchTST-lite residuals used CISSN clusters.

Baseline choice shifts these conclusions. On Solar relative to Flat paired, score changed by \rel{\ClusterSolarLongStateRelFlat} with clusters, \rel{\ClusterSolarLongPhaseCoarseRelFlat} with Coarse phase, and \rel{\ClusterSolarLongPhaseRelFlat} with Phase. Phase cut miss cost despite coverage \ClusterSolarLongPhaseCov{} at nominal $0.90$. On ECL at $H=336$, clusters beat Flat paired for same-hour origins, crossed zero against Phase across all hours, and lost to Flat full, which mixes doubled sample size with an earlier calibration period.

Subdividing Coarse phase by cluster changed score by \rel{\ClusterSolarLongNestedRel} on Solar (coverage \ClusterSolarLongPhaseCoarseCov{} $\to$ \ClusterSolarLongPhaseCoarseStateCov{}) and \rel{\ClusterEclLongNestedRel} on ECL. That shift likely reflects within-bin slot separation rather than within-slot state skill, because sparse crossed cells prevented exact-phase testing.

For periodic series, learned groups should be compared against equal-cardinality calendar bins on identical quantile windows, with coverage reported beside width and score. In this study, calibration profile correlation $r\ge 0.80$ aligned with Coarse phase gains in all \StableCellsCount{} stable settings and \StableCellsCoarseCiPos{} paired CIs. Whether it predicts out-of-sample calendar advantage remains to be tested prospectively on new periods with a pre-registered threshold.

\section*{Broader impact}
In applications such as electricity dispatch, narrower intervals may obscure an increase in missed targets. Reporting coverage alongside width and interval score shows how often intervals miss at each decision horizon.

\section*{Data availability and disclosure}
The six datasets are publicly available from the benchmark sources cited in \cref{sec:datasets}. Code, configuration files, and analysis scripts are archived at \url{https://doi.org/10.5281/zenodo.25541283}. Full model specifications, proofs, ablations, and extended tables appear in Appendices~\ref{app:model}--\ref{sec:supp_horizon} of this preprint. The author used AI to assist with manuscript editing and takes responsibility for the content.

\clearpage
\bibliography{refs}

@book{vovk2005algorithmic,
  author    = {Vovk, Vladimir and Gammerman, Alexander and Shafer, Glenn},
  title     = {Algorithmic Learning in a Random World},
  publisher = {Springer},
  year      = {2005}
}

@article{lei2018distribution,
  author  = {Lei, Jing and G'Sell, Max and Rinaldo, Alessandro and Tibshirani, Ryan J. and Wasserman, Larry},
  title   = {Distribution-Free Predictive Inference for Regression},
  journal = {Journal of the American Statistical Association},
  volume  = {113},
  number  = {523},
  pages   = {1094--1111},
  year    = {2018}
}

@inproceedings{papadopoulos2002inductive,
  author    = {Papadopoulos, Harris and Proedrou, Kostas and Vovk, Volodya and Gammerman, Alex},
  title     = {Inductive Confidence Machines for Regression},
  booktitle = {Machine Learning: ECML 2002},
  series    = {Lecture Notes in Computer Science},
  volume    = {2430},
  pages     = {345--356},
  publisher = {Springer},
  year      = {2002}
}

@inproceedings{romano2019conformalized,
  author    = {Romano, Yaniv and Patterson, Evan and Cand{\`e}s, Emmanuel J.},
  title     = {Conformalized Quantile Regression},
  booktitle = {Advances in Neural Information Processing Systems},
  volume    = {32},
  pages     = {3538--3548},
  year      = {2019}
}

@article{barber2023beyond,
  author  = {Barber, Rina Foygel and Cand{\`e}s, Emmanuel J. and Ramdas, Aaditya and Tibshirani, Ryan J.},
  title   = {Conformal Prediction Beyond Exchangeability},
  journal = {The Annals of Statistics},
  volume  = {51},
  number  = {2},
  pages   = {816--845},
  year    = {2023}
}

@article{barber2021limits,
  author  = {Barber, Rina Foygel and Cand{\`e}s, Emmanuel J. and Ramdas, Aaditya and Tibshirani, Ryan J.},
  title   = {The Limits of Distribution-Free Conditional Predictive Inference},
  journal = {Information and Inference: A Journal of the IMA},
  volume  = {10},
  number  = {2},
  pages   = {455--482},
  year    = {2021}
}

@inproceedings{gibbs2021adaptive,
  author    = {Gibbs, Isaac and Cand{\`e}s, Emmanuel J.},
  title     = {Adaptive Conformal Inference Under Distribution Shift},
  booktitle = {Advances in Neural Information Processing Systems},
  volume    = {34},
  pages     = {1660--1672},
  year      = {2021}
}

@inproceedings{xu2021conformal,
  author    = {Xu, Chen and Xie, Yao},
  title     = {Conformal Prediction Interval for Dynamic Time-Series},
  booktitle = {Proceedings of the 38th International Conference on Machine Learning},
  volume    = {139},
  pages     = {11559--11569},
  publisher = {PMLR},
  url       = {https://proceedings.mlr.press/v139/xu21h.html},
  year      = {2021}
}

@article{guan2023localized,
  author  = {Guan, Leying},
  title   = {Localized Conformal Prediction: A Generalized Inference Framework for Conformal Prediction},
  journal = {Biometrika},
  volume  = {110},
  number  = {1},
  pages   = {33--50},
  year    = {2023},
  doi     = {10.1093/biomet/asac040},
  url     = {https://academic.oup.com/biomet/article/110/1/33/6647831}
}

@inproceedings{xu2023sequential,
  author    = {Xu, Chen and Xie, Yao},
  title     = {Sequential Predictive Conformal Inference for Time Series},
  booktitle = {Proceedings of the 40th International Conference on Machine Learning},
  volume    = {202},
  pages     = {38707--38727},
  publisher = {PMLR},
  year      = {2023},
  url       = {https://proceedings.mlr.press/v202/xu23r.html}
}

@inproceedings{auer2023conformal,
  author    = {Auer, Andreas and Gauch, Martin and Klotz, Daniel and Hochreiter, Sepp},
  title     = {Conformal Prediction for Time Series with Modern {Hopfield} Networks},
  booktitle = {Advances in Neural Information Processing Systems},
  volume    = {36},
  pages     = {56027--56074},
  year      = {2023},
  url       = {https://proceedings.neurips.cc/paper_files/paper/2023/hash/aef75887979ae1287b5deb54a1e3cbda-Abstract-Conference.html}
}

@inproceedings{sun2024copula,
  author    = {Sun, Sophia and Yu, Rose},
  title     = {Copula Conformal Prediction for Multi-step Time Series Prediction},
  booktitle = {International Conference on Learning Representations},
  year      = {2024},
  url       = {https://proceedings.iclr.cc/paper_files/paper/2024/hash/8707924df5e207fa496f729f49069446-Abstract-Conference.html}
}

@inproceedings{stankeviciute2021conformal,
  author    = {Stankeviciute, Kamile and Alaa, Ahmed M. and van der Schaar, Mihaela},
  title     = {Conformal Time-Series Forecasting},
  booktitle = {Advances in Neural Information Processing Systems},
  volume    = {34},
  pages     = {6216--6228},
  year      = {2021}
}

@article{angelopoulos2023gentle,
  author  = {Angelopoulos, Anastasios N. and Bates, Stephen},
  title   = {Conformal Prediction: A Gentle Introduction},
  journal = {Foundations and Trends in Machine Learning},
  volume  = {16},
  number  = {4},
  pages   = {494--591},
  year    = {2023}
}

@inproceedings{zeng2023transformers,
  author    = {Zeng, Ailing and Chen, Muxi and Zhang, Lei and Xu, Qiang},
  title     = {Are Transformers Effective for Time Series Forecasting?},
  booktitle = {Proceedings of the AAAI Conference on Artificial Intelligence},
  volume    = {37},
  pages     = {11121--11128},
  year      = {2023}
}

@inproceedings{nie2023time,
  author    = {Nie, Yuqi and Nguyen, Nam H. and Sinthong, Phanwadee and Kalagnanam, Jayant},
  title     = {A Time Series is Worth 64 Words: Long-term Forecasting with Transformers},
  booktitle = {International Conference on Learning Representations},
  year      = {2023},
  url       = {https://openreview.net/forum?id=Jbdc0vTOcol}
}

@inproceedings{rangapuram2018deep,
  author    = {Rangapuram, Syama Sundar and Seeger, Matthias W. and Gasthaus, Jan and Stella, Lorenzo and Wang, Yuyang and Januschowski, Tim},
  title     = {Deep State Space Models for Time Series Forecasting},
  booktitle = {Advances in Neural Information Processing Systems},
  volume    = {31},
  pages     = {7785--7794},
  year      = {2018}
}

@inproceedings{kim2022reversible,
  author    = {Kim, Taesung and Kim, Jinhee and Tae, Yunwon and Park, Cheonbok and Choi, Jang-Ho and Choo, Jaegul},
  title     = {Reversible Instance Normalization for Accurate Time-Series Forecasting against Distribution Shift},
  booktitle = {International Conference on Learning Representations},
  year      = {2022},
  url       = {https://openreview.net/forum?id=cGDAkQo1C0p}
}

@inproceedings{gal2016dropout,
  author    = {Gal, Yarin and Ghahramani, Zoubin},
  title     = {Dropout as a {B}ayesian Approximation: Representing Model Uncertainty in Deep Learning},
  booktitle = {Proceedings of the 33rd International Conference on Machine Learning},
  volume    = {48},
  pages     = {1050--1059},
  publisher = {PMLR},
  year      = {2016}
}

@inproceedings{lakshminarayanan2017simple,
  author    = {Lakshminarayanan, Balaji and Pritzel, Alexander and Blundell, Charles},
  title     = {Simple and Scalable Predictive Uncertainty Estimation using Deep Ensembles},
  booktitle = {Advances in Neural Information Processing Systems},
  volume    = {30},
  pages     = {6402--6413},
  year      = {2017}
}

@article{gneiting2007strictly,
  author  = {Gneiting, Tilmann and Raftery, Adrian E.},
  title   = {Strictly Proper Scoring Rules, Prediction, and Estimation},
  journal = {Journal of the American Statistical Association},
  volume  = {102},
  number  = {477},
  pages   = {359--378},
  year    = {2007}
}

@article{winkler1972decision,
  author  = {Winkler, Robert L.},
  title   = {A Decision-Theoretic Approach to Interval Estimation},
  journal = {Journal of the American Statistical Association},
  volume  = {67},
  number  = {337},
  pages   = {187--191},
  year    = {1972}
}

@article{kunsch1989jackknife,
  author  = {K{\"u}nsch, Hans R.},
  title   = {The Jackknife and the Bootstrap for General Stationary Observations},
  journal = {The Annals of Statistics},
  volume  = {17},
  number  = {3},
  pages   = {1217--1241},
  year    = {1989}
}

@article{wilcoxon1945individual,
  author  = {Wilcoxon, Frank},
  title   = {Individual Comparisons by Ranking Methods},
  journal = {Biometrics Bulletin},
  volume  = {1},
  number  = {6},
  pages   = {80--83},
  year    = {1945}
}

@inproceedings{zhou2021informer,
  author    = {Zhou, Haoyi and Zhang, Shanghang and Peng, Jieqi and Zhang, Shuai and Li, Jianxin and Xiong, Hui and Zhang, Wancai},
  title     = {Informer: Beyond Efficient Transformer for Long Sequence Time-Series Forecasting},
  booktitle = {Proceedings of the AAAI Conference on Artificial Intelligence},
  volume    = {35},
  pages     = {11106--11115},
  year      = {2021}
}

@inproceedings{wu2021autoformer,
  author    = {Wu, Haixu and Xu, Jiehui and Wang, Jianmin and Long, Mingsheng},
  title     = {Autoformer: Decomposition Transformers with Auto-Correlation for Long-Term Series Forecasting},
  booktitle = {Advances in Neural Information Processing Systems},
  volume    = {34},
  pages     = {22419--22430},
  year      = {2021}
}

@inproceedings{lai2018modeling,
  author    = {Lai, Guokun and Chang, Wei-Cheng and Yang, Yiming and Liu, Hanxiao},
  title     = {Modeling Long- and Short-Term Temporal Patterns with Deep Neural Networks},
  booktitle = {The 41st International ACM SIGIR Conference on Research and Development in Information Retrieval},
  pages     = {95--104},
  year      = {2018}
}

@inproceedings{neglia2026rescp,
  title     = {{ResCP}: Reservoir Conformal Prediction for Time Series Forecasting},
  author    = {Neglia, Roberto and Cini, Andrea and Bronstein, Michael M. and Bianchi, Filippo Maria},
  booktitle = {International Conference on Learning Representations},
  year      = {2026},
  url       = {https://openreview.net/forum?id=WGqibe5H3W}
}

@inproceedings{lee2025kowcpi,
  title     = {Kernel-based Optimally Weighted Conformal Time-Series Prediction},
  author    = {Lee, Jonghyeok and Xu, Chen and Xie, Yao},
  booktitle = {International Conference on Learning Representations},
  year      = {2025},
  url       = {https://openreview.net/forum?id=oP7arLOWix}
}

@inproceedings{chen2024ctssf,
  title     = {Conformalized Time Series with Semantic Features},
  author    = {Chen, Baiting and Ren, Zhimei and Cheng, Lu},
  booktitle = {Advances in Neural Information Processing Systems},
  volume    = {37},
  pages     = {121449--121474},
  year      = {2024},
  url       = {https://proceedings.neurips.cc/paper_files/paper/2024/hash/dbfb7b1443583fc7ab87e8b1b4f48c9c-Abstract-Conference.html}
}

@article{ehm2016quantiles,
  author  = {Ehm, Werner and Gneiting, Tilmann and Jordan, Alexander and Kr{\"u}ger, Fabian},
  title   = {Of Quantiles and Expectiles: Consistent Scoring Functions, {Choquet} Representations and Forecast Rankings},
  journal = {Journal of the Royal Statistical Society: Series B (Statistical Methodology)},
  volume  = {78},
  number  = {3},
  pages   = {505--562},
  year    = {2016},
  doi     = {10.1111/rssb.12154}
}
\bibliographystyle{tmlr}

\clearpage
\appendix
\crefalias{section}{appendix}
\crefalias{subsection}{appendix}
\setcounter{section}{0}
\setcounter{subsection}{0}
\setcounter{table}{0}
\setcounter{figure}{0}
\setcounter{equation}{0}
\renewcommand{\thesection}{S\arabic{section}}
\renewcommand{\thesubsection}{S\arabic{section}.\arabic{subsection}}
\renewcommand{\thetable}{S\arabic{table}}
\renewcommand{\thefigure}{S\arabic{figure}}
\renewcommand{\theequation}{S\arabic{equation}}
\renewcommand{\theHsection}{S\arabic{section}}
\renewcommand{\theHsubsection}{S\arabic{section}.\arabic{subsection}}
\renewcommand{\theHtable}{S\arabic{table}}
\renewcommand{\theHfigure}{S\arabic{figure}}
\renewcommand{\theHequation}{S\arabic{equation}}

\section*{Appendix Overview}

These appendices give the CISSN specification, the proof of \cref{prop:winkler}, and additional results for the point forecasts and prediction intervals. The calendar and level comparisons reuse evaluated test splits and are descriptive. Coverage error is the absolute deviation from $1-\alpha$. Delayed-feedback ACI ($\eta=0.005$) caps the quantile rank at the largest available calibration rank. It clips $\alpha_t$ on Solar, ETTh2, Weather, and Exchange. The ECL comparison uses the update without clipping (\cref{sec:aci}).

\begin{center}
\footnotesize
\renewcommand{\arraystretch}{1.08}
\begin{tabular}{llp{3.45in}}
\toprule
Appendix & Main link & Contents \\
\midrule
\cref{app:model} & \cref{sec:method} & Full CISSN encoder, loss, hybrid specification, and proof of \cref{prop:winkler} \\
\cref{sec:point} & \cref{sec:strong_forecaster} & Point accuracy (\cref{tab:point}), ECL hybrid (\cref{tab:hybrid}), additional Solar baselines (\cref{tab:solar_baselines}) \\
\cref{app:secondary} & \cref{sec:confirmatory} & Interval results (Tables~\ref{tab:exposed}--\ref{tab:interval_summary}), bootstrap sensitivity (\cref{tab:phase6_sensitivity}), Figures~\ref{fig:forest}--\ref{fig:origin_difference} \\
\cref{app:followup} & Sections~\ref{sec:followup}--\ref{sec:aci} & Calendar, NMI, and gain diagnostics, counts, strong-forecaster ECL and Solar, ACI (Tables~\ref{tab:supp_calendar}--\ref{tab:aci}), Figures~\ref{fig:cluster_phase}--\ref{fig:supp_followup_clusters} \\
\cref{app:ablations_root} & \cref{sec:datasets,sec:discussion} & No-RevIN component ablations (\cref{tab:ablation}) and DeepState-lite (\cref{tab:deepstate}) \\
\cref{app:provenance} & Sections~\ref{sec:datasets}--\ref{sec:analysis} & Test-set reuse, validation, and hardware (\cref{tab:provenance}) \\
\cref{sec:supp_alpha} & Sections~\ref{sec:followup}--\ref{sec:aci} & Interval results at $\alpha\in\{0.05,0.10,0.20\}$, Figures~\ref{fig:supp_cluster_trade}--\ref{fig:supp_followup_trade} \\
\cref{sec:supp_ci} & Sections~\ref{sec:followup}--\ref{sec:aci} & Absolute paired differences (coverage, width, Winkler, miss cost) and nested or ratio CIs, Figures~\ref{fig:supp_cluster_ci}--\ref{fig:supp_followup_ci} \\
\cref{sec:supp_horizon} & Sections~\ref{sec:followup}--\ref{sec:aci} & Per-horizon-step coverage quantiles (minimum, 5th percentile, median) \\
\bottomrule
\end{tabular}
\end{center}

\clearpage
\section{Full model specification, loss, and proof of Proposition~1}
\label{app:model}

\subsection{CISSN architecture, disentanglement loss, and hybrid variant}
\label{app:model_arch}
CISSN maps each input step through a linear projection to dimension 64, LayerNorm, GELU, and dropout ($0.05$), producing $u_k\in\mathbb{R}^{64}$. Starting from $s_0=0$, an innovation linear layer with bias drives the five-dimensional state $s_k\in\mathbb{R}^5$ via
\begin{equation}
\tilde s_k = A s_{k-1} + B u_k + b_{\mathrm{in}},\qquad
s_k = \tilde s_k + \kappa \tanh\bigl(f([\tilde s_k; u_k])\bigr),
\label{eq:recurrence}
\end{equation}
where $b_{\mathrm{in}}\in\mathbb{R}^5$ is the innovation bias, $f$ is a two-layer width-64 GELU perceptron with spectral normalization and no dropout, and $\kappa$ is a learned positive scale initialized at $\operatorname{softplus}(-4.6)\approx 0.01$. With $u_k$ fixed, the update is Lipschitz in $\tilde s_k$ with upper bound $1+\kappa L_G\|W_2\|_2\|W_1\|_2$, where $L_G\approx 1.13$ is the GELU Lipschitz constant and $W_1,W_2$ are the two weight matrices in $f$. The bound reduces to $1+\kappa L_G$ when both operator norms are at most one. The transition matrix is block-diagonal,
\begin{equation}
A=\operatorname{blkdiag}\bigl(a_L,\;a_T,\;\gamma_{\mathrm{rot}} R(-\omega),\;a_R\bigr),
\qquad R(\omega)=\begin{pmatrix}\cos\omega & -\sin\omega\\ \sin\omega & \cos\omega\end{pmatrix},
\label{eq:transition}
\end{equation}
with $a_L\in(0.85,1)$, $a_T\in(0.70,0.95)$, $\gamma_{\mathrm{rot}}\in(0.80,1)$, and $a_R\in(0,0.40)$ parameterized through scaled sigmoids; the four blocks are referred to informally as level-like, trend-like, seasonal-like, and residual-like without claiming formal identifiability. The frequency $\omega$ is initialized at $2\pi/T$ for the dataset's seasonal period $T$ and remains learnable. The final state $s=s_L$ summarizes the lookback window.

The forecast head combines a linear projection of $s$ with a learned refinement, $\hat y=Ws+b+\beta_{\mathrm{ref}}\,m(s)$. Here $m$ is a two-layer perceptron with 32 hidden units, GELU, and dropout ($0.05$), and $\beta_{\mathrm{ref}}$ starts at $0.1$. With reversible instance normalization (RevIN), each channel $d\in\{1,\dots,D\}$ of the input window is centered and scaled by its window mean and population standard deviation $\sqrt{\operatorname{var}+\varepsilon}$ ($\varepsilon=10^{-5}$), with learned per-channel affine weights $\gamma_d$ and biases $\beta_d$. Denormalization reverses the affine map via $(x-\beta_d)/(\gamma_d+\varepsilon^2)$ (guarding near-zero weights) before restoring the input window statistics; targets never enter these statistics. All main interval results use RevIN. Without RevIN, the centered forecast matrix factors through the 5 state coordinates and 32 hidden activations, so its rank is at most $5+32=37$; RevIN's origin-dependent channel scales remove this bound.

The training objective adds two state-trajectory penalties to the mean squared error. The covariance penalty ($\lambda_{\mathrm{cov}}=1$) is the squared Frobenius norm of the off-diagonal entries of the state correlation matrix, computed by centering each window and pooling steps across windows. The temporal penalty ($\lambda_{\mathrm{temp}}=0.5$) sums four terms: the mean squared first difference of the level-like coordinate; the mean squared second difference of the trend-like coordinate; the mean squared first difference of the seasonal pair's Euclidean radius (internal weight $0.1$); and the batch-averaged squared lag-one autocorrelation of the window-centered residual-like coordinate, normalized by the Burg arithmetic-mean denominator $\frac{1}{2}\overline{r_k^2+r_{k-1}^2}$ (clamped at $10^{-8}$).

To test whether the state improves point accuracy atop a strong baseline, the hybrid model forms $\hat y=\mathrm{DLinear}(x)+Vs'+b_V$. Stage~1 trains DLinear and holds its weights fixed. Stage~2 trains a linear correction head with zero-initialized weights $V$ and bias $b_V$ alongside an anchored state encoder. Relative to the base encoder, the anchored encoder fixes $\omega$ at the dataset period, couples trend into level via $A_{1,2}=a_T$ (1-indexed), and tightens residual decay to $a_R\in(0,0.20)$. Stage~2 also disables the disentanglement penalties ($\lambda_{\mathrm{cov}}=\lambda_{\mathrm{temp}}=0$). Before any Stage~2 update, epoch~0 reproduces DLinear exactly and is a fallback checkpoint if validation loss does not improve (all three ECL seeds improved validation loss, so the fallback never triggered). All three ECL hybrid checkpoints disable both full-model RevIN and state RevIN, so their DLinear bases and correction encoders use no instance normalization.

\subsection{Proof of Proposition~1 and analytical remarks}
\label{app:proof_prop1}
A self-contained proof of \cref{prop:winkler} (\cref{sec:theory}) recalls the standard integral regret identity for quantile scoring functions \citep{gneiting2007strictly,ehm2016quantiles} without continuity or density assumptions on the absolute residual $R = |Y - \hat Y| \ge 0$ with $\mathbb{E}[R]<\infty$. Because $R$ takes values in $\mathbb{R}$, a regular conditional distribution $F_{R\mid\mathcal{G}}$ exists, covering discrete point masses such as Solar's zero-irradiance atom at $R=0$.

\begin{proof}[Proof of \cref{prop:winkler}]
For symmetric intervals $\hat Y \pm q$ with $q \ge 0$, the Winkler score is $S_\alpha(q, r) = 2q + \frac{2}{\alpha}(r - q)_+$. First, observe that for every $r \ge 0$ and all $a, b \ge 0$, the function $u \mapsto (r - u)_+$ is absolutely continuous with almost-everywhere derivative $-\mathbf{1}\{r > u\} = \mathbf{1}\{r \le u\} - 1$, so
\begin{align}
S_\alpha(b, r) - S_\alpha(a, r)
&= 2(b - a) + \frac{2}{\alpha}\bigl[(r - b)_+ - (r - a)_+\bigr] \nonumber\\
&= \frac{2}{\alpha}\int_a^b \bigl(\alpha + \mathbf{1}\{r \le u\} - 1\bigr)\,du
= \frac{2}{\alpha}\int_a^b \bigl(\mathbf{1}\{r \le u\} - (1-\alpha)\bigr)\,du.
\label{eq:fubini_pointwise}
\end{align}
Since $|\mathbf{1}\{R \le u\} - (1-\alpha)| \le 1$, $\mathbb{E}\!\left[\int_{\min(a,b)}^{\max(a,b)} |\mathbf{1}\{R \le u\} - (1-\alpha)|\,du\right] \le \mathbb{E}[|b - a|] < \infty$ whenever $\mathbb{E}[a] < \infty$ and $\mathbb{E}[b] < \infty$. For the lower $(1-\alpha)$-quantile $q^\star(\mathcal{G}) := \inf\{u \ge 0 : F_{R\mid\mathcal{G}}(u) \ge 1-\alpha\}$, every $u \in [0, q^\star(\mathcal{G}))$ satisfies $F_{R\mid\mathcal{G}}(u) < 1-\alpha$, so $\Pr(R > u \mid \mathcal{G}) > \alpha$; integrating over $u\in[0, q^\star(\mathcal{G}))$ yields $\alpha\, q^\star(\mathcal{G}) \le \int_0^{q^\star(\mathcal{G})} \Pr(R > u \mid \mathcal{G})\,du \le \mathbb{E}[R \mid \mathcal{G}]$ a.s., hence $\mathbb{E}[q^\star(\mathcal{G})] \le \alpha^{-1}\mathbb{E}[R] < \infty$.

Applying Fubini's theorem conditional on $\mathcal{G}$ with $a = q^\star(\mathcal{G})$ and any $\mathcal{G}$-measurable $b = q \ge 0$ satisfying $\mathbb{E}[q] < \infty$ gives
\begin{equation}
\mathbb{E}\bigl[S_\alpha(q, R) - S_\alpha(q^\star(\mathcal{G}), R) \mid \mathcal{G}\bigr]
= \frac{2}{\alpha}\int_{q^\star(\mathcal{G})}^{q}
\bigl(F_{R\mid\mathcal{G}}(u) - (1-\alpha)\bigr)\,du.
\label{eq:cond_regret}
\end{equation}
If $q \ge q^\star(\mathcal{G})$, right-continuity and monotonicity of $F_{R\mid\mathcal{G}}$ imply $F_{R\mid\mathcal{G}}(u) \ge F_{R\mid\mathcal{G}}(q^\star(\mathcal{G})) \ge 1-\alpha$ for all $u \in [q^\star(\mathcal{G}), q]$, so the integral is non-negative. If $q < q^\star(\mathcal{G})$, minimality of $q^\star(\mathcal{G})$ implies $F_{R\mid\mathcal{G}}(u) < 1-\alpha$ for every $u \in [q, q^\star(\mathcal{G}))$, and reversing the integration limits makes the integral non-negative again. Taking unconditional expectations proves the first claim.

Finally, because $q^{\mathrm{flat}} = q^\star(\{\emptyset,\Omega\})$ is measurable with respect to $\sigma(P)$ and both $q^\star(P)$ and $q^\star(C)$ are measurable with respect to $\sigma(P, C)$, applying \cref{eq:cond_regret} three times guarantees $\Delta_{\mathrm{cal}} \ge 0$, $\Delta_{C\mid P} \ge 0$, and $\Delta_{P\mid C} \ge 0$. Adding and subtracting $\mathbb{E}[S_\alpha(q^\star(P), R)]$ and $\mathbb{E}[S_\alpha(q^\star(P, C), R)]$ yields the two exact decompositions in \cref{sec:theory}.
\end{proof}

\paragraph{Convex subdifferential coverage slope under arbitrary shift and atoms.}
For any test distribution $P_{\mathrm{test}}$ with $\mathbb{E}_{\mathrm{test}}[R] < \infty$, the map $q \mapsto S_\alpha(q, r)$ is convex for every $r \ge 0$, so $g(q) := \mathbb{E}_{\mathrm{test}}[S_\alpha(q, R)]$ is finite and convex on $[0,\infty)$. By \cref{eq:fubini_pointwise} and dominated convergence as $\delta \downarrow 0$,
\[
\frac{g(q+\delta)-g(q)}{\delta}
= \frac{2}{\alpha}\int_0^1 \bigl(F_{\mathrm{test}}(q + s \delta) - (1-\alpha)\bigr)\,ds
\xrightarrow[\delta\downarrow 0]{} \frac{2}{\alpha}\bigl(F_{\mathrm{test}}(q) - (1-\alpha)\bigr),
\]
using right-continuity of $F_{\mathrm{test}}$, which yields the exact right derivative $\partial_+ g(q) = \frac{2}{\alpha}(\Pr_{\mathrm{test}}(R \le q) - (1-\alpha))$ for all $q \ge 0$. For $q > 0$, taking $\delta \uparrow 0$ similarly uses left-limits to yield $\partial_- g(q) = \frac{2}{\alpha}(\Pr_{\mathrm{test}}(R < q) - (1-\alpha))$. For Flat scaled, which multiplies fixed cell half-widths $q_{h,d} \ge 0$ by one scalar $\rho > 0$, summing the chain rule across all $H D$ cells gives
\[
\partial_+ \bar S_\alpha(\rho)
= \frac{2}{\alpha H D}\sum_{h=1}^H \sum_{d=1}^D q_{h,d}
\bigl(\Pr_{\mathrm{test}}(R_{h,d} \le \rho\,q_{h,d}) - (1-\alpha)\bigr).
\]
Each cell enters the sum with weight $q_{h,d}$, and zero-width cells contribute zero. If the sum is negative at $\rho=1$, convexity implies $\partial_-\bar S_\alpha(1)\le\partial_+\bar S_\alpha(1)<0$, so uniform narrowing ($\rho<1$) raises the expected test Winkler score. Unweighted marginal coverage alone does not determine the sign of the sum.

\paragraph{Finite-sample cost of fine bins in split CP.}
In a group of $n_g$ calibration windows at nominal level $\alpha$, split CP selects order statistic $k = \lceil (n_g + 1)(1 - \alpha) \rceil$ (capped at $n_g$). At $\alpha = 0.1$ and $n_g = 24$ (matching Weather's 144-bin Phase partition, which holds 24--25 windows per slot in $\mathcal{D}_{\mathrm{q}}$), $k = \lceil 25 \times 0.9 \rceil = 23$. This rank selects the $23/24 = 95.8\%$ in-sample empirical rank and gives a $23/25 = 92.0\%$ expected coverage bound under exchangeability. Within a fixed calibration sample, a higher rank can only increase the half-width or leave it unchanged. The effect on the test score depends on the test residuals. With five coarse bins ($n_g\approx 700$), the rank exceeds $90\%$ by $100(631/700-0.90)=0.14$ percentage points in the calibration sample and $100(631/701-0.90)=0.014$ percentage points in the exchangeable bound. At $H=336$, 144-bin Phase changed the score relative to Flat paired by \rel{\FollowupWeatherLongPhaseRelFlat} on Weather and \rel{\ClusterSolarLongPhaseRelFlat} on Solar. The two datasets have similar calibration counts per phase.

\clearpage
\section{Point accuracy, hybrid model, and additional Solar baselines}
\label{sec:point}
\Cref{tab:point} extends the point-forecast comparisons in \cref{sec:strong_forecaster}. It reports test MSE with RevIN as mean and standard deviation across three fits. CISSN had the lowest MSE in \CissnBestCells{} of the \PointCells{} settings with comparators and trailed DLinear in \CissnTrailsDlinearCells{} of \CissnDlinearCells{} (median ratio \CissnOverDlinearMedian, range \CissnOverDlinearMin--\CissnOverDlinearMax). It beat DLinear only on \CissnBeatsDlinearCells{} Weather horizons where PatchTST-lite was best. On ECL daily origins, CISSN had higher MSE than DLinear (\EclMseCissnLong{} vs.\ \EclMseDlinearLong{} at $H=336$, ratio \EclCissnOverDlinearLong{}) and PatchTST-lite (\EclMsePatchtstLong{}, ratio \EclCissnOverPatchtstLong{}), with the same ordering at $H=96$ (ratios \EclCissnOverDlinearShort{} and \EclCissnOverPatchtstShort{}). MC-Dropout and the deep ensemble tracked CISSN closely because they share its backbone. DLinear uses a moving-average kernel of size 25. PatchTST-lite is a channel-independent pre-norm Transformer encoder (3 layers, $d_{\mathrm{model}}=64$, 8 heads, feedforward width 256, patch length 16, stride 8, dropout 0.05, no positional embeddings) with a flattened linear head. DeepState-lite has no RevIN variant and appears without RevIN in \cref{app:deepstate}.

Across the \PrimaryOrigins{} ECL test origins, centered RevIN CISSN forecasts needed rank \RankCissnCentered{} to retain 99\% of their energy, whereas no-RevIN hybrid forecasts needed rank \RankHybridCentered{} (the two figures use different normalization settings and are compared descriptively). Targets needed rank \RankTrueCentered{}, near the ceiling of \PrimaryOrigins{} origins, so that value reflects sample size as much as intrinsic dimension.

\begin{table}[!htbp]
\centering
\caption{Test MSE with RevIN. Entries are means with standard deviations over three fits.
Bold marks the lowest mean in a row. $^\dagger$Shares the CISSN backbone. $^\S$ETTh1 results informed model selection.}
\label{tab:point}
\footnotesize
\resizebox{\linewidth}{!}{\begin{tabular}{lrrrrrr}
\toprule
Dataset & $H$ & CISSN & DLinear & PatchTST-lite & MC-Dropout$^\dagger$ & Deep Ens.$^\dagger$ \\
\midrule
ECL & 96 & 0.254 {\scriptsize(0.011)} & 0.200 {\scriptsize(0.000)} & \textbf{0.164} {\scriptsize(0.000)} & 0.249 {\scriptsize(0.002)} & 0.247 {\scriptsize(0.002)} \\
ECL & 336 & 0.274 {\scriptsize(0.006)} & 0.217 {\scriptsize(0.000)} & \textbf{0.194} {\scriptsize(0.000)} & 0.274 {\scriptsize(0.004)} & 0.269 {\scriptsize(0.002)} \\
ETTh2 & 24 & 0.660 {\scriptsize(0.008)} & \textbf{0.426} {\scriptsize(0.000)} & 0.452 {\scriptsize(0.005)} & 0.655 {\scriptsize(0.013)} & 0.617 {\scriptsize(0.007)} \\
ETTh2 & 96 & 0.920 {\scriptsize(0.011)} & \textbf{0.770} {\scriptsize(0.000)} & 0.788 {\scriptsize(0.030)} & 0.919 {\scriptsize(0.004)} & 0.893 {\scriptsize(0.006)} \\
ETTh2 & 192 & 1.137 {\scriptsize(0.016)} & 1.026 {\scriptsize(0.000)} & \textbf{1.016} {\scriptsize(0.013)} & 1.135 {\scriptsize(0.011)} & 1.107 {\scriptsize(0.007)} \\
ETTh2 & 336 & 1.288 {\scriptsize(0.014)} & \textbf{1.216} {\scriptsize(0.001)} & 1.224 {\scriptsize(0.072)} & 1.295 {\scriptsize(0.015)} & 1.260 {\scriptsize(0.004)} \\
ETTh2 & 720 & 1.318 {\scriptsize(0.013)} & \textbf{1.232} {\scriptsize(0.002)} & 1.236 {\scriptsize(0.015)} & 1.320 {\scriptsize(0.022)} & 1.300 {\scriptsize(0.027)} \\
Weather & 96 & 0.189 {\scriptsize(0.001)} & 0.199 {\scriptsize(0.000)} & \textbf{0.172} {\scriptsize(0.002)} & 0.190 {\scriptsize(0.002)} & 0.186 {\scriptsize(0.000)} \\
Weather & 192 & 0.240 {\scriptsize(0.002)} & 0.248 {\scriptsize(0.000)} & \textbf{0.223} {\scriptsize(0.000)} & 0.240 {\scriptsize(0.002)} & 0.235 {\scriptsize(0.001)} \\
Weather & 336 & 0.301 {\scriptsize(0.002)} & 0.305 {\scriptsize(0.000)} & \textbf{0.286} {\scriptsize(0.000)} & 0.302 {\scriptsize(0.002)} & 0.297 {\scriptsize(0.001)} \\
Weather & 720 & 0.390 {\scriptsize(0.001)} & 0.389 {\scriptsize(0.000)} & \textbf{0.378} {\scriptsize(0.002)} & 0.390 {\scriptsize(0.000)} & 0.386 {\scriptsize(0.002)} \\
Exchange & 96 & 0.160 {\scriptsize(0.011)} & \textbf{0.114} {\scriptsize(0.000)} & 0.120 {\scriptsize(0.002)} & 0.161 {\scriptsize(0.012)} & 0.153 {\scriptsize(0.001)} \\
Exchange & 192 & 0.280 {\scriptsize(0.009)} & \textbf{0.232} {\scriptsize(0.000)} & 0.246 {\scriptsize(0.003)} & 0.278 {\scriptsize(0.011)} & 0.275 {\scriptsize(0.003)} \\
Exchange & 336 & 0.483 {\scriptsize(0.025)} & \textbf{0.430} {\scriptsize(0.001)} & 0.468 {\scriptsize(0.010)} & 0.483 {\scriptsize(0.024)} & 0.476 {\scriptsize(0.014)} \\
Exchange & 720 & 1.321 {\scriptsize(0.027)} & \textbf{1.183} {\scriptsize(0.001)} & 1.326 {\scriptsize(0.006)} & 1.325 {\scriptsize(0.035)} & 1.288 {\scriptsize(0.009)} \\
ETTh1$^\S$ & 24 & 0.564 {\scriptsize(0.011)} & 0.398 {\scriptsize(0.001)} & \textbf{0.396} {\scriptsize(0.001)} & 0.564 {\scriptsize(0.010)} & 0.537 {\scriptsize(0.004)} \\
ETTh1$^\S$ & 96 & 0.645 {\scriptsize(0.020)} & \textbf{0.496} {\scriptsize(0.000)} & 0.499 {\scriptsize(0.006)} & 0.647 {\scriptsize(0.014)} & 0.635 {\scriptsize(0.010)} \\
ETTh1$^\S$ & 192 & 0.683 {\scriptsize(0.007)} & \textbf{0.565} {\scriptsize(0.001)} & 0.572 {\scriptsize(0.006)} & 0.689 {\scriptsize(0.014)} & 0.680 {\scriptsize(0.008)} \\
ETTh1$^\S$ & 336 & 0.733 {\scriptsize(0.013)} & \textbf{0.621} {\scriptsize(0.001)} & 0.625 {\scriptsize(0.010)} & 0.737 {\scriptsize(0.013)} & 0.725 {\scriptsize(0.011)} \\
ETTh1$^\S$ & 720 & 0.745 {\scriptsize(0.006)} & \textbf{0.617} {\scriptsize(0.000)} & 0.674 {\scriptsize(0.047)} & 0.745 {\scriptsize(0.010)} & 0.734 {\scriptsize(0.010)} \\
\bottomrule
\end{tabular}
}
\end{table}

\Cref{tab:hybrid} reports the prespecified ECL ($H=336$) test of the hybrid model against its own fixed DLinear base on identical origins. Checkpoint reloads reproduced stored forecasts within \HybridMaxDrift{} (Drift, maximum absolute difference). The hybrid beat its base on \HybridSeedsBetter{} of 3 seeds and raised MSE by \rel{\HybridMeanRatio} on average, with a worst-channel degradation of \rel{\HybridWorstFeature}. The validation gain that selected it on ETTh1 (\rel{\SelHybridAnchored}) did not transfer to ECL. Component ablations of CISSN ran in the unnormalized no-RevIN grid (\cref{app:ablation}) and support no claim about the RevIN results.

\begin{table}[!htbp]
\centering
\caption{Hybrid model against its fixed DLinear base on ECL ($H=336$, no RevIN). Change is
relative MSE change (positive means hybrid is worse); Drift is maximum absolute reload difference.}
\label{tab:hybrid}
\footnotesize
\resizebox{\linewidth}{!}{\begin{tabular}{rrrrrrrr}
\toprule
Seed & Origins & Base MSE & Hybrid MSE & Change & Channels improved & Worst channel & Drift \\
\midrule
42 & 206 & 0.2135 & 0.2152 & +0.76\% & 106/321 & +95.7\% & 1.1e-06 \\
123 & 206 & 0.2134 & 0.2174 & +1.89\% & 87/321 & +82.4\% & 8.3e-07 \\
456 & 206 & 0.2136 & 0.2219 & +3.93\% & 139/321 & +169.1\% & 9.5e-07 \\
\bottomrule
\end{tabular}
}
\end{table}

\Cref{tab:solar_baselines} reports an additional Solar comparison from separate NVIDIA~GeForce RTX~5080 Laptop GPU fits. Each forecaster used its full calibration set at $\alpha=0.1$ without CISSN state conditioning, whereas the matched comparisons in \cref{sec:strong_forecaster} use a separate set of NVIDIA~H100 fits under a shared conditioning design.

\begin{table}[!htbp]
\centering
\caption{Additional Solar baselines fitted with RevIN.
Means are over \SolarBaselineSeeds{} fits, with sample MSE standard deviations in parentheses. Intervals use the full calibration set at $\alpha=0.1$ (nominal cellwise coverage \SolarBaselineNominalCoverage). Errors, width, and Winkler score use per-channel training-standardized units; seed SD is not a confidence interval.}
\label{tab:solar_baselines}
\footnotesize
\resizebox{\linewidth}{!}{% Generated by manuscript/analysis/build_solar_baselines.py. Do not edit.
\begin{tabular}{lrrrrrr}
\toprule
Model & $H$ & MAE & MSE (SD) & Coverage & Width & Winkler \\
\midrule
DLinear & 96 & 0.324 & 0.297 (0.000) & 0.884 & 1.544 & 2.744 \\
PatchTST-lite & 96 & 0.244 & 0.197 (0.004) & 0.876 & 1.270 & 2.313 \\
DLinear & 336 & 0.357 & 0.374 (0.000) & 0.865 & 1.615 & 3.224 \\
PatchTST-lite & 336 & 0.275 & 0.243 (0.007) & 0.849 & 1.318 & 2.616 \\
\bottomrule
\end{tabular}
}
\end{table}

\clearpage
\section{Interval results and bootstrap sensitivity}
\label{app:secondary}

\begin{figure}[!htbp]
\centering
\includegraphics[width=0.92\linewidth]{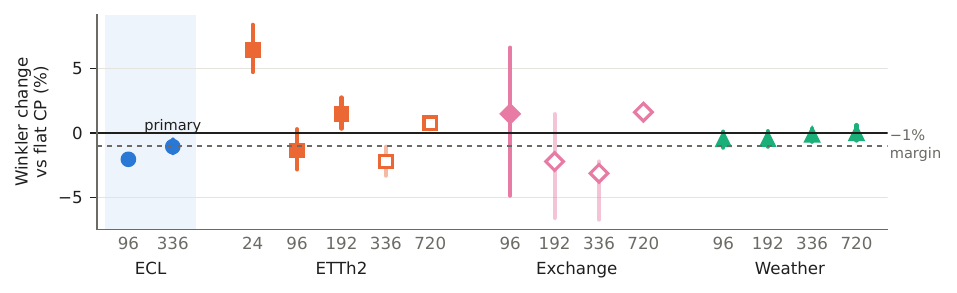}
\caption{Relative Winkler change of cluster SCCP against flat CP (95\% moving-block CIs) across
ECL, ETTh2, Weather, and Exchange. Hollow markers indicate fewer than ten bootstrap blocks. The dashed line marks the $-1\%$ margin. The Solar difference (\rel{\SolarOneRel}) is reported in \cref{tab:confirmatory}.}
\label{fig:forest}
\end{figure}

\begin{figure}[!htbp]
\centering
\includegraphics[width=3.2in]{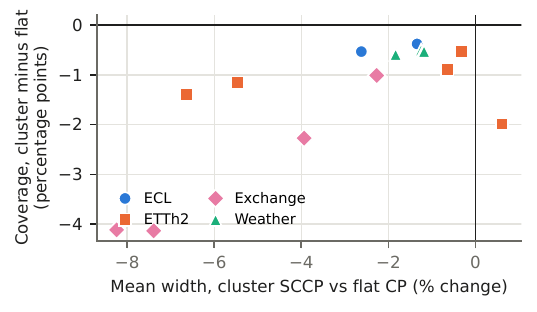}
\caption{Mean width change versus marginal coverage change for cluster SCCP against flat CP
across the \AllCells{} settings on ECL, ETTh2, Weather, and Exchange.}
\label{fig:trade}
\end{figure}

The dataset--horizon results in \cref{tab:exposed,tab:trade,tab:interval_summary,fig:forest,fig:trade} extend the state-versus-flat comparisons in \cref{sec:confirmatory}. \Cref{tab:phase6_sensitivity,fig:origin_difference} show how the ECL and Solar results vary with the bootstrap specification and across the test period.

\begin{table}[!htbp]
\centering
\caption{Relative Winkler change of cluster SCCP against Flat paired on ETTh2, Weather,
and Exchange (95\% moving-block CIs). The comparisons reuse evaluated test splits. $^\ast$Fewer than ten bootstrap blocks.}
\label{tab:exposed}
\footnotesize
\resizebox{\linewidth}{!}{\begin{tabular}{lrrrrrrlc}
\toprule
Dataset & $H$ & Origins & Block & Blocks & Flat CP & Rel. (\%) & 95\% CI (\%) & Seeds \\
\midrule
ETTh2 & 24 & 2857 & 24 & 119.0 & 4.072 & +6.42 & [+4.71, +8.38] & 0/3 \\
ETTh2 & 96 & 2785 & 96 & 29.0 & 4.985 & -1.35 & [-2.83, +0.29] & 3/3 \\
ETTh2 & 192 & 2689 & 192 & 14.0 & 5.586 & +1.47 & [+0.33, +2.75] & 1/3 \\
ETTh2 & 336 & 2545 & 336 & 7.6$^\ast$ & 7.655 & -2.21 & [-3.31, -1.07] & 2/3 \\
ETTh2 & 720 & 2161 & 720 & 3.0$^\ast$ & 8.984 & +0.75 & [+0.28, +1.24] & 0/3 \\
Exchange & 96 & 1424 & 96 & 14.8 & 2.476 & +1.48 & [-4.86, +6.61] & 0/3 \\
Exchange & 192 & 1328 & 192 & 6.9$^\ast$ & 3.409 & -2.22 & [-6.59, +1.45] & 3/3 \\
Exchange & 336 & 1184 & 336 & 3.5$^\ast$ & 4.052 & -3.13 & [-6.72, -2.22] & 3/3 \\
Exchange & 720 & 800 & 720 & 1.1$^\ast$ & 6.021 & +1.61 & [+1.50, +1.72] & 0/3 \\
Weather & 96 & 10445 & 96 & 108.8 & 1.988 & -0.50 & [-1.14, +0.10] & 3/3 \\
Weather & 192 & 10349 & 192 & 53.9 & 2.268 & -0.48 & [-1.07, +0.13] & 2/3 \\
Weather & 336 & 10205 & 336 & 30.4 & 2.559 & -0.15 & [-0.69, +0.33] & 2/3 \\
Weather & 720 & 9821 & 720 & 13.6 & 2.909 & -0.04 & [-0.60, +0.61] & 2/3 \\
\bottomrule
\end{tabular}
}
\end{table}

\begin{table}[!htbp]
\centering
\caption{Width, marginal coverage, and state-norm bin coverage of cluster SCCP against flat CP
per cell. $\Delta$ cov.\ is cluster SCCP minus flat CP coverage; Bin gap is worst-bin coverage minus the method's own marginal coverage; Max dev.\ is the largest absolute bin deviation from nominal $0.90$. $^\S$ETTh1 results informed model selection.}
\label{tab:trade}
\footnotesize
\resizebox{\linewidth}{!}{\begin{tabular}{lrrrrrrrr}
\toprule
Dataset & $H$ & Winkler (\%) & Width (\%) & $\Delta$ cov. & Bin gap & Bin gap flat & Max dev. & Max dev. flat \\
\midrule
ECL & 96 & -2.05 & -2.62 & -0.005 & -0.196 & -0.200 & 0.205 & 0.204 \\
ECL & 336 & -1.07 & -1.34 & -0.004 & -0.009 & -0.008 & 0.018 & 0.014 \\
ETTh2 & 24 & +6.42 & +0.61 & -0.020 & -0.014 & -0.016 & 0.023 & 0.034 \\
ETTh2 & 96 & -1.35 & -6.64 & -0.014 & -0.018 & -0.016 & 0.022 & 0.023 \\
ETTh2 & 192 & +1.47 & -0.65 & -0.009 & -0.039 & -0.024 & 0.042 & 0.022 \\
ETTh2 & 336 & -2.21 & -5.46 & -0.012 & -0.012 & -0.008 & 0.020 & 0.017 \\
ETTh2 & 720 & +0.75 & -0.32 & -0.005 & -0.029 & -0.028 & 0.051 & 0.045 \\
Weather & 96 & -0.50 & -1.83 & -0.006 & -0.009 & -0.008 & 0.046 & 0.049 \\
Weather & 192 & -0.48 & -1.25 & -0.005 & -0.005 & -0.005 & 0.042 & 0.046 \\
Weather & 336 & -0.15 & -1.19 & -0.005 & -0.005 & -0.005 & 0.037 & 0.042 \\
Weather & 720 & -0.04 & -1.18 & -0.005 & -0.009 & -0.009 & 0.031 & 0.036 \\
Exchange & 96 & +1.48 & -3.93 & -0.023 & -0.018 & -0.012 & 0.024 & 0.026 \\
Exchange & 192 & -2.22 & -7.39 & -0.041 & -0.038 & -0.023 & 0.057 & 0.073 \\
Exchange & 336 & -3.13 & -8.24 & -0.041 & -0.021 & -0.012 & 0.052 & 0.091 \\
Exchange & 720 & +1.61 & -2.27 & -0.010 & -0.019 & -0.014 & 0.122 & 0.107 \\
ETTh1$^\S$ & 24 & -3.47 & -2.06 & -0.006 & -0.006 & -0.007 & 0.027 & 0.021 \\
ETTh1$^\S$ & 96 & -3.56 & -2.95 & -0.010 & -0.006 & -0.006 & 0.022 & 0.012 \\
ETTh1$^\S$ & 192 & -4.68 & -2.90 & -0.006 & -0.009 & -0.005 & 0.023 & 0.013 \\
ETTh1$^\S$ & 336 & -3.61 & -2.26 & -0.003 & -0.013 & -0.008 & 0.025 & 0.017 \\
ETTh1$^\S$ & 720 & -2.67 & -2.18 & -0.008 & -0.003 & -0.005 & 0.012 & 0.006 \\
\bottomrule
\end{tabular}
}
\end{table}

\begin{table}[!htbp]
\centering
\caption{Winkler score, marginal coverage (Cov., with 95\% block-bootstrap CI for cluster SCCP),
worst state-norm bin coverage, and forecast-to-target variance ratio (VR) of the three split calibrators per cell (mean over three seeds; scalar geometry for state-scaled CP). Solar is reported in \cref{tab:confirmatory}. $^\ast$Fewer than ten bootstrap blocks. $^\S$ETTh1 results informed model selection.}
\label{tab:interval_summary}
\footnotesize
\resizebox{\linewidth}{!}{\begin{tabular}{lrrrrrlrrrr}
\toprule
Dataset & $H$ & Flat & Cluster & Scalar $\sigma$ & Cov. & Cov. 95\% CI & Cov. flat & Worst bin & Worst bin flat & VR \\
\midrule
ECL & 96 & 2.255 & 2.208 & 2.258 & 0.891 & [0.880, 0.902] & 0.896 & 0.695 & 0.696 & 0.77 \\
ECL & 336 & 2.394 & 2.368 & 2.396 & 0.890 & [0.879, 0.903] & 0.894 & 0.882 & 0.886 & 0.78 \\
ETTh2 & 24 & 4.072 & 4.333 & 4.414 & 0.900 & [0.881, 0.917] & 0.920 & 0.886 & 0.904 & 0.94 \\
ETTh2 & 96 & 4.985 & 4.918 & 5.409 & 0.899 & [0.865, 0.926] & 0.913 & 0.881 & 0.897 & 0.93 \\
ETTh2 & 192 & 5.586 & 5.668 & 5.886 & 0.897 & [0.860, 0.932] & 0.906 & 0.858 & 0.882 & 0.92 \\
ETTh2 & 336 & 7.655 & 7.485 & 8.155 & 0.893 & [0.857, 0.936]$^\ast$ & 0.904 & 0.880 & 0.896 & 0.94 \\
ETTh2 & 720 & 8.984 & 9.051 & 9.530 & 0.878 & [0.852, 0.905]$^\ast$ & 0.883 & 0.849 & 0.855 & 0.98 \\
Weather & 96 & 1.988 & 1.978 & 1.989 & 0.936 & [0.927, 0.945] & 0.942 & 0.928 & 0.934 & 0.83 \\
Weather & 192 & 2.268 & 2.257 & 2.273 & 0.936 & [0.923, 0.948] & 0.941 & 0.931 & 0.936 & 0.83 \\
Weather & 336 & 2.559 & 2.556 & 2.559 & 0.933 & [0.914, 0.952] & 0.938 & 0.928 & 0.933 & 0.81 \\
Weather & 720 & 2.909 & 2.908 & 2.909 & 0.923 & [0.898, 0.951] & 0.929 & 0.914 & 0.919 & 0.78 \\
Exchange & 96 & 2.476 & 2.512 & 2.337 & 0.895 & [0.886, 0.912] & 0.918 & 0.877 & 0.906 & 0.99 \\
Exchange & 192 & 3.409 & 3.334 & 3.304 & 0.916 & [0.903, 0.946]$^\ast$ & 0.957 & 0.877 & 0.934 & 1.02 \\
Exchange & 336 & 4.052 & 3.925 & 4.429 & 0.939 & [0.918, 0.966]$^\ast$ & 0.981 & 0.918 & 0.969 & 1.03 \\
Exchange & 720 & 6.021 & 6.117 & 6.026 & 0.797 & [0.797, 0.801]$^\ast$ & 0.807 & 0.778 & 0.793 & 0.94 \\
ETTh1$^\S$ & 24 & 3.118 & 3.010 & 3.122 & 0.880 & [0.871, 0.888] & 0.886 & 0.873 & 0.879 & 0.62 \\
ETTh1$^\S$ & 96 & 3.461 & 3.337 & 3.463 & 0.883 & [0.871, 0.895] & 0.894 & 0.878 & 0.888 & 0.60 \\
ETTh1$^\S$ & 192 & 3.780 & 3.603 & 3.785 & 0.886 & [0.874, 0.901] & 0.892 & 0.877 & 0.887 & 0.59 \\
ETTh1$^\S$ & 336 & 3.968 & 3.825 & 3.973 & 0.888 & [0.878, 0.905]$^\ast$ & 0.891 & 0.875 & 0.883 & 0.59 \\
ETTh1$^\S$ & 720 & 3.769 & 3.668 & 3.778 & 0.891 & [0.885, 0.899]$^\ast$ & 0.899 & 0.888 & 0.894 & 0.64 \\
\bottomrule
\end{tabular}
}
\end{table}

\subsection{Block-length and ratio-of-means bootstrap sensitivity}
\label{app:phase6}
\begin{figure}[!htbp]
\centering
\includegraphics[width=\linewidth]{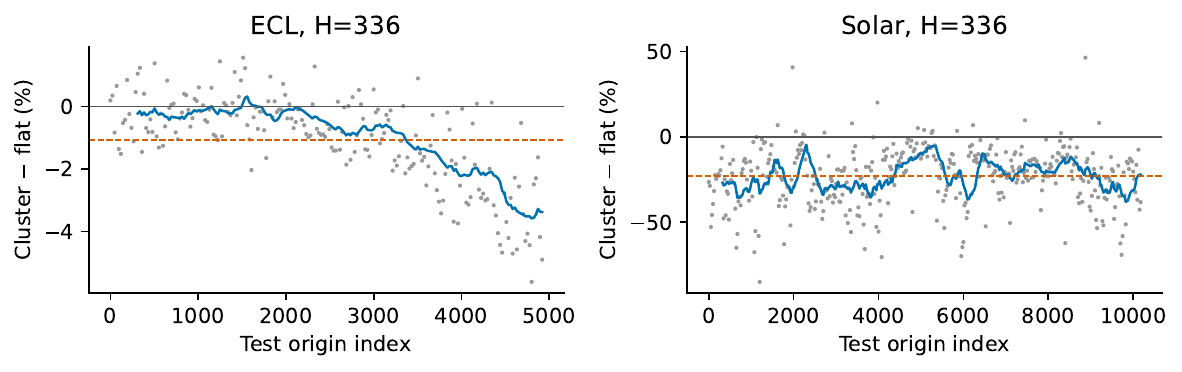}
\caption{Per-origin Winkler difference (cluster SCCP minus flat CP as a percentage of the flat
CP mean) across confirmatory test origins at $H=336$ (gray), with a one-block moving average (blue) and full-split mean (dashed). Across chronological thirds of the test split, ECL differences were \rel{\OriginEclThirdOne}, \rel{\OriginEclThirdTwo}, and \rel{\OriginEclThirdThree}, while Solar differences were \rel{\OriginSolarThirdOne}, \rel{\OriginSolarThirdTwo}, and \rel{\OriginSolarThirdThree}.}
\label{fig:origin_difference}
\end{figure}

The prespecified confirmatory estimator (\cref{sec:analysis}) divides each bootstrap mean paired difference by the fixed observed flat CP mean score at block multiplier $m=1$. To test sensitivity to block length and denominator uncertainty, \cref{tab:phase6_sensitivity} reports 95\% moving-block intervals with blocks of $\lceil mH/\text{stride}\rceil$ origins for $m\in\{1,2,4\}$. It lists both the fixed-denominator estimator and a ratio-of-means estimator that resamples numerator and denominator jointly (5000 resamples, seed 0). Every upper bound stays below zero across all nine rows. At $m=4$, ECL primary (\rel{\PhaseSixEclPrimaryRel}, \PhaseSixEclPrimaryMFourBlocks{} blocks) spans \rel{\PhaseSixEclPrimaryMFourLo} to \rel{\PhaseSixEclPrimaryMFourHi} (fixed denominator) and \rel{\PhaseSixEclPrimaryMFourRatioLo} to \rel{\PhaseSixEclPrimaryMFourRatioHi} (ratio of means). Under ratio-of-means resampling at $m=4$, Solar E1 (\rel{\PhaseSixSolarEOneRel}, \PhaseSixSolarEOneMFourBlocks{} blocks) spans \rel{\PhaseSixSolarEOneMFourRatioLo} to \rel{\PhaseSixSolarEOneMFourRatioHi}, and Solar E2 (\rel{\PhaseSixSolarETwoRel}) spans \rel{\PhaseSixSolarETwoMFourRatioLo} to \rel{\PhaseSixSolarETwoMFourRatioHi}. Solar ratio-of-means intervals are narrower than fixed-denominator intervals because paired cluster SCCP and flat CP scores covary across daily cycles, which cancels common denominator variance. \Cref{fig:origin_difference} plots per-origin confirmatory differences over time: ECL's gain concentrates in the final third of the test split (\rel{\OriginEclThirdOne}, \rel{\OriginEclThirdTwo}, \rel{\OriginEclThirdThree}), whereas Solar's reduction stays nearly flat (\rel{\OriginSolarThirdOne}, \rel{\OriginSolarThirdTwo}, \rel{\OriginSolarThirdThree}).

\begin{table}[!htbp]
\centering
\caption{Bootstrap sensitivity for the confirmatory outcomes at $H=336$ across block
multipliers $m\in\{1,2,4\}$ (5000 moving-block resamples, seed 0). Fixed-denom holds the mean flat CP denominator constant as prespecified; Ratio-of-means resamples numerator and denominator jointly. $^\ast$Fewer than ten bootstrap blocks.}
\label{tab:phase6_sensitivity}
\footnotesize
\resizebox{\linewidth}{!}{% Generated by manuscript/analysis/build_phase6.py. Do not edit.
\begin{tabular}{lrrrrll}
\toprule
Outcome & Mult. & Block & Blocks & Mean (\%) & Fixed-denom 95\% CI (\%) & Ratio-of-means 95\% CI (\%) \\
\midrule
ECL primary (cluster SCCP) & 1 & 14 & 14.7 & -1.07 & [-1.57, -0.51] & [-1.61, -0.51] \\
ECL primary (cluster SCCP) & 2 & 28 & 7.4$^\ast$ & -1.07 & [-1.62, -0.35] & [-1.68, -0.34] \\
ECL primary (cluster SCCP) & 4 & 56 & 3.7$^\ast$ & -1.07 & [-1.61, -0.22] & [-1.69, -0.21] \\
Solar E1 (cluster SCCP) & 1 & 14 & 29.1 & -23.1 & [-25.6, -20.0] & [-24.4, -21.4] \\
Solar E1 (cluster SCCP) & 2 & 27 & 15.1 & -23.1 & [-25.7, -19.4] & [-24.2, -21.5] \\
Solar E1 (cluster SCCP) & 4 & 54 & 7.6$^\ast$ & -23.1 & [-25.1, -19.0] & [-23.8, -21.3] \\
Solar E2 (state-scaled CP) & 1 & 14 & 29.1 & -25.3 & [-28.8, -21.6] & [-27.1, -23.4] \\
Solar E2 (state-scaled CP) & 2 & 27 & 15.1 & -25.3 & [-29.0, -20.7] & [-26.9, -23.3] \\
Solar E2 (state-scaled CP) & 4 & 54 & 7.6$^\ast$ & -25.3 & [-28.8, -19.9] & [-26.6, -23.0] \\
\bottomrule
\end{tabular}
}
\end{table}

\clearpage
\section{Calendar diagnostics, paired forecasters, and adaptive conformal inference}
\label{app:followup}

These tables extend Sections~\ref{sec:followup}--\ref{sec:aci} with calendar diagnostics, calibration group counts, paired forecaster results, and adaptive conformal inference (ACI) with and without clipping. The comparisons reuse evaluated test splits and are descriptive.

\begin{table}[!htbp]
\centering
\caption{Calendar diagnostics at $\alpha=0.1$. Prof.\ $r$, explained variance, and the
Flat scaled multiplier range $\rho$ use calibration data. Coarse phase, K-means, and Level-rank report second-half between-phase variance explained by five groups fitted on the first half. Chance uses random groups. Phase NMI and the residual associations use test origins. R-NMI uses origin-mean, first-step ($h=1$), or step-averaged residuals. Cond.\ AMI denotes within-bin adjusted mutual information. Gain $r$ averages the per-fit Pearson correlations between the two per-origin score differences, State minus Flat paired and Phase minus Flat paired. A dash marks an unavailable estimate.}
\label{tab:supp_calendar}
\scriptsize
\resizebox{\linewidth}{!}{\begin{tabular}{lrlrrrrrrrrrrrrl}
\toprule
Dataset & $H$ & Forecaster & Per. & Prof.\ $r$ & Coarse phase & K-means & Level-rank & Chance & Phase NMI & Orig.\ R-NMI & $h=1$ R-NMI & Step R-NMI & Cond.\ AMI & Gain $r$ & Flat $\rho$ \\
\midrule
ECL & 96 & CISSN & 24 & 0.87 & 0.700 & 0.698 & 0.334 & 0.17 & 0.506 & 0.021 & -- & -- & -- & +0.642 & 0.86--0.86 \\
ECL & 96 & DLinear & 24 & 0.96 & 0.826 & 0.831 & 0.423 & 0.17 & 0.506 & 0.016 & -- & -- & -- & +0.505 & 0.88--0.88 \\
ECL & 96 & PatchTST-lite & 24 & 0.95 & 0.819 & 0.821 & 0.534 & 0.17 & 0.506 & 0.024 & -- & -- & -- & +0.363 & 0.88--0.88 \\
ECL & 336 & CISSN & 24 & 0.85 & 0.710 & 0.701 & 0.258 & 0.17 & 0.407 & 0.035 & -- & -- & -- & +0.536 & 0.86--0.86 \\
ECL & 336 & DLinear & 24 & 0.95 & 0.829 & 0.831 & 0.446 & 0.17 & 0.407 & 0.028 & -- & -- & -- & +0.314 & 0.86--0.86 \\
ECL & 336 & PatchTST-lite & 24 & 0.95 & 0.825 & 0.826 & 0.529 & 0.17 & 0.407 & 0.030 & -- & -- & -- & +0.284 & 0.88--0.88 \\
Solar & 96 & CISSN & 144 & 0.99 & 0.823 & 0.823 & 0.474 & 0.03 & 0.417 & 0.192 & 0.240 & 0.244 & +0.068 & +0.756 & 1.02--1.04 \\
Solar & 96 & DLinear & 144 & 0.99 & 0.830 & 0.859 & 0.441 & 0.03 & 0.417 & 0.186 & 0.230 & 0.198 & +0.088 & +0.772 & 1.00--1.00 \\
Solar & 96 & PatchTST-lite & 144 & 0.99 & 0.825 & 0.829 & 0.458 & 0.03 & 0.417 & 0.250 & 0.333 & 0.296 & +0.140 & +0.691 & 1.00--1.00 \\
Solar & 336 & CISSN & 144 & 0.99 & 0.821 & 0.824 & 0.259 & 0.03 & 0.417 & 0.026 & 0.259 & 0.260 & +0.096 & +0.616 & 1.00--1.02 \\
Solar & 336 & DLinear & 144 & 0.99 & 0.834 & 0.841 & 0.461 & 0.03 & 0.417 & 0.030 & 0.245 & 0.228 & +0.137 & +0.617 & 1.02--1.02 \\
Solar & 336 & PatchTST-lite & 144 & 0.99 & 0.830 & 0.830 & 0.525 & 0.03 & 0.417 & 0.041 & 0.311 & 0.318 & +0.155 & +0.427 & 1.02--1.04 \\
\bottomrule
\end{tabular}
}

\medskip
\resizebox{\linewidth}{!}{\begin{tabular}{lrlrrrrrrrrrrrrl}
\toprule
Dataset & $H$ & Forecaster & Per. & Prof.\ $r$ & Coarse phase & K-means & Level-rank & Chance & Phase NMI & Orig.\ R-NMI & $h=1$ R-NMI & Step R-NMI & Cond.\ AMI & Gain $r$ & Flat $\rho$ \\
\midrule
ETTh2 & 96 & CISSN & 24 & 0.30 & 0.510 & 0.499 & 0.448 & 0.17 & 0.165 & 0.019 & 0.008 & 0.011 & +0.027 & -0.356 & 1.20--1.20 \\
ETTh2 & 336 & CISSN & 24 & 0.39 & 0.498 & 0.486 & 0.412 & 0.17 & 0.197 & 0.011 & 0.012 & 0.009 & +0.034 & +0.014 & 1.20--1.20 \\
Exchange & 96 & CISSN & 7 & -0.48 & 0.881 & 0.870 & 0.881 & 0.67 & 0.003 & 0.035 & 0.026 & 0.032 & +0.022 & -0.179 & 0.80--0.80 \\
Exchange & 336 & CISSN & 7 & -0.12 & 0.880 & 0.893 & 0.771 & 0.67 & 0.004 & 0.005 & 0.035 & 0.038 & +0.028 & -0.430 & 0.90--0.96 \\
Weather & 96 & CISSN & 144 & 0.88 & 0.774 & 0.794 & 0.463 & 0.03 & 0.199 & 0.010 & 0.019 & 0.019 & +0.019 & +0.394 & 1.12--1.14 \\
Weather & 336 & CISSN & 144 & 0.88 & 0.769 & 0.773 & 0.294 & 0.03 & 0.183 & 0.006 & 0.019 & 0.011 & +0.018 & +0.076 & 1.12--1.12 \\
\bottomrule
\end{tabular}
}
\end{table}

\begin{table}[!htbp]
\centering
\caption{Calibration window counts (Paired $\mathcal{D}_{\mathrm{q}}$ and Full $N_{\mathrm{cal}}$),
Phase bin counts, and the range across fits of crossed Phase+State groups that used a fallback quantile at $\alpha=0.1$.}
\label{tab:supp_counts}
\scriptsize
\resizebox{\linewidth}{!}{\begin{tabular}{lrllrrrr}
\toprule
Dataset & $H$ & Model & Paired & Full & Phase bins & Counts/bin & Cross fallbacks \\
\midrule
ECL & 96 & CISSN & 1794 & 3587 & 24 & 74--75 & 81--86 \\
ECL & 96 & DLinear & 1794 & 3587 & 24 & 74--75 & 81--86 \\
ECL & 96 & PatchTST-lite & 1794 & 3587 & 24 & 74--75 & 81--86 \\
ECL & 336 & CISSN & 1674 & 3347 & 24 & 69--70 & 63--83 \\
ECL & 336 & DLinear & 1674 & 3347 & 24 & 69--70 & 63--83 \\
ECL & 336 & PatchTST-lite & 1674 & 3347 & 24 & 69--70 & 63--83 \\
Solar & 96 & CISSN & 3632 & 7263 & 144 & 25--26 & 568--570 \\
Solar & 96 & DLinear & 3632 & 7263 & 144 & 25--26 & 568--570 \\
Solar & 96 & PatchTST-lite & 3632 & 7263 & 144 & 25--26 & 568--570 \\
Solar & 336 & CISSN & 3512 & 7023 & 144 & 24--25 & 570--575 \\
Solar & 336 & DLinear & 3512 & 7023 & 144 & 24--25 & 570--575 \\
Solar & 336 & PatchTST-lite & 3512 & 7023 & 144 & 24--25 & 570--575 \\
\bottomrule
\end{tabular}
}

\medskip
\resizebox{\linewidth}{!}{\begin{tabular}{lrllrrrr}
\toprule
Dataset & $H$ & Model & Paired & Full & Phase bins & Counts/bin & Cross fallbacks \\
\midrule
ETTh2 & 96 & CISSN & 817 & 1633 & 24 & 34--35 & 78--87 \\
ETTh2 & 336 & CISSN & 697 & 1393 & 24 & 29--30 & 91--96 \\
Exchange & 96 & CISSN & 484 & 967 & 7 & 69--70 & 11--15 \\
Exchange & 336 & CISSN & 364 & 727 & 7 & 52--52 & 16--24 \\
Weather & 96 & CISSN & 3641 & 7282 & 144 & 25--26 & 560--566 \\
Weather & 336 & CISSN & 3521 & 7042 & 144 & 24--25 & 565--570 \\
\bottomrule
\end{tabular}
}
\end{table}

\begin{table}[!htbp]
\centering
\caption{Further paired differences at $\alpha=0.1$ (cluster SCCP minus Flat full, minus
delayed-feedback ACI, and nested Coarse phase+State minus Coarse phase), expressed as percentages of each comparator's mean Winkler score (95\% moving-block CIs). ACI clips $\alpha_t$ on Solar, ETTh2, Weather, and Exchange. ECL uses the update without clipping.}
\label{tab:supp_rel_other}
\scriptsize
\resizebox{\linewidth}{!}{\begin{tabular}{lrllll}
\toprule
Dataset & $H$ & Forecaster & Flat full & ACI & Coarse phase+State minus Coarse phase \\
\midrule
ECL & 96 & CISSN & $+2.59$ [$+1.63$, $+3.61$] & $+1.32$ [$+0.25$, $+2.56$] & $+0.56$ [$+0.41$, $+0.73$] \\
ECL & 96 & DLinear & $+1.78$ [$+1.02$, $+2.62$] & $+0.47$ [$-0.45$, $+1.59$] & $+0.72$ [$+0.57$, $+0.89$] \\
ECL & 96 & PatchTST-lite & $+2.53$ [$+1.71$, $+3.44$] & $+1.10$ [$+0.18$, $+2.24$] & $+0.65$ [$+0.52$, $+0.82$] \\
ECL & 336 & CISSN & $+4.21$ [$+2.81$, $+5.76$] & $+2.01$ [$+0.40$, $+4.08$] & $+1.13$ [$+1.03$, $+1.37$] \\
ECL & 336 & DLinear & $+4.48$ [$+3.53$, $+5.64$] & $+1.99$ [$+0.73$, $+3.88$] & $+1.54$ [$+1.42$, $+1.82$] \\
ECL & 336 & PatchTST-lite & $+4.95$ [$+3.84$, $+6.27$] & $+2.24$ [$+0.79$, $+4.28$] & $+1.51$ [$+1.39$, $+1.80$] \\
Solar & 96 & CISSN & $-20.8$ [$-23.4$, $-18.3$] & $-20.0$ [$-22.2$, $-18.0$] & $-3.01$ [$-3.71$, $-2.31$] \\
Solar & 96 & DLinear & $-20.3$ [$-23.6$, $-17.4$] & $-19.9$ [$-22.7$, $-17.4$] & $-1.93$ [$-2.75$, $-1.15$] \\
Solar & 96 & PatchTST-lite & $-26.7$ [$-29.6$, $-24.0$] & $-26.0$ [$-28.4$, $-23.8$] & $-3.05$ [$-3.92$, $-2.22$] \\
Solar & 336 & CISSN & $-23.0$ [$-25.5$, $-20.0$] & $-21.7$ [$-23.3$, $-19.8$] & $-3.81$ [$-4.32$, $-3.25$] \\
Solar & 336 & DLinear & $-23.2$ [$-25.9$, $-20.2$] & $-22.3$ [$-23.9$, $-20.3$] & $-2.90$ [$-3.56$, $-2.23$] \\
Solar & 336 & PatchTST-lite & $-28.1$ [$-30.6$, $-25.3$] & $-26.5$ [$-28.5$, $-24.6$] & $-4.16$ [$-4.77$, $-3.56$] \\
\bottomrule
\end{tabular}
}

\medskip
\resizebox{\linewidth}{!}{\begin{tabular}{lrllll}
\toprule
Dataset & $H$ & Forecaster & Flat full & ACI & Coarse phase+State minus Coarse phase \\
\midrule
ETTh2 & 96 & CISSN & $-20.2$ [$-25.9$, $-12.8$] & $+6.60$ [$-2.01$, $+15.4$] & $-0.73$ [$-2.20$, $+0.76$] \\
ETTh2 & 336 & CISSN & $-19.0$ [$-26.0$, $-14.1$] & $+3.14$ [$-12.4$, $+16.1$] & $-2.68$ [$-3.83$, $-1.62$] \\
Exchange & 96 & CISSN & $+18.6$ [$+12.8$, $+24.9$] & $+29.6$ [$+25.3$, $+34.3$] & $+3.96$ [$-1.78$, $+8.59$] \\
Exchange & 336 & CISSN & $+0.51$ [$-3.23$, $+2.33$] & $+11.0$ [$-3.29$, $+20.2$] & $-1.23$ [$-3.53$, $-0.48$] \\
Weather & 96 & CISSN & $-5.75$ [$-6.47$, $-5.09$] & $+2.77$ [$-2.33$, $+7.25$] & $+2.83$ [$+2.30$, $+3.42$] \\
Weather & 336 & CISSN & $-5.74$ [$-6.54$, $-4.90$] & $-7.68$ [$-15.3$, $-1.63$] & $+2.79$ [$+2.02$, $+3.62$] \\
\bottomrule
\end{tabular}
}
\end{table}

\begin{table}[!htbp]
\centering
\caption{Matched comparisons on ECL (stride 23) and Solar (stride 25)
($\alpha=0.1$, mean over three fits). Each DLinear or PatchTST-lite residual series uses the corresponding CISSN cluster labels.}
\label{tab:supp_strong}
\scriptsize
\renewcommand{\arraystretch}{0.88}
\resizebox{\linewidth}{!}{\begin{tabular}{rllrrrr@{\hspace{10pt}}rrrr}
\toprule
 &  &  & \multicolumn{4}{c}{ECL (stride 23)} & \multicolumn{4}{c}{Solar (stride 25)} \\
\cmidrule(lr){4-7}\cmidrule(lr){8-11}
$H$ & Model & Method & MSE & Cov. & Width & Winkler & MSE & Cov. & Width & Winkler \\
\midrule
96 & DLinear & Flat paired & 0.2034 & 0.8980 & 1.3613 & 2.0533 & 0.2974 & 0.8843 & 1.5509 & 2.7466 \\
96 & DLinear & Flat full & 0.2034 & 0.8963 & 1.2829 & 1.9672 & 0.2974 & 0.8844 & 1.5435 & 2.7439 \\
96 & DLinear & Phase & 0.2034 & 0.8960 & 1.3536 & 1.9687 & 0.2974 & 0.8577 & 1.3664 & 1.9070 \\
96 & DLinear & State & 0.2034 & 0.8946 & 1.3357 & 2.0023 & 0.2974 & 0.8670 & 1.3554 & 2.1857 \\
96 & DLinear & Phase+State & 0.2034 & 0.8953 & 1.3872 & 1.9997 & 0.2974 & 0.8581 & 1.3701 & 1.9088 \\
96 & DLinear & ACI & 0.2034 & 0.9059 & 1.3590 & 1.9930 & 0.2974 & 0.8967 & 1.6555 & 2.7277 \\
96 & DLinear & Coarse phase & 0.2034 & 0.8926 & 1.3152 & 1.9760 & 0.2974 & 0.8525 & 1.2890 & 2.0621 \\
96 & DLinear & Coarse phase+State & 0.2034 & 0.8926 & 1.3407 & 1.9903 & 0.2974 & 0.8499 & 1.2817 & 2.0222 \\
96 & DLinear & Flat scaled & 0.2034 & 0.8670 & 1.1979 & 2.0461 & 0.2974 & 0.8843 & 1.5509 & 2.7466 \\
\midrule
96 & PatchTST-lite & Flat paired & 0.1664 & 0.8887 & 1.1957 & 1.8932 & 0.1977 & 0.8759 & 1.2707 & 2.3151 \\
96 & PatchTST-lite & Flat full & 0.1664 & 0.8916 & 1.1333 & 1.8133 & 0.1977 & 0.8760 & 1.2698 & 2.3137 \\
96 & PatchTST-lite & Phase & 0.1664 & 0.8850 & 1.1981 & 1.8393 & 0.1977 & 0.8900 & 1.0468 & 1.3901 \\
96 & PatchTST-lite & State & 0.1664 & 0.8846 & 1.1768 & 1.8593 & 0.1977 & 0.8799 & 1.0519 & 1.6953 \\
96 & PatchTST-lite & Phase+State & 0.1664 & 0.8855 & 1.2355 & 1.8686 & 0.1977 & 0.8898 & 1.0509 & 1.3971 \\
96 & PatchTST-lite & ACI & 0.1664 & 0.9016 & 1.2120 & 1.8390 & 0.1977 & 0.8905 & 1.3775 & 2.2905 \\
96 & PatchTST-lite & Coarse phase & 0.1664 & 0.8820 & 1.1624 & 1.8418 & 0.1977 & 0.8710 & 0.9788 & 1.5523 \\
96 & PatchTST-lite & Coarse phase+State & 0.1664 & 0.8825 & 1.1853 & 1.8539 & 0.1977 & 0.8728 & 0.9776 & 1.5049 \\
96 & PatchTST-lite & Flat scaled & 0.1664 & 0.8561 & 1.0522 & 1.8958 & 0.1977 & 0.8759 & 1.2707 & 2.3151 \\
\midrule
336 & DLinear & Flat paired & 0.2198 & 0.8931 & 1.4708 & 2.2298 & 0.3741 & 0.8633 & 1.6079 & 3.2311 \\
336 & DLinear & Flat full & 0.2198 & 0.8942 & 1.3822 & 2.1092 & 0.3741 & 0.8647 & 1.6150 & 3.2241 \\
336 & DLinear & Phase & 0.2198 & 0.8837 & 1.4390 & 2.1665 & 0.3741 & 0.8378 & 1.3417 & 2.0269 \\
336 & DLinear & State & 0.2198 & 0.8899 & 1.4604 & 2.2036 & 0.3741 & 0.8407 & 1.3313 & 2.4747 \\
336 & DLinear & Phase+State & 0.2198 & 0.8905 & 1.5543 & 2.2374 & 0.3741 & 0.8382 & 1.3445 & 2.0289 \\
336 & DLinear & ACI & 0.2198 & 0.9062 & 1.4949 & 2.1607 & 0.3741 & 0.8857 & 1.8710 & 3.1829 \\
336 & DLinear & Coarse phase & 0.2198 & 0.8871 & 1.4315 & 2.1662 & 0.3741 & 0.8338 & 1.2894 & 2.2998 \\
336 & DLinear & Coarse phase+State & 0.2198 & 0.8871 & 1.4762 & 2.1997 & 0.3741 & 0.8270 & 1.2603 & 2.2332 \\
336 & DLinear & Flat scaled & 0.2198 & 0.8564 & 1.2648 & 2.2222 & 0.3741 & 0.8666 & 1.6401 & 3.2196 \\
\midrule
336 & PatchTST-lite & Flat paired & 0.1961 & 0.8861 & 1.3611 & 2.1296 & 0.2428 & 0.8465 & 1.3024 & 2.6313 \\
336 & PatchTST-lite & Flat full & 0.1961 & 0.8906 & 1.2839 & 2.0105 & 0.2428 & 0.8491 & 1.3176 & 2.6172 \\
336 & PatchTST-lite & Phase & 0.1961 & 0.8752 & 1.3336 & 2.0826 & 0.2428 & 0.8727 & 1.0480 & 1.4866 \\
336 & PatchTST-lite & State & 0.1961 & 0.8826 & 1.3518 & 2.1100 & 0.2428 & 0.8541 & 1.0424 & 1.8810 \\
336 & PatchTST-lite & Phase+State & 0.1961 & 0.8839 & 1.4550 & 2.1515 & 0.2428 & 0.8730 & 1.0526 & 1.4917 \\
336 & PatchTST-lite & ACI & 0.1961 & 0.9028 & 1.3984 & 2.0637 & 0.2428 & 0.8811 & 1.5556 & 2.5596 \\
336 & PatchTST-lite & Coarse phase & 0.1961 & 0.8793 & 1.3293 & 2.0813 & 0.2428 & 0.8515 & 0.9899 & 1.7066 \\
336 & PatchTST-lite & Coarse phase+State & 0.1961 & 0.8804 & 1.3766 & 2.1126 & 0.2428 & 0.8515 & 0.9743 & 1.6356 \\
336 & PatchTST-lite & Flat scaled & 0.1961 & 0.8536 & 1.1977 & 2.1265 & 0.2428 & 0.8518 & 1.3372 & 2.6139 \\
\bottomrule
\end{tabular}
}
\end{table}

\begin{table}[!htbp]
\centering
\caption{Delayed-feedback ACI ($\eta=0.005$) versus Flat paired on shared CISSN residuals.
The reported relative difference and CI use the clipped update, except for ECL. Capped is the percentage of origin--cell pairs whose requested rank exceeded the number of calibration residuals. $^\dagger$ECL uses unclipped updates, with $\max\alpha_t\le 0.21$. At $H=336$, capping occurred in 2\% of origin--cell pairs at stride 24 and in 1.80\%--1.88\% across the nine fits at stride 23. $^\ast$Fewer than ten bootstrap blocks.}
\label{tab:aci}
\footnotesize
\resizebox{\linewidth}{!}{\begin{tabular}{lrrlrrrrrr}
\toprule
Dataset & $H$ & Reported rel. & 95\% CI (\%) & Unclipped rel. & Cov. flat & Cov. ACI & Width flat & Width ACI & Capped (\%) \\
\midrule
ECL$^\dagger$ & 96 & -7.6\% & [-8.7, -6.7] & -7.6\% & 0.896 & 0.918 & 1.58 & 1.56 & 2 \\
ECL$^\dagger$ & 336 & -6.1\% & [-7.7, -4.9] & -6.1\% & 0.894 & 0.918 & 1.68 & 1.70 & 2 \\
Solar & 96 & -1.2\% & [-2.2, -0.3] & -1.2\% & 0.870 & 0.889 & 1.47 & 1.62 & 0 \\
Solar & 336 & -1.7\% & [-3.4, +0.0] & -1.7\% & 0.856 & 0.882 & 1.54 & 1.80 & 0 \\
ETTh2 & 24 & -10.2\% & [-15.0, -5.2] & -8.8\% & 0.920 & 0.900 & 3.26 & 2.58 & 1 \\
ETTh2 & 96 & -7.5\% & [-16.3, +1.3] & -4.9\% & 0.913 & 0.880 & 4.03 & 3.23 & 3 \\
ETTh2 & 192 & -4.4\% & [-13.4, +4.7] & +1.0\% & 0.906 & 0.863 & 4.47 & 3.74 & 4 \\
ETTh2 & 336 & -5.2\% & [-18.0, +10.5]$^\ast$ & +1.5\% & 0.904 & 0.835 & 6.51 & 4.92 & 8 \\
ETTh2 & 720 & -1.4\% & [-3.6, +3.1]$^\ast$ & -1.4\% & 0.883 & 0.800 & 7.55 & 5.94 & 6 \\
Weather & 96 & -3.2\% & [-7.5, +1.8] & +29.9\% & 0.942 & 0.888 & 1.54 & 1.32 & 2 \\
Weather & 192 & +0.8\% & [-4.5, +6.7] & +47.0\% & 0.941 & 0.876 & 1.76 & 1.55 & 3 \\
Weather & 336 & +8.2\% & [+1.5, +16.5] & +61.7\% & 0.938 & 0.855 & 1.96 & 1.84 & 5 \\
Weather & 720 & +35.5\% & [+19.5, +55.9] & +94.6\% & 0.929 & 0.799 & 2.16 & 2.27 & 10 \\
Exchange & 96 & -21.7\% & [-29.1, -15.7] & -18.7\% & 0.918 & 0.887 & 2.34 & 1.58 & 4 \\
Exchange & 192 & -19.7\% & [-28.4, -11.4]$^\ast$ & -17.9\% & 0.957 & 0.907 & 3.26 & 2.35 & 4 \\
Exchange & 336 & -12.7\% & [-21.2, -2.9]$^\ast$ & -11.5\% & 0.981 & 0.933 & 3.93 & 3.27 & 1 \\
Exchange & 720 & -0.4\% & [-0.4, -0.0]$^\ast$ & -0.4\% & 0.807 & 0.808 & 3.30 & 3.31 & 1 \\
\bottomrule
\end{tabular}
}
\end{table}

\begin{figure}[!htbp]
\centering
\includegraphics[width=0.95\linewidth]{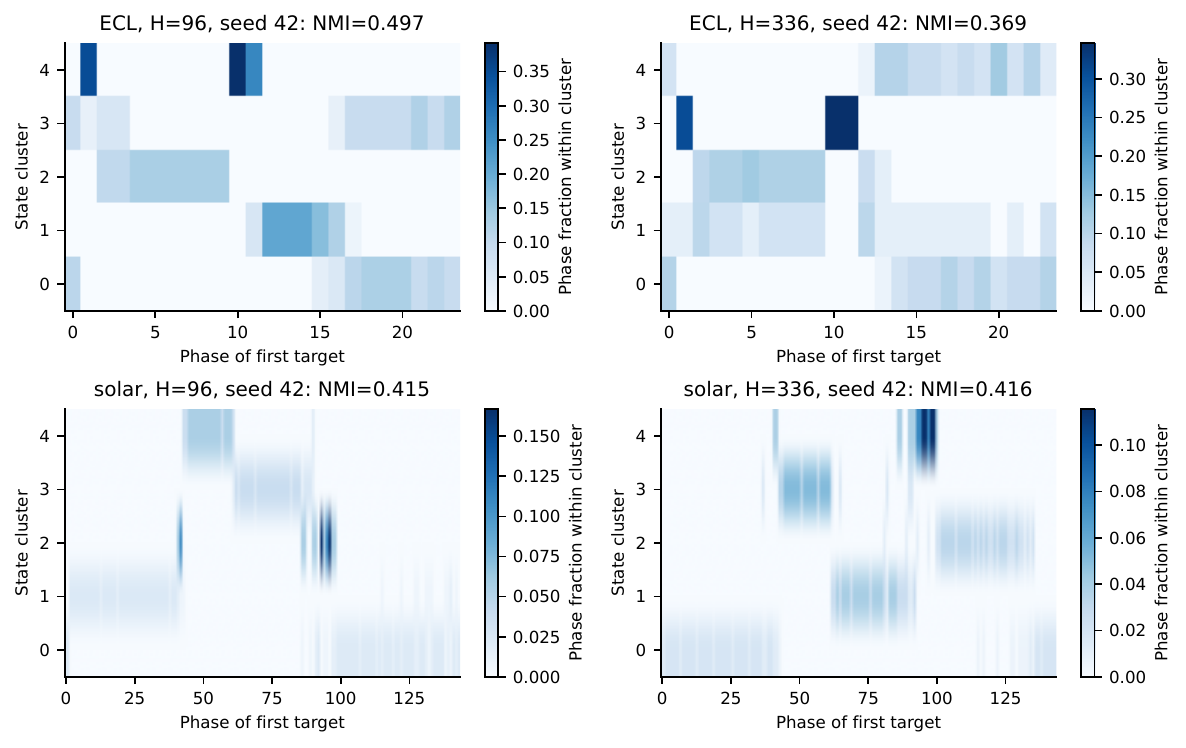}
\caption{Phase fractions within state clusters across ECL (stride 23) and Solar (stride 25)
follow-up test origins (seed 42 shown). NMI denotes normalized mutual information.}
\label{fig:cluster_phase}
\end{figure}

\FloatBarrier
\subsection{Cluster composition and first-target phase}
\begin{figure}[!htbp]
\centering
\includegraphics[width=\linewidth,height=0.66\textheight,keepaspectratio]{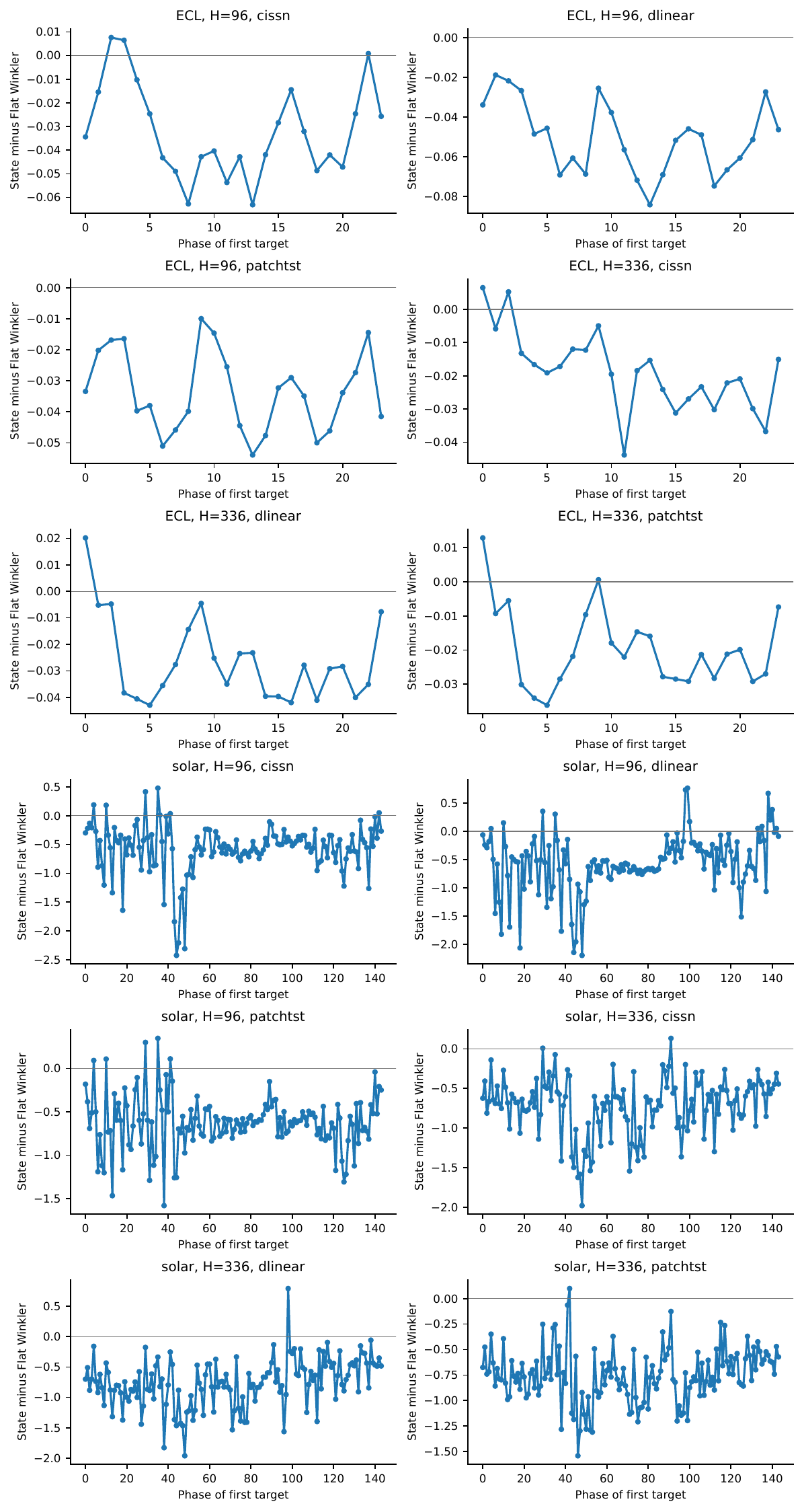}
\caption{Mean Winkler difference (cluster SCCP minus flat CP) by first-target phase on ECL and
Solar, shown without phase-specific confidence intervals.}
\label{fig:supp_cluster_phase_eff}
\end{figure}

\begin{figure}[!htbp]
\centering
\includegraphics[width=\linewidth,height=0.66\textheight,keepaspectratio]{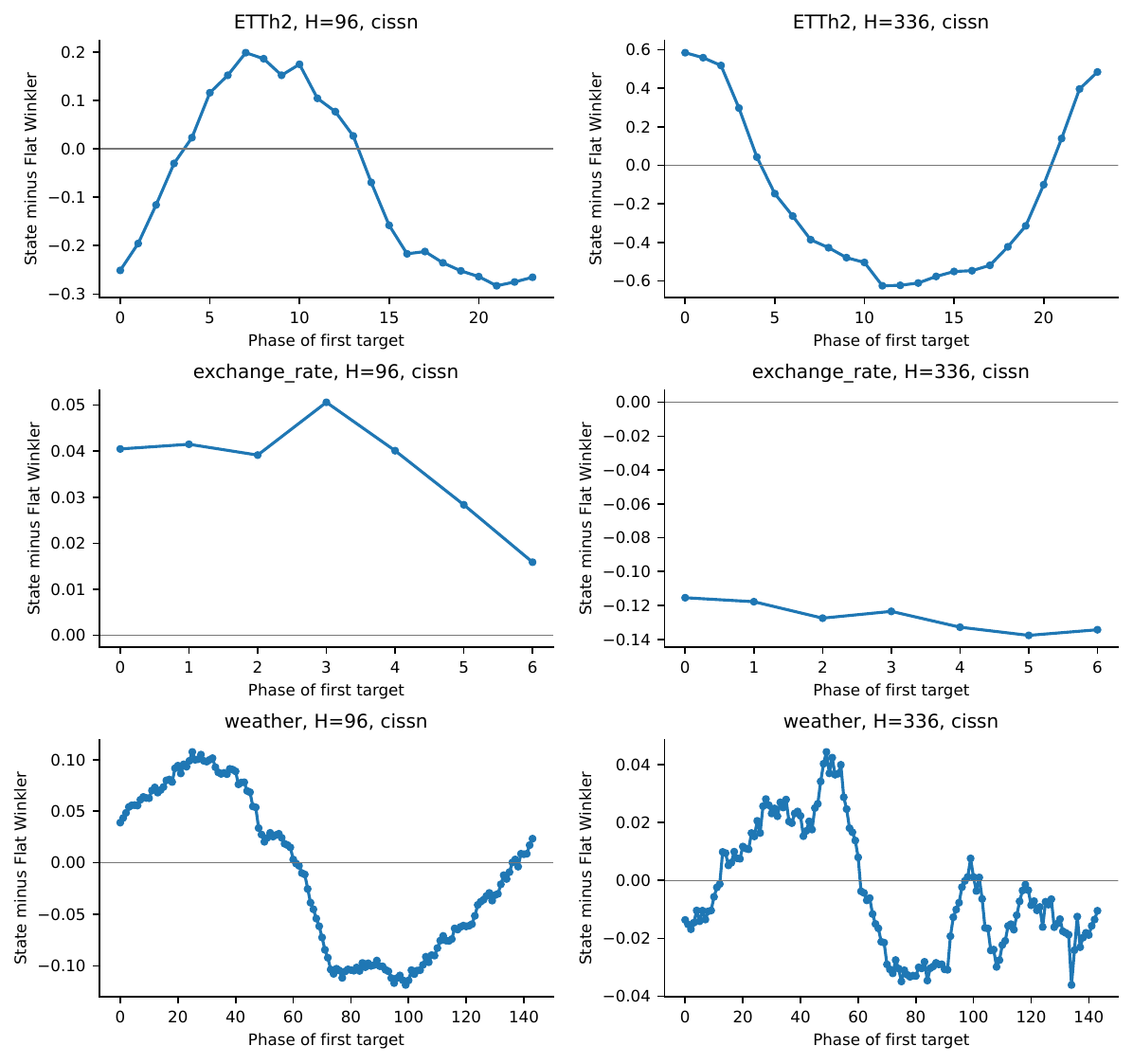}
\caption{Mean Winkler difference (cluster SCCP minus flat CP) by first-target phase on ETTh2, Weather, and Exchange, shown without phase-specific confidence intervals.}
\label{fig:supp_followup_phase_eff}
\end{figure}

\begin{figure}[!htbp]
\centering
\includegraphics[width=\linewidth,height=0.66\textheight,keepaspectratio]{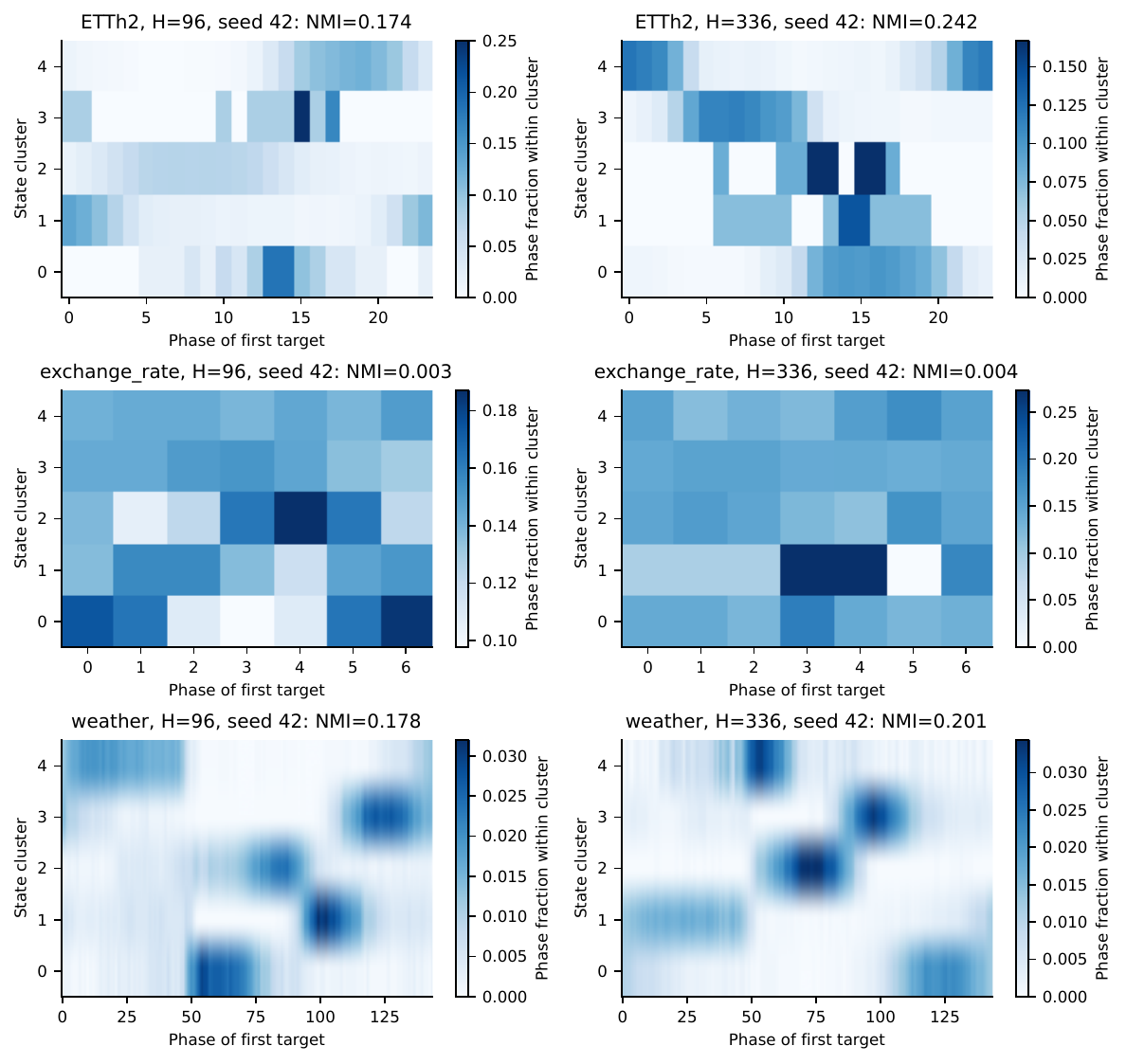}
\caption{Phase fractions within state clusters on ETTh2, Weather, and Exchange (fit 42).}
\label{fig:supp_followup_clusters}
\end{figure}
\FloatBarrier

\clearpage
\section{Ablations without RevIN and DeepState-lite}
\label{app:ablations_root}

\subsection{Ablations without RevIN}
\label{app:ablation}
\Cref{tab:ablation} lists CISSN component ablations on ETTh1 ($H=336$, three seeds) from the unnormalized no-RevIN grid. Three variants alter the encoder: replacing block-diagonal $A$ with a dense matrix, removing the nonlinear correction in \cref{eq:recurrence}, or replacing the seasonal rotation pair with one scalar coordinate (a four-dimensional state). Two further variants zero out the disentanglement penalties or replace cluster SCCP with flat CP (leaving no separate flat comparator). Four implementation details differ in these ablations. The four-dimensional variant omits the five-coordinate disentanglement penalties, and the three encoder variants omit spectral normalization in $f$. In addition, $\kappa$ is an unconstrained signed parameter instead of positive via $\operatorname{softplus}$, and the structured seasonal block uses $R(+\omega)$ rather than $R(-\omega)$ (identical up to reversing the sign of $\omega$). Because the full model collapsed toward the training mean (forecast-to-target variance ratio \AblationVarRatio), \cref{tab:ablation} applies only to the no-RevIN variants on ETTh1.

\begin{table}[!htbp]
\centering
\caption{CISSN component ablations on ETTh1 ($H=336$, without RevIN; mean over three seeds).
VR is the forecast-to-target variance ratio.}
\label{tab:ablation}
\footnotesize
\resizebox{\linewidth}{!}{\begin{tabular}{lrrrrr}
\toprule
Variant & MSE & VR & Coverage & Winkler & Flat Winkler \\
\midrule
Full model & 1.311 $\pm$ 0.027 & 0.09 & 0.780 & 5.669 & 5.715 \\
Dense transition & 1.399 $\pm$ 0.053 & 0.06 & 0.770 & 6.052 & 5.899 \\
No disentanglement penalty & 1.343 $\pm$ 0.153 & 0.08 & 0.785 & 5.670 & 5.704 \\
Flat CP & 1.311 $\pm$ 0.027 & 0.09 & 0.777 & 5.715 & -- \\
No nonlinear correction & 1.272 $\pm$ 0.109 & 0.10 & 0.808 & 5.461 & 5.449 \\
Four-dimensional state & 1.396 $\pm$ 0.029 & 0.04 & 0.831 & 5.668 & 5.748 \\
\bottomrule
\end{tabular}
}
\end{table}

\subsection{DeepState-lite}
\label{app:deepstate}
DeepState-lite is a 2-layer GRU (hidden width 64, dropout $0.05$) that projects to a four-state per-channel linear decay decoder and a linear log-scale head trained with Gaussian negative log-likelihood without Kalman filtering. It has no RevIN variant, so \cref{tab:deepstate} reports its no-RevIN test error; these numbers are not comparable with the RevIN results in \cref{tab:point}.

\begin{table}[!htbp]
\centering
\caption{DeepState-lite test error without RevIN. \Cref{tab:point} reports fits with RevIN.
$^\S$ETTh1 results informed model selection.}
\label{tab:deepstate}
\footnotesize
\begin{tabular}{lrrr}
\toprule
Dataset & $H$ & MSE & MAE \\
\midrule
ETTh1$^\S$ & 24 & 1.143 & 0.722 \\
ETTh1$^\S$ & 96 & 1.307 & 0.809 \\
ETTh1$^\S$ & 192 & 1.310 & 0.807 \\
ETTh1$^\S$ & 336 & 1.290 & 0.803 \\
ETTh1$^\S$ & 720 & 1.264 & 0.801 \\
ETTh2 & 24 & 8.080 & 2.179 \\
ETTh2 & 96 & 8.654 & 2.225 \\
ETTh2 & 192 & 9.109 & 2.294 \\
ETTh2 & 336 & 8.967 & 2.282 \\
ETTh2 & 720 & 8.935 & 2.284 \\
Exchange & 96 & 4.879 & 1.776 \\
Exchange & 192 & 5.104 & 1.816 \\
Exchange & 336 & 5.265 & 1.842 \\
Exchange & 720 & 5.144 & 1.818 \\
Weather & 96 & 0.319 & 0.374 \\
Weather & 192 & 0.483 & 0.501 \\
Weather & 336 & 0.562 & 0.559 \\
Weather & 720 & 0.582 & 0.574 \\
\bottomrule
\end{tabular}

\end{table}

\clearpage
\section{Evaluation details and hardware}
\label{app:provenance}

\subsection{Data inspection and validation}
\label{app:deviations}

The ECL comparison specification followed inspection of two ETTh2 origin-level rows at $H=96$. During verification of the ECL results, the $H=336$ Winkler scores for one fit ($2.3631$ for cluster SCCP and $2.3831$ for Flat paired) and the hybrid summary were inspected; the comparison settings remained fixed. An encoder error affected single-window forecasts, so the affected results were excluded before analysis and the nine ECL fits plus \NRerun{} additional baseline fits were repeated with the same settings.

After inspecting the ECL results, Solar was selected because Traffic provided fewer than ten bootstrap blocks at $H=336$. Because an ETTh2 analysis showed that the observed Winkler difference varied with the sampled hour, Solar used stride 25. The fraction of zeros and the number of constant channels were inspected in the first 70\% of observations, and per-cell state scaling was verified to produce finite outputs after one epoch on validation data. The Solar comparisons were prespecified before inspecting the Solar test scores, and delayed-feedback ACI was added as a descriptive comparison.

Adding RevIN (\cref{sec:datasets}) changed validation MSE at $H=336$ from \SelValMseEttTwoPlain{} to \SelValMseEttTwoRevin{} on ETTh2 and from \SelValMseWeatherPlain{} to \SelValMseWeatherRevin{} on Weather. Coverage changed from \SelCovEttTwoPlain{} to \SelCovEttTwoRevin{} on ETTh2 and from \SelCovWeatherPlain{} to \SelCovWeatherRevin{} on Weather. Hybrid selection on ETTh1 required four checks relative to fixed DLinear: at least a 1\% mean MSE drop, gains in at least two of three fits, at most a 2\% MSE increase in any fit, and at most a 5\% increase in any channel. The anchored variant passed all four checks (\rel{\SelHybridAnchored}, \SelHybridAnchoredSeeds{} fits improved), compared with \rel{\SelHybridLegacy} for the base dynamics and \rel{\SelHybridAnchoredRevin} for anchored dynamics with RevIN.

\subsection{Hardware and reproducibility}
\label{app:provenance_runs}

\Cref{tab:provenance} summarizes the \NRunsTotal{} training runs in the benchmark grid. Across the benchmark grid, 54 CISSN fits (on ETTh1, ETTh2, Weather, and Exchange) and 54 DeepState-lite fits trained on NVIDIA~GeForce RTX~5080 Laptop GPUs (Machine~A), while 12 CISSN fits (on ECL and Solar) and all 243 remaining benchmark runs trained on NVIDIA~H100 GPUs (Machine~B; \NRunsCissn{} CISSN fits in total). The 36 matched ECL and Solar comparisons (\cref{tab:controls,tab:strong_paired,tab:supp_strong}) used NVIDIA~H100 fits across CISSN, DLinear, and PatchTST-lite, and the 18 follow-up comparisons on ETTh2, Weather, and Exchange reloaded the Machine~A CISSN checkpoints. The \SolarBaselineRuns{} additional Solar baselines in \cref{tab:solar_baselines} trained on Machine~A, used their full calibration sets without CISSN state conditioning, and are reported separately.

\begin{table}[!htbp]
\centering
\caption{Training run inventory for the benchmark grid. Machine~A is an NVIDIA~GeForce RTX~5080 Laptop GPU (108 runs) and Machine~B is an NVIDIA~H100 (255 runs). The separate \SolarBaselineRuns{}-run Solar baseline comparison on Machine~A appears in \cref{tab:solar_baselines}. $^\dagger$Shares the CISSN backbone.}
\label{tab:provenance}
\footnotesize
\begin{tabular}{lll}
\toprule
Model & Training GPU & Runs \\
\midrule
CISSN (ETTh1, ETTh2, Weather, Exchange) & RTX~5080 Laptop GPU (Machine~A) & 54 \\
CISSN (ECL, Solar) & NVIDIA~H100 (Machine~B) & 12 \\
Deep Ens.$^\dagger$ & NVIDIA~H100 (Machine~B) & 60 \\
DeepState-lite & RTX~5080 Laptop GPU (Machine~A) & 54 \\
DLinear & NVIDIA~H100 (Machine~B) & 60 \\
Hybrid & NVIDIA~H100 (Machine~B) & 3 \\
MC-Dropout$^\dagger$ & NVIDIA~H100 (Machine~B) & 60 \\
PatchTST-lite & NVIDIA~H100 (Machine~B) & 60 \\
\bottomrule
\end{tabular}

\end{table}

The experiments used Python 3.12, PyTorch 2.11 with CUDA 12.8, NumPy 2.3, scikit-learn 1.8 for K-means, and SciPy 1.17 for the signed-rank test. Two duplicate Weather fits at $H=192$ with the same settings differed by 1.3\% and 1.7\% in cluster SCCP Winkler score across repeated RTX~5080 Laptop GPU runs. The reported estimates use the first complete fit in each pair.

Per-origin scores reproduced the aggregate Winkler score in all \NPerOriginChecks{} fit--calibrator pairs. ACI recomputations with no adaptation matched Flat paired within \AciMaxDrift{}. Post-training GPU recomputations reproduced the scores for ETTh2, Weather, and Exchange. Post-training CPU recomputations on ECL and Solar matched width and Winkler scores within \ClusterReproScoreDrift{} on all Solar origins and on the shared ECL origins (\ClusterEclLongReproOrigins{} at $H=336$ and \ClusterEclShortReproOrigins{} at $H=96$). Coverage differences were at most one target cell per origin (maximum relative difference \ClusterReproCoverageDrift{}).

\clearpage
\section{Complete follow-up metrics across \texorpdfstring{$\alpha\in\{0.05,0.10,0.20\}$}{alpha in \{0.05, 0.10, 0.20\}}}
\label{sec:supp_alpha}
These tables list cellwise marginal coverage, coverage error, mean width, Winkler score, and miss cost for all nine calibrators. Results cover ECL (stride 23) and Solar (stride 25), followed by ETTh2, Exchange, and Weather (stride 1), first at $\alpha=0.1$ and then across $\alpha\in\{0.05,0.10,0.20\}$.

\subsection{Coverage and width}
\begin{figure}[!htbp]
\centering
\includegraphics[width=\linewidth,height=0.66\textheight,keepaspectratio]{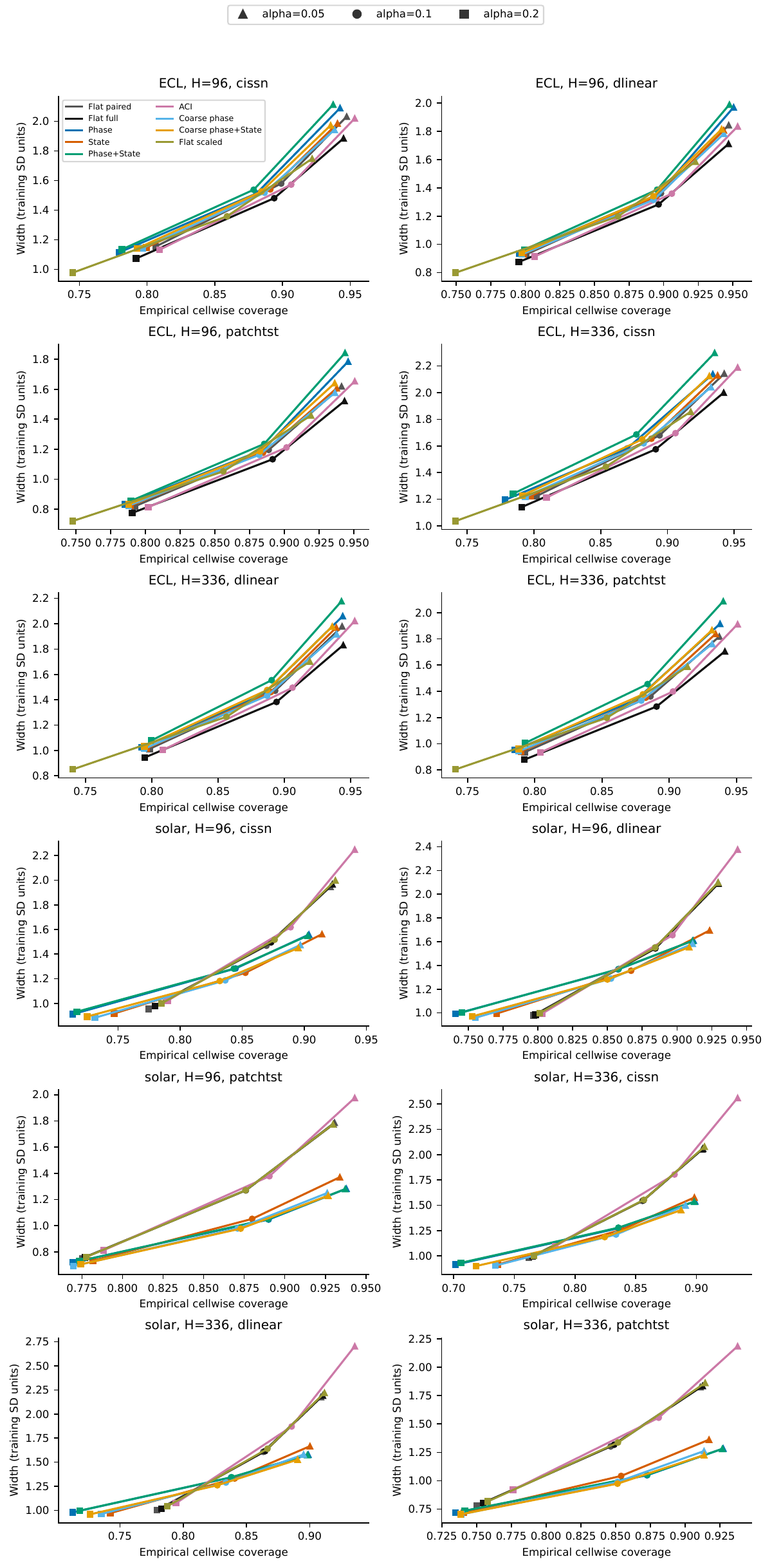}
\caption{Coverage and mean width on ECL and Solar across $\alpha\in\{0.05,0.10,0.20\}$,
with marker shape indicating the nominal miscoverage level. Each point summarizes results on the test split.}
\label{fig:supp_cluster_trade}
\end{figure}

\begin{figure}[!htbp]
\centering
\includegraphics[width=\linewidth,height=0.66\textheight,keepaspectratio]{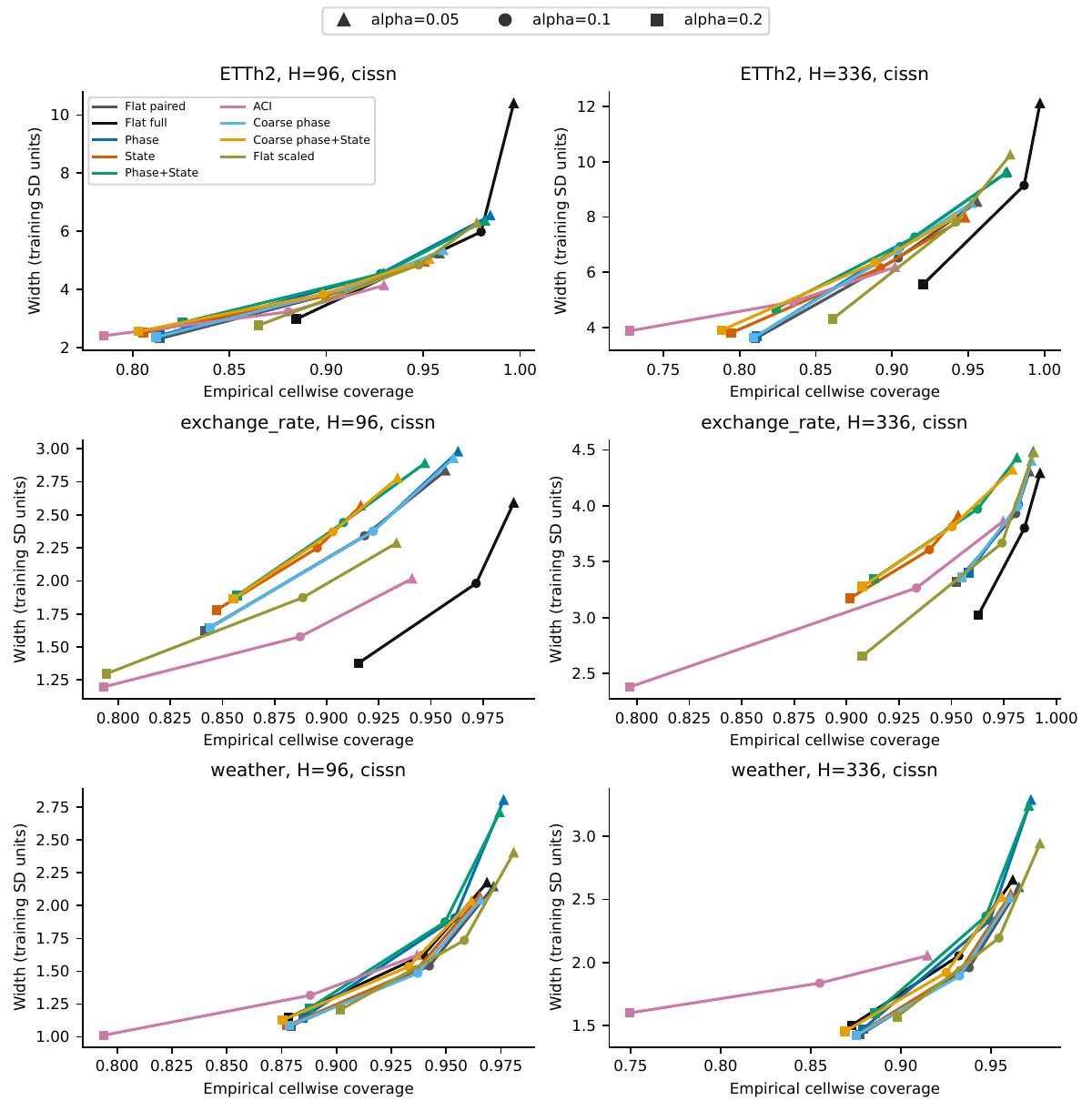}
\caption{Coverage and mean width on ETTh2, Weather, and Exchange for $\alpha\in\{0.05,0.10,0.20\}$.}
\label{fig:supp_followup_trade}
\end{figure}
\FloatBarrier

\subsection{Results at nominal miscoverage 0.10}
\begingroup\scriptsize\renewcommand{\arraystretch}{0.84}
\begin{center}
\begin{tabular}{lrllrrrr}
\toprule
Dataset & $H$ & Model & Method & Coverage & Width & Winkler & Miss cost \\
\midrule
ECL & 96 & CISSN & Flat paired & 0.8990 & 1.5795 & 2.2336 & 0.6541 \\
ECL & 96 & CISSN & Flat full & 0.8939 & 1.4806 & 2.1456 & 0.6650 \\
ECL & 96 & CISSN & Phase & 0.8808 & 1.5131 & 2.1835 & 0.6704 \\
ECL & 96 & CISSN & State & 0.8910 & 1.5400 & 2.2011 & 0.6611 \\
ECL & 96 & CISSN & Phase+State & 0.8787 & 1.5377 & 2.2127 & 0.6750 \\
ECL & 96 & CISSN & ACI & 0.9064 & 1.5724 & 2.1725 & 0.6001 \\
ECL & 96 & CISSN & Coarse phase & 0.8868 & 1.5176 & 2.1855 & 0.6680 \\
\bottomrule
\end{tabular}
\end{center}
\begin{center}
\begin{tabular}{lrllrrrr}
\toprule
Dataset & $H$ & Model & Method & Coverage & Width & Winkler & Miss cost \\
\midrule
ECL & 336 & CISSN & Flat paired & 0.8941 & 1.6791 & 2.3953 & 0.7162 \\
ECL & 336 & CISSN & Flat full & 0.8912 & 1.5746 & 2.2806 & 0.7060 \\
ECL & 336 & CISSN & Phase & 0.8698 & 1.5801 & 2.3530 & 0.7728 \\
ECL & 336 & CISSN & State & 0.8880 & 1.6540 & 2.3767 & 0.7227 \\
ECL & 336 & CISSN & Phase+State & 0.8767 & 1.6857 & 2.4132 & 0.7275 \\
ECL & 336 & CISSN & ACI & 0.9060 & 1.6956 & 2.3299 & 0.6343 \\
ECL & 336 & CISSN & Coarse phase & 0.8822 & 1.6193 & 2.3534 & 0.7341 \\
\bottomrule
\end{tabular}
\end{center}
\begin{center}
\begin{tabular}{lrllrrrr}
\toprule
Dataset & $H$ & Model & Method & Coverage & Width & Winkler & Miss cost \\
\midrule
Solar & 96 & CISSN & Flat paired & 0.8695 & 1.4680 & 2.6872 & 1.2192 \\
Solar & 96 & CISSN & Flat full & 0.8732 & 1.4947 & 2.6787 & 1.1840 \\
Solar & 96 & CISSN & Phase & 0.8447 & 1.2830 & 1.9235 & 0.6406 \\
Solar & 96 & CISSN & State & 0.8526 & 1.2483 & 2.1223 & 0.8740 \\
Solar & 96 & CISSN & Phase+State & 0.8432 & 1.2817 & 1.9246 & 0.6430 \\
Solar & 96 & CISSN & ACI & 0.8889 & 1.6180 & 2.6544 & 1.0364 \\
Solar & 96 & CISSN & Coarse phase & 0.8364 & 1.1866 & 2.0843 & 0.8976 \\
\bottomrule
\end{tabular}
\end{center}
\begin{center}
\begin{tabular}{lrllrrrr}
\toprule
Dataset & $H$ & Model & Method & Coverage & Width & Winkler & Miss cost \\
\midrule
Solar & 336 & CISSN & Flat paired & 0.8556 & 1.5436 & 3.1077 & 1.5641 \\
Solar & 336 & CISSN & Flat full & 0.8565 & 1.5501 & 3.1040 & 1.5539 \\
Solar & 336 & CISSN & Phase & 0.8361 & 1.2746 & 2.0156 & 0.7409 \\
Solar & 336 & CISSN & State & 0.8383 & 1.2585 & 2.3911 & 1.1326 \\
Solar & 336 & CISSN & Phase+State & 0.8357 & 1.2794 & 2.0199 & 0.7405 \\
Solar & 336 & CISSN & ACI & 0.8820 & 1.8040 & 3.0537 & 1.2497 \\
Solar & 336 & CISSN & Coarse phase & 0.8338 & 1.2122 & 2.2721 & 1.0600 \\
\bottomrule
\end{tabular}
\end{center}

\begin{center}
\begin{tabular}{lrllrrrr}
\toprule
Dataset & $H$ & Model & Method & Coverage & Width & Winkler & Miss cost \\
\midrule
ETTh2 & 96 & CISSN & Flat paired & 0.9131 & 4.0341 & 4.9852 & 0.9511 \\
ETTh2 & 96 & CISSN & Flat full & 0.9799 & 5.9811 & 6.1632 & 0.1821 \\
ETTh2 & 96 & CISSN & Phase & 0.9279 & 4.5416 & 5.3288 & 0.7871 \\
ETTh2 & 96 & CISSN & State & 0.8993 & 3.7660 & 4.9179 & 1.1518 \\
ETTh2 & 96 & CISSN & Phase+State & 0.9295 & 4.5598 & 5.3384 & 0.7786 \\
ETTh2 & 96 & CISSN & ACI & 0.8805 & 3.2327 & 4.6134 & 1.3807 \\
ETTh2 & 96 & CISSN & Coarse phase & 0.9114 & 4.0476 & 5.0157 & 0.9682 \\
ETTh2 & 96 & CISSN & Coarse phase+State & 0.8984 & 3.8397 & 4.9789 & 1.1392 \\
ETTh2 & 96 & CISSN & Flat scaled & 0.9477 & 4.8409 & 5.4048 & 0.5639 \\
\bottomrule
\end{tabular}
\end{center}
\begin{center}
\begin{tabular}{lrllrrrr}
\toprule
Dataset & $H$ & Model & Method & Coverage & Width & Winkler & Miss cost \\
\midrule
ETTh2 & 336 & CISSN & Flat paired & 0.9041 & 6.5140 & 7.6549 & 1.1409 \\
ETTh2 & 336 & CISSN & Flat full & 0.9866 & 9.1467 & 9.2381 & 0.0914 \\
ETTh2 & 336 & CISSN & Phase & 0.9054 & 6.9272 & 8.0162 & 1.0890 \\
ETTh2 & 336 & CISSN & State & 0.8925 & 6.1586 & 7.4854 & 1.3269 \\
ETTh2 & 336 & CISSN & Phase+State & 0.9150 & 7.2787 & 8.2598 & 0.9811 \\
ETTh2 & 336 & CISSN & ACI & 0.8351 & 4.9245 & 7.2576 & 2.3331 \\
ETTh2 & 336 & CISSN & Coarse phase & 0.9040 & 6.7856 & 7.8957 & 1.1101 \\
ETTh2 & 336 & CISSN & Coarse phase+State & 0.8889 & 6.3518 & 7.6844 & 1.3326 \\
ETTh2 & 336 & CISSN & Flat scaled & 0.9419 & 7.8168 & 8.4779 & 0.6611 \\
\bottomrule
\end{tabular}
\end{center}
\begin{center}
\begin{tabular}{lrllrrrr}
\toprule
Dataset & $H$ & Model & Method & Coverage & Width & Winkler & Miss cost \\
\midrule
Exchange & 96 & CISSN & Flat paired & 0.9182 & 2.3418 & 2.4757 & 0.1340 \\
Exchange & 96 & CISSN & Flat full & 0.9717 & 1.9814 & 2.1182 & 0.1368 \\
Exchange & 96 & CISSN & Phase & 0.9223 & 2.3771 & 2.5048 & 0.1277 \\
Exchange & 96 & CISSN & State & 0.8955 & 2.2497 & 2.5123 & 0.2626 \\
Exchange & 96 & CISSN & Phase+State & 0.9080 & 2.4416 & 2.6490 & 0.2074 \\
Exchange & 96 & CISSN & ACI & 0.8873 & 1.5773 & 1.9388 & 0.3615 \\
Exchange & 96 & CISSN & Coarse phase & 0.9224 & 2.3774 & 2.5048 & 0.1274 \\
Exchange & 96 & CISSN & Coarse phase+State & 0.9029 & 2.3710 & 2.6041 & 0.2331 \\
Exchange & 96 & CISSN & Flat scaled & 0.8886 & 1.8734 & 2.0968 & 0.2233 \\
\bottomrule
\end{tabular}
\end{center}
\begin{center}
\begin{tabular}{lrllrrrr}
\toprule
Dataset & $H$ & Model & Method & Coverage & Width & Winkler & Miss cost \\
\midrule
Exchange & 336 & CISSN & Flat paired & 0.9806 & 3.9305 & 4.0518 & 0.1213 \\
Exchange & 336 & CISSN & Flat full & 0.9848 & 3.8003 & 3.9050 & 0.1046 \\
Exchange & 336 & CISSN & Phase & 0.9819 & 4.0107 & 4.1243 & 0.1136 \\
Exchange & 336 & CISSN & State & 0.9395 & 3.6066 & 3.9249 & 0.3182 \\
Exchange & 336 & CISSN & Phase+State & 0.9624 & 3.9712 & 4.1414 & 0.1702 \\
Exchange & 336 & CISSN & ACI & 0.9333 & 3.2652 & 3.5357 & 0.2706 \\
Exchange & 336 & CISSN & Coarse phase & 0.9816 & 3.9925 & 4.1081 & 0.1156 \\
Exchange & 336 & CISSN & Coarse phase+State & 0.9503 & 3.8128 & 4.0576 & 0.2449 \\
Exchange & 336 & CISSN & Flat scaled & 0.9741 & 3.6675 & 3.8260 & 0.1585 \\
\bottomrule
\end{tabular}
\end{center}
\begin{center}
\begin{tabular}{lrllrrrr}
\toprule
Dataset & $H$ & Model & Method & Coverage & Width & Winkler & Miss cost \\
\midrule
Weather & 96 & CISSN & Flat paired & 0.9424 & 1.5404 & 1.9876 & 0.4472 \\
Weather & 96 & CISSN & Flat full & 0.9397 & 1.6241 & 2.0982 & 0.4741 \\
Weather & 96 & CISSN & Phase & 0.9540 & 1.9058 & 2.2153 & 0.3095 \\
Weather & 96 & CISSN & State & 0.9365 & 1.5121 & 1.9776 & 0.4654 \\
Weather & 96 & CISSN & Phase+State & 0.9495 & 1.8756 & 2.2175 & 0.3420 \\
Weather & 96 & CISSN & ACI & 0.8880 & 1.3168 & 1.9243 & 0.6076 \\
Weather & 96 & CISSN & Coarse phase & 0.9371 & 1.4854 & 1.9533 & 0.4679 \\
Weather & 96 & CISSN & Coarse phase+State & 0.9330 & 1.5359 & 2.0086 & 0.4727 \\
Weather & 96 & CISSN & Flat scaled & 0.9583 & 1.7354 & 2.1051 & 0.3697 \\
\bottomrule
\end{tabular}
\end{center}
\begin{center}
\begin{tabular}{lrllrrrr}
\toprule
Dataset & $H$ & Model & Method & Coverage & Width & Winkler & Miss cost \\
\midrule
Weather & 336 & CISSN & Flat paired & 0.9380 & 1.9594 & 2.5594 & 0.6000 \\
Weather & 336 & CISSN & Flat full & 0.9322 & 2.0535 & 2.7111 & 0.6577 \\
Weather & 336 & CISSN & Phase & 0.9495 & 2.3334 & 2.7792 & 0.4458 \\
Weather & 336 & CISSN & State & 0.9330 & 1.9361 & 2.5556 & 0.6195 \\
Weather & 336 & CISSN & Phase+State & 0.9473 & 2.3689 & 2.8260 & 0.4572 \\
Weather & 336 & CISSN & ACI & 0.8550 & 1.8369 & 2.7682 & 0.9313 \\
Weather & 336 & CISSN & Coarse phase & 0.9326 & 1.8936 & 2.5168 & 0.6231 \\
Weather & 336 & CISSN & Coarse phase+State & 0.9252 & 1.9210 & 2.5871 & 0.6660 \\
Weather & 336 & CISSN & Flat scaled & 0.9545 & 2.1945 & 2.6885 & 0.4940 \\
\bottomrule
\end{tabular}
\end{center}

\endgroup
\subsection{Results at nominal miscoverage 0.05, 0.10, and 0.20}
\begingroup\tiny\renewcommand{\arraystretch}{0.88}
\begin{center}
\begin{tabular}{lrllrrrrr}
\toprule
Dataset & $H$ & Model & Method & $\alpha$ & Coverage & Error & Width & Winkler \\
\midrule
ECL & 96 & CISSN & Flat paired & 0.05 & 0.9473 & 0.0027 & 2.0321 & 2.7888 \\
ECL & 96 & CISSN & Flat full & 0.05 & 0.9451 & 0.0049 & 1.8850 & 2.6259 \\
ECL & 96 & CISSN & Phase & 0.05 & 0.9425 & 0.0075 & 2.0899 & 2.8127 \\
ECL & 96 & CISSN & State & 0.05 & 0.9406 & 0.0094 & 1.9855 & 2.7839 \\
ECL & 96 & CISSN & Phase+State & 0.05 & 0.9374 & 0.0126 & 2.1133 & 2.8688 \\
ECL & 96 & CISSN & ACI & 0.05 & 0.9533 & 0.0033 & 2.0198 & 2.6868 \\
ECL & 96 & CISSN & Coarse phase & 0.05 & 0.9384 & 0.0116 & 1.9430 & 2.7462 \\
\bottomrule
\end{tabular}
\end{center}
\begin{center}
\begin{tabular}{lrllrrrrr}
\toprule
Dataset & $H$ & Model & Method & $\alpha$ & Coverage & Error & Width & Winkler \\
\midrule
ECL & 336 & CISSN & Flat paired & 0.05 & 0.9425 & 0.0075 & 2.1427 & 2.9990 \\
ECL & 336 & CISSN & Flat full & 0.05 & 0.9422 & 0.0078 & 1.9997 & 2.7849 \\
ECL & 336 & CISSN & Phase & 0.05 & 0.9340 & 0.0160 & 2.1393 & 3.0127 \\
ECL & 336 & CISSN & State & 0.05 & 0.9376 & 0.0124 & 2.1298 & 3.0155 \\
ECL & 336 & CISSN & Phase+State & 0.05 & 0.9354 & 0.0146 & 2.2984 & 3.1400 \\
ECL & 336 & CISSN & ACI & 0.05 & 0.9526 & 0.0026 & 2.1890 & 2.9007 \\
ECL & 336 & CISSN & Coarse phase & 0.05 & 0.9326 & 0.0174 & 2.0408 & 2.9645 \\
\bottomrule
\end{tabular}
\end{center}
\begin{center}
\begin{tabular}{lrllrrrrr}
\toprule
Dataset & $H$ & Model & Method & $\alpha$ & Coverage & Error & Width & Winkler \\
\midrule
Solar & 96 & CISSN & Flat paired & 0.05 & 0.9210 & 0.0290 & 1.9467 & 3.4011 \\
Solar & 96 & CISSN & Flat full & 0.05 & 0.9226 & 0.0274 & 1.9675 & 3.3909 \\
Solar & 96 & CISSN & Phase & 0.05 & 0.9037 & 0.0463 & 1.5586 & 2.2763 \\
Solar & 96 & CISSN & State & 0.05 & 0.9142 & 0.0358 & 1.5618 & 2.5954 \\
Solar & 96 & CISSN & Phase+State & 0.05 & 0.9027 & 0.0473 & 1.5491 & 2.2759 \\
Solar & 96 & CISSN & ACI & 0.05 & 0.9406 & 0.0094 & 2.2491 & 3.3140 \\
Solar & 96 & CISSN & Coarse phase & 0.05 & 0.8968 & 0.0532 & 1.4740 & 2.5524 \\
\bottomrule
\end{tabular}
\end{center}
\begin{center}
\begin{tabular}{lrllrrrrr}
\toprule
Dataset & $H$ & Model & Method & $\alpha$ & Coverage & Error & Width & Winkler \\
\midrule
Solar & 336 & CISSN & Flat paired & 0.05 & 0.9048 & 0.0452 & 2.0514 & 3.9916 \\
Solar & 336 & CISSN & Flat full & 0.05 & 0.9054 & 0.0446 & 2.0583 & 3.9812 \\
Solar & 336 & CISSN & Phase & 0.05 & 0.8990 & 0.0510 & 1.5392 & 2.3596 \\
Solar & 336 & CISSN & State & 0.05 & 0.8984 & 0.0516 & 1.5770 & 2.9690 \\
Solar & 336 & CISSN & Phase+State & 0.05 & 0.8983 & 0.0517 & 1.5356 & 2.3626 \\
Solar & 336 & CISSN & ACI & 0.05 & 0.9340 & 0.0160 & 2.5593 & 3.7816 \\
Solar & 336 & CISSN & Coarse phase & 0.05 & 0.8911 & 0.0589 & 1.4992 & 2.7961 \\
\bottomrule
\end{tabular}
\end{center}

\begin{center}
\begin{tabular}{lrllrrrrr}
\toprule
Dataset & $H$ & Model & Method & $\alpha$ & Coverage & Error & Width & Winkler \\
\midrule
ETTh2 & 96 & CISSN & Flat paired & 0.05 & 0.9584 & 0.0084 & 5.2373 & 6.1481 \\
ETTh2 & 96 & CISSN & Flat full & 0.05 & 0.9967 & 0.0467 & 10.3976 & 10.4350 \\
ETTh2 & 96 & CISSN & Phase & 0.05 & 0.9846 & 0.0346 & 6.5390 & 6.8581 \\
ETTh2 & 96 & CISSN & State & 0.05 & 0.9508 & 0.0008 & 4.9437 & 6.0217 \\
ETTh2 & 96 & CISSN & Phase+State & 0.05 & 0.9819 & 0.0319 & 6.3656 & 6.7472 \\
ETTh2 & 96 & CISSN & ACI & 0.05 & 0.9297 & 0.0203 & 4.1380 & 5.6964 \\
ETTh2 & 96 & CISSN & Coarse phase & 0.05 & 0.9603 & 0.0103 & 5.3422 & 6.2124 \\
\bottomrule
\end{tabular}
\end{center}
\begin{center}
\begin{tabular}{lrllrrrrr}
\toprule
Dataset & $H$ & Model & Method & $\alpha$ & Coverage & Error & Width & Winkler \\
\midrule
ETTh2 & 336 & CISSN & Flat paired & 0.05 & 0.9559 & 0.0059 & 8.5425 & 9.5270 \\
ETTh2 & 336 & CISSN & Flat full & 0.05 & 0.9971 & 0.0471 & 12.1171 & 12.1441 \\
ETTh2 & 336 & CISSN & Phase & 0.05 & 0.9755 & 0.0255 & 9.6213 & 10.0990 \\
ETTh2 & 336 & CISSN & State & 0.05 & 0.9480 & 0.0020 & 7.9732 & 9.1955 \\
ETTh2 & 336 & CISSN & Phase+State & 0.05 & 0.9744 & 0.0244 & 9.5920 & 10.0945 \\
ETTh2 & 336 & CISSN & ACI & 0.05 & 0.9019 & 0.0481 & 6.1838 & 9.1169 \\
ETTh2 & 336 & CISSN & Coarse phase & 0.05 & 0.9519 & 0.0019 & 8.4976 & 9.5339 \\
\bottomrule
\end{tabular}
\end{center}
\begin{center}
\begin{tabular}{lrllrrrrr}
\toprule
Dataset & $H$ & Model & Method & $\alpha$ & Coverage & Error & Width & Winkler \\
\midrule
Exchange & 96 & CISSN & Flat paired & 0.05 & 0.9569 & 0.0069 & 2.8344 & 2.9793 \\
Exchange & 96 & CISSN & Flat full & 0.05 & 0.9897 & 0.0397 & 2.5916 & 2.6755 \\
Exchange & 96 & CISSN & Phase & 0.05 & 0.9630 & 0.0130 & 2.9782 & 3.1060 \\
Exchange & 96 & CISSN & State & 0.05 & 0.9164 & 0.0336 & 2.5688 & 2.9650 \\
Exchange & 96 & CISSN & Phase+State & 0.05 & 0.9471 & 0.0029 & 2.8908 & 3.0772 \\
Exchange & 96 & CISSN & ACI & 0.05 & 0.9410 & 0.0090 & 2.0163 & 2.3124 \\
Exchange & 96 & CISSN & Coarse phase & 0.05 & 0.9608 & 0.0108 & 2.9294 & 3.0632 \\
\bottomrule
\end{tabular}
\end{center}
\begin{center}
\begin{tabular}{lrllrrrrr}
\toprule
Dataset & $H$ & Model & Method & $\alpha$ & Coverage & Error & Width & Winkler \\
\midrule
Exchange & 336 & CISSN & Flat paired & 0.05 & 0.9871 & 0.0371 & 4.3045 & 4.4696 \\
Exchange & 336 & CISSN & Flat full & 0.05 & 0.9922 & 0.0422 & 4.2904 & 4.4028 \\
Exchange & 336 & CISSN & Phase & 0.05 & 0.9890 & 0.0390 & 4.4829 & 4.6239 \\
Exchange & 336 & CISSN & State & 0.05 & 0.9532 & 0.0032 & 3.9115 & 4.3968 \\
Exchange & 336 & CISSN & Phase+State & 0.05 & 0.9812 & 0.0312 & 4.4283 & 4.5941 \\
Exchange & 336 & CISSN & ACI & 0.05 & 0.9746 & 0.0246 & 3.8610 & 4.0933 \\
Exchange & 336 & CISSN & Coarse phase & 0.05 & 0.9881 & 0.0381 & 4.4009 & 4.5531 \\
\bottomrule
\end{tabular}
\end{center}
\begin{center}
\begin{tabular}{lrllrrrrr}
\toprule
Dataset & $H$ & Model & Method & $\alpha$ & Coverage & Error & Width & Winkler \\
\midrule
Weather & 96 & CISSN & Flat paired & 0.05 & 0.9716 & 0.0216 & 2.1444 & 2.5828 \\
Weather & 96 & CISSN & Flat full & 0.05 & 0.9686 & 0.0186 & 2.1736 & 2.7253 \\
Weather & 96 & CISSN & Phase & 0.05 & 0.9762 & 0.0262 & 2.8030 & 3.0751 \\
Weather & 96 & CISSN & State & 0.05 & 0.9653 & 0.0153 & 2.0703 & 2.5749 \\
Weather & 96 & CISSN & Phase+State & 0.05 & 0.9744 & 0.0244 & 2.7079 & 3.0113 \\
Weather & 96 & CISSN & ACI & 0.05 & 0.9368 & 0.0132 & 1.6216 & 2.3633 \\
Weather & 96 & CISSN & Coarse phase & 0.05 & 0.9657 & 0.0157 & 2.0417 & 2.5486 \\
\bottomrule
\end{tabular}
\end{center}
\begin{center}
\begin{tabular}{lrllrrrrr}
\toprule
Dataset & $H$ & Model & Method & $\alpha$ & Coverage & Error & Width & Winkler \\
\midrule
Weather & 336 & CISSN & Flat paired & 0.05 & 0.9656 & 0.0156 & 2.5956 & 3.2764 \\
Weather & 336 & CISSN & Flat full & 0.05 & 0.9622 & 0.0122 & 2.6534 & 3.4721 \\
Weather & 336 & CISSN & Phase & 0.05 & 0.9723 & 0.0223 & 3.2874 & 3.7353 \\
Weather & 336 & CISSN & State & 0.05 & 0.9610 & 0.0110 & 2.5422 & 3.2789 \\
Weather & 336 & CISSN & Phase+State & 0.05 & 0.9711 & 0.0211 & 3.2421 & 3.7103 \\
Weather & 336 & CISSN & ACI & 0.05 & 0.9148 & 0.0352 & 2.0541 & 3.2464 \\
Weather & 336 & CISSN & Coarse phase & 0.05 & 0.9609 & 0.0109 & 2.5137 & 3.2489 \\
\bottomrule
\end{tabular}
\end{center}

\endgroup

\clearpage
\section{Paired differences in absolute units and additional intervals}
\label{sec:supp_ci}
These tables list paired differences (cluster SCCP minus each comparator) in absolute units for coverage, width, Winkler score, and miss cost at $\alpha=0.1$. Each entry gives 95\% moving-block bootstrap intervals and effective block counts, followed by nested and ratio-of-means paired intervals.

\subsection{Moving-block confidence intervals}
\begin{figure}[!htbp]
\centering
\includegraphics[width=0.85\linewidth,height=0.66\textheight,keepaspectratio]{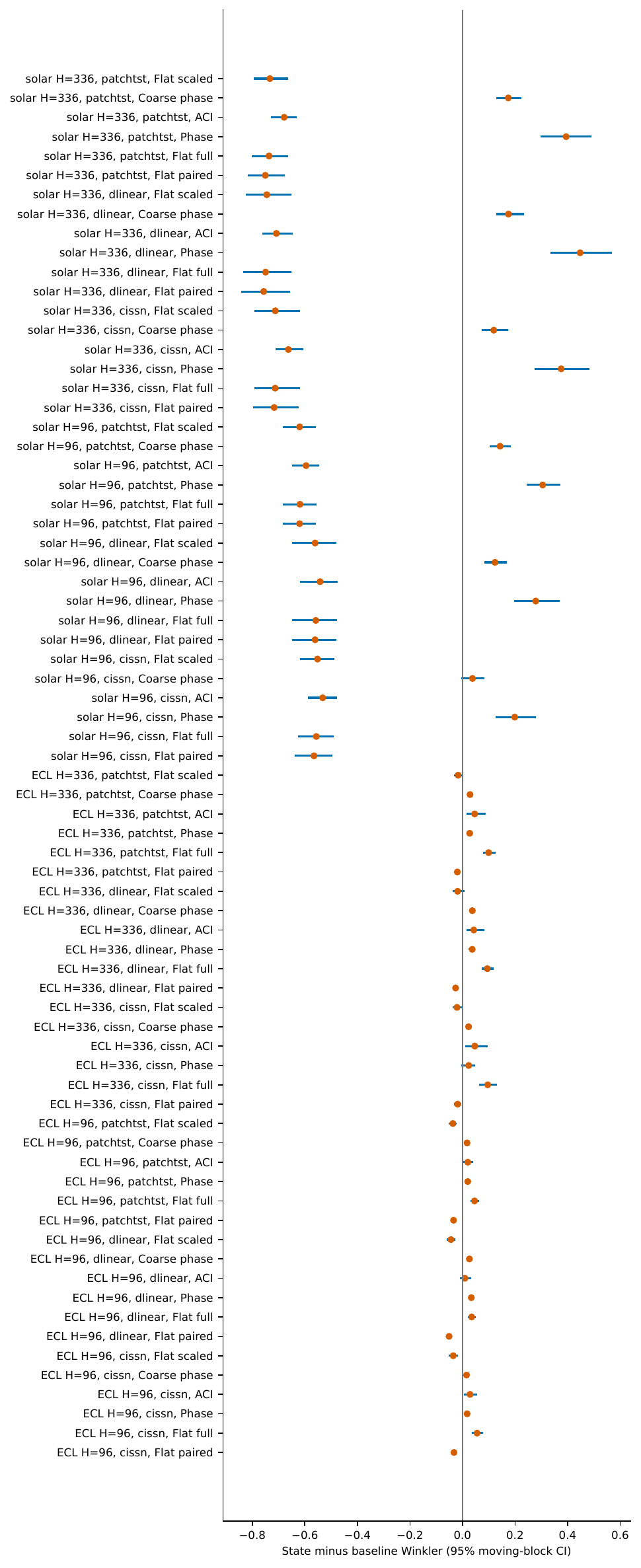}
\caption{Paired mean Winkler differences (cluster SCCP minus comparator) with 95\% moving-block
intervals on ECL and Solar. Hollow markers indicate fewer than ten bootstrap blocks.}
\label{fig:supp_cluster_ci}
\end{figure}

\begin{figure}[!htbp]
\centering
\includegraphics[width=0.85\linewidth,height=0.66\textheight,keepaspectratio]{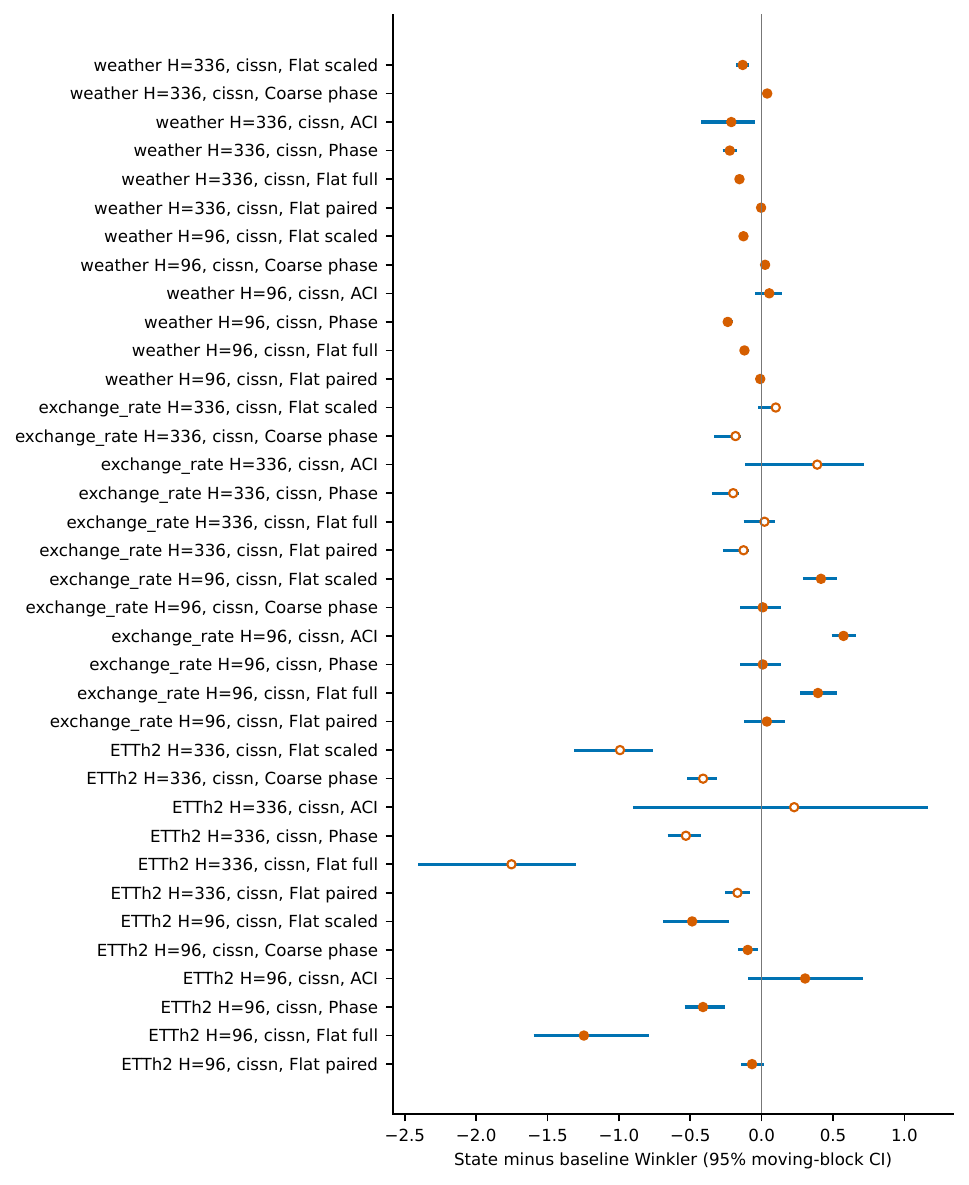}
\caption{Paired mean Winkler differences (cluster SCCP minus comparator) with 95\% moving-block
intervals on ETTh2, Weather, and Exchange. Hollow markers indicate fewer than ten bootstrap blocks.}
\label{fig:supp_followup_ci}
\end{figure}
\FloatBarrier

\begingroup\tiny\renewcommand{\arraystretch}{0.88}
\begin{center}
\begin{tabular}{lrlllrlr}
\toprule
Dataset & $H$ & Model & Baseline & Metric & $\Delta$ & 95\% CI & Blocks \\
\midrule
ECL & 96 & CISSN & Flat paired & coverage & -0.0081 & [-0.0100, -0.0060] & 45.0 \\
ECL & 96 & CISSN & Flat paired & width & -0.0395 & [-0.0475, -0.0309] & 45.0 \\
ECL & 96 & CISSN & Flat paired & winkler & -0.0325 & [-0.0435, -0.0227] & 45.0 \\
ECL & 96 & CISSN & Flat paired & miss & 0.0070 & [-0.0051, 0.0178] & 45.0 \\
ECL & 96 & CISSN & Flat full & coverage & -0.0029 & [-0.0055, -0.0002] & 45.0 \\
ECL & 96 & CISSN & Flat full & width & 0.0594 & [0.0513, 0.0680] & 45.0 \\
ECL & 96 & CISSN & Flat full & winkler & 0.0555 & [0.0349, 0.0774] & 45.0 \\
\bottomrule
\end{tabular}
\end{center}
\begin{center}
\begin{tabular}{lrlllrlr}
\toprule
Dataset & $H$ & Model & Baseline & Metric & $\Delta$ & 95\% CI & Blocks \\
\midrule
ECL & 336 & CISSN & Flat paired & coverage & -0.0061 & [-0.0077, -0.0047] & 14.3 \\
ECL & 336 & CISSN & Flat paired & width & -0.0251 & [-0.0295, -0.0205] & 14.3 \\
ECL & 336 & CISSN & Flat paired & winkler & -0.0186 & [-0.0322, -0.0043] & 14.3 \\
ECL & 336 & CISSN & Flat paired & miss & 0.0065 & [-0.0067, 0.0208] & 14.3 \\
ECL & 336 & CISSN & Flat full & coverage & -0.0032 & [-0.0068, -0.0004] & 14.3 \\
ECL & 336 & CISSN & Flat full & width & 0.0794 & [0.0749, 0.0839] & 14.3 \\
ECL & 336 & CISSN & Flat full & winkler & 0.0961 & [0.0641, 0.1313] & 14.3 \\
\bottomrule
\end{tabular}
\end{center}
\begin{center}
\begin{tabular}{lrlllrlr}
\toprule
Dataset & $H$ & Model & Baseline & Metric & $\Delta$ & 95\% CI & Blocks \\
\midrule
Solar & 96 & CISSN & Flat paired & coverage & -0.0169 & [-0.0235, -0.0112] & 104.2 \\
Solar & 96 & CISSN & Flat paired & width & -0.2197 & [-0.2434, -0.1999] & 104.2 \\
Solar & 96 & CISSN & Flat paired & winkler & -0.5649 & [-0.6386, -0.4947] & 104.2 \\
Solar & 96 & CISSN & Flat paired & miss & -0.3452 & [-0.4187, -0.2715] & 104.2 \\
Solar & 96 & CISSN & Flat full & coverage & -0.0207 & [-0.0272, -0.0149] & 104.2 \\
Solar & 96 & CISSN & Flat full & width & -0.2464 & [-0.2702, -0.2266] & 104.2 \\
Solar & 96 & CISSN & Flat full & winkler & -0.5564 & [-0.6260, -0.4906] & 104.2 \\
\bottomrule
\end{tabular}
\end{center}
\begin{center}
\begin{tabular}{lrlllrlr}
\toprule
Dataset & $H$ & Model & Baseline & Metric & $\Delta$ & 95\% CI & Blocks \\
\midrule
Solar & 336 & CISSN & Flat paired & coverage & -0.0173 & [-0.0252, -0.0113] & 29.1 \\
Solar & 336 & CISSN & Flat paired & width & -0.2851 & [-0.2897, -0.2806] & 29.1 \\
Solar & 336 & CISSN & Flat paired & winkler & -0.7166 & [-0.7963, -0.6225] & 29.1 \\
Solar & 336 & CISSN & Flat paired & miss & -0.4315 & [-0.5126, -0.3358] & 29.1 \\
Solar & 336 & CISSN & Flat full & coverage & -0.0183 & [-0.0262, -0.0123] & 29.1 \\
Solar & 336 & CISSN & Flat full & width & -0.2915 & [-0.2961, -0.2871] & 29.1 \\
Solar & 336 & CISSN & Flat full & winkler & -0.7129 & [-0.7919, -0.6193] & 29.1 \\
\bottomrule
\end{tabular}
\end{center}

\begin{center}
\begin{tabular}{lrlllrlr}
\toprule
Dataset & $H$ & Model & Baseline & Metric & $\Delta$ & 95\% CI & Blocks \\
\midrule
ETTh2 & 96 & CISSN & Flat paired & coverage & -0.0139 & [-0.0174, -0.0110] & 29.0 \\
ETTh2 & 96 & CISSN & Flat paired & width & -0.2681 & [-0.3086, -0.2382] & 29.0 \\
ETTh2 & 96 & CISSN & Flat paired & winkler & -0.0674 & [-0.1413, 0.0145] & 29.0 \\
ETTh2 & 96 & CISSN & Flat paired & miss & 0.2007 & [0.1298, 0.2947] & 29.0 \\
ETTh2 & 96 & CISSN & Flat full & coverage & -0.0806 & [-0.1058, -0.0600] & 29.0 \\
ETTh2 & 96 & CISSN & Flat full & width & -2.2150 & [-2.2555, -2.1852] & 29.0 \\
ETTh2 & 96 & CISSN & Flat full & winkler & -1.2453 & [-1.5973, -0.7866] & 29.0 \\
\bottomrule
\end{tabular}
\end{center}
\begin{center}
\begin{tabular}{lrlllrlr}
\toprule
Dataset & $H$ & Model & Baseline & Metric & $\Delta$ & 95\% CI & Blocks \\
\midrule
ETTh2 & 336 & CISSN & Flat paired & coverage & -0.0116 & [-0.0153, -0.0092] & 7.6 \\
ETTh2 & 336 & CISSN & Flat paired & width & -0.3554 & [-0.4133, -0.2983] & 7.6 \\
ETTh2 & 336 & CISSN & Flat paired & winkler & -0.1695 & [-0.2537, -0.0818] & 7.6 \\
ETTh2 & 336 & CISSN & Flat paired & miss & 0.1860 & [0.1072, 0.2610] & 7.6 \\
ETTh2 & 336 & CISSN & Flat full & coverage & -0.0941 & [-0.1251, -0.0571] & 7.6 \\
ETTh2 & 336 & CISSN & Flat full & width & -2.9881 & [-3.0461, -2.9310] & 7.6 \\
ETTh2 & 336 & CISSN & Flat full & winkler & -1.7526 & [-2.4045, -1.2982] & 7.6 \\
\bottomrule
\end{tabular}
\end{center}
\begin{center}
\begin{tabular}{lrlllrlr}
\toprule
Dataset & $H$ & Model & Baseline & Metric & $\Delta$ & 95\% CI & Blocks \\
\midrule
Exchange & 96 & CISSN & Flat paired & coverage & -0.0227 & [-0.0346, -0.0075] & 14.8 \\
Exchange & 96 & CISSN & Flat paired & width & -0.0921 & [-0.2216, 0.0541] & 14.8 \\
Exchange & 96 & CISSN & Flat paired & winkler & 0.0366 & [-0.1204, 0.1637] & 14.8 \\
Exchange & 96 & CISSN & Flat paired & miss & 0.1287 & [0.0385, 0.2191] & 14.8 \\
Exchange & 96 & CISSN & Flat full & coverage & -0.0762 & [-0.0873, -0.0622] & 14.8 \\
Exchange & 96 & CISSN & Flat full & width & 0.2683 & [0.1387, 0.4145] & 14.8 \\
Exchange & 96 & CISSN & Flat full & winkler & 0.3941 & [0.2712, 0.5271] & 14.8 \\
\bottomrule
\end{tabular}
\end{center}
\begin{center}
\begin{tabular}{lrlllrlr}
\toprule
Dataset & $H$ & Model & Baseline & Metric & $\Delta$ & 95\% CI & Blocks \\
\midrule
Exchange & 336 & CISSN & Flat paired & coverage & -0.0412 & [-0.0550, -0.0270] & 3.5 \\
Exchange & 336 & CISSN & Flat paired & width & -0.3239 & [-0.4386, -0.2509] & 3.5 \\
Exchange & 336 & CISSN & Flat paired & winkler & -0.1270 & [-0.2723, -0.0900] & 3.5 \\
Exchange & 336 & CISSN & Flat paired & miss & 0.1969 & [0.0663, 0.2602] & 3.5 \\
Exchange & 336 & CISSN & Flat full & coverage & -0.0453 & [-0.0675, -0.0279] & 3.5 \\
Exchange & 336 & CISSN & Flat full & width & -0.1937 & [-0.3084, -0.1207] & 3.5 \\
Exchange & 336 & CISSN & Flat full & winkler & 0.0199 & [-0.1262, 0.0909] & 3.5 \\
\bottomrule
\end{tabular}
\end{center}
\begin{center}
\begin{tabular}{lrlllrlr}
\toprule
Dataset & $H$ & Model & Baseline & Metric & $\Delta$ & 95\% CI & Blocks \\
\midrule
Weather & 96 & CISSN & Flat paired & coverage & -0.0059 & [-0.0077, -0.0043] & 108.8 \\
Weather & 96 & CISSN & Flat paired & width & -0.0282 & [-0.0371, -0.0201] & 108.8 \\
Weather & 96 & CISSN & Flat paired & winkler & -0.0100 & [-0.0227, 0.0020] & 108.8 \\
Weather & 96 & CISSN & Flat paired & miss & 0.0182 & [0.0067, 0.0300] & 108.8 \\
Weather & 96 & CISSN & Flat full & coverage & -0.0032 & [-0.0051, -0.0015] & 108.8 \\
Weather & 96 & CISSN & Flat full & width & -0.1120 & [-0.1208, -0.1038] & 108.8 \\
Weather & 96 & CISSN & Flat full & winkler & -0.1206 & [-0.1358, -0.1067] & 108.8 \\
\bottomrule
\end{tabular}
\end{center}
\begin{center}
\begin{tabular}{lrlllrlr}
\toprule
Dataset & $H$ & Model & Baseline & Metric & $\Delta$ & 95\% CI & Blocks \\
\midrule
Weather & 336 & CISSN & Flat paired & coverage & -0.0050 & [-0.0061, -0.0037] & 30.4 \\
Weather & 336 & CISSN & Flat paired & width & -0.0233 & [-0.0292, -0.0164] & 30.4 \\
Weather & 336 & CISSN & Flat paired & winkler & -0.0038 & [-0.0176, 0.0085] & 30.4 \\
Weather & 336 & CISSN & Flat paired & miss & 0.0195 & [0.0057, 0.0312] & 30.4 \\
Weather & 336 & CISSN & Flat full & coverage & 0.0008 & [-0.0011, 0.0031] & 30.4 \\
Weather & 336 & CISSN & Flat full & width & -0.1174 & [-0.1232, -0.1105] & 30.4 \\
Weather & 336 & CISSN & Flat full & winkler & -0.1555 & [-0.1772, -0.1329] & 30.4 \\
\bottomrule
\end{tabular}
\end{center}

\endgroup
\subsection{Nested intervals and ratios of means}
\begingroup\scriptsize\renewcommand{\arraystretch}{0.86}
\begin{center}
\begin{tabular}{lrlllrl}
\toprule
Dataset & $H$ & Model & Comparison & Metric & $\Delta$ & 95\% CI \\
\midrule
ECL & 96 & CISSN & State/Flat paired minus 1 & winkler & -0.0146 & [-0.0201, -0.0099] \\
ECL & 96 & CISSN & Coarse phase+State minus Coarse phase & coverage & -0.0024 & [-0.0031, -0.0017] \\
ECL & 96 & CISSN & Coarse phase+State minus Coarse phase & width & 0.0084 & [0.0050, 0.0120] \\
ECL & 96 & CISSN & Coarse phase+State minus Coarse phase & winkler & 0.0123 & [0.0089, 0.0159] \\
ECL & 96 & CISSN & Coarse phase+State minus Coarse phase & miss & 0.0039 & [0.0005, 0.0072] \\
ECL & 96 & DLinear & State/Flat paired minus 1 & winkler & -0.0249 & [-0.0280, -0.0214] \\
ECL & 96 & DLinear & Coarse phase+State minus Coarse phase & coverage & 0.0000 & [-0.0005, 0.0006] \\
ECL & 96 & DLinear & Coarse phase+State minus Coarse phase & width & 0.0255 & [0.0214, 0.0302] \\
ECL & 96 & DLinear & Coarse phase+State minus Coarse phase & winkler & 0.0143 & [0.0112, 0.0176] \\
ECL & 96 & DLinear & Coarse phase+State minus Coarse phase & miss & -0.0113 & [-0.0150, -0.0080] \\
ECL & 96 & PatchTST-lite & State/Flat paired minus 1 & winkler & -0.0179 & [-0.0200, -0.0153] \\
ECL & 96 & PatchTST-lite & Coarse phase+State minus Coarse phase & coverage & 0.0005 & [0.0000, 0.0011] \\
ECL & 96 & PatchTST-lite & Coarse phase+State minus Coarse phase & width & 0.0229 & [0.0187, 0.0276] \\
ECL & 96 & PatchTST-lite & Coarse phase+State minus Coarse phase & winkler & 0.0120 & [0.0095, 0.0151] \\
ECL & 96 & PatchTST-lite & Coarse phase+State minus Coarse phase & miss & -0.0108 & [-0.0139, -0.0077] \\
\bottomrule
\end{tabular}
\end{center}
\begin{center}
\begin{tabular}{lrlllrl}
\toprule
Dataset & $H$ & Model & Comparison & Metric & $\Delta$ & 95\% CI \\
\midrule
ECL & 336 & CISSN & State/Flat paired minus 1 & winkler & -0.0078 & [-0.0137, -0.0018] \\
ECL & 336 & CISSN & Coarse phase+State minus Coarse phase & coverage & -0.0011 & [-0.0018, -0.0005] \\
ECL & 336 & CISSN & Coarse phase+State minus Coarse phase & width & 0.0298 & [0.0259, 0.0345] \\
ECL & 336 & CISSN & Coarse phase+State minus Coarse phase & winkler & 0.0267 & [0.0242, 0.0323] \\
ECL & 336 & CISSN & Coarse phase+State minus Coarse phase & miss & -0.0031 & [-0.0057, 0.0025] \\
ECL & 336 & DLinear & State/Flat paired minus 1 & winkler & -0.0118 & [-0.0139, -0.0083] \\
ECL & 336 & DLinear & Coarse phase+State minus Coarse phase & coverage & -0.0000 & [-0.0009, 0.0009] \\
ECL & 336 & DLinear & Coarse phase+State minus Coarse phase & width & 0.0448 & [0.0408, 0.0500] \\
ECL & 336 & DLinear & Coarse phase+State minus Coarse phase & winkler & 0.0334 & [0.0309, 0.0395] \\
ECL & 336 & DLinear & Coarse phase+State minus Coarse phase & miss & -0.0113 & [-0.0157, -0.0042] \\
ECL & 336 & PatchTST-lite & State/Flat paired minus 1 & winkler & -0.0092 & [-0.0111, -0.0063] \\
ECL & 336 & PatchTST-lite & Coarse phase+State minus Coarse phase & coverage & 0.0012 & [0.0004, 0.0021] \\
ECL & 336 & PatchTST-lite & Coarse phase+State minus Coarse phase & width & 0.0473 & [0.0438, 0.0523] \\
ECL & 336 & PatchTST-lite & Coarse phase+State minus Coarse phase & winkler & 0.0313 & [0.0289, 0.0375] \\
ECL & 336 & PatchTST-lite & Coarse phase+State minus Coarse phase & miss & -0.0159 & [-0.0193, -0.0103] \\
\bottomrule
\end{tabular}
\end{center}
\begin{center}
\begin{tabular}{lrlllrl}
\toprule
Dataset & $H$ & Model & Comparison & Metric & $\Delta$ & 95\% CI \\
\midrule
Solar & 96 & CISSN & State/Flat paired minus 1 & winkler & -0.2102 & [-0.2267, -0.1942] \\
Solar & 96 & CISSN & Coarse phase+State minus Coarse phase & coverage & -0.0044 & [-0.0066, -0.0023] \\
Solar & 96 & CISSN & Coarse phase+State minus Coarse phase & width & -0.0051 & [-0.0118, 0.0012] \\
Solar & 96 & CISSN & Coarse phase+State minus Coarse phase & winkler & -0.0627 & [-0.0774, -0.0481] \\
Solar & 96 & CISSN & Coarse phase+State minus Coarse phase & miss & -0.0576 & [-0.0722, -0.0429] \\
Solar & 96 & DLinear & State/Flat paired minus 1 & winkler & -0.2042 & [-0.2220, -0.1868] \\
Solar & 96 & DLinear & Coarse phase+State minus Coarse phase & coverage & -0.0026 & [-0.0052, -0.0000] \\
Solar & 96 & DLinear & Coarse phase+State minus Coarse phase & width & -0.0073 & [-0.0157, 0.0002] \\
Solar & 96 & DLinear & Coarse phase+State minus Coarse phase & winkler & -0.0398 & [-0.0568, -0.0237] \\
Solar & 96 & DLinear & Coarse phase+State minus Coarse phase & miss & -0.0325 & [-0.0506, -0.0149] \\
Solar & 96 & PatchTST-lite & State/Flat paired minus 1 & winkler & -0.2677 & [-0.2838, -0.2533] \\
Solar & 96 & PatchTST-lite & Coarse phase+State minus Coarse phase & coverage & 0.0018 & [-0.0001, 0.0038] \\
Solar & 96 & PatchTST-lite & Coarse phase+State minus Coarse phase & width & -0.0012 & [-0.0088, 0.0060] \\
Solar & 96 & PatchTST-lite & Coarse phase+State minus Coarse phase & winkler & -0.0473 & [-0.0609, -0.0345] \\
Solar & 96 & PatchTST-lite & Coarse phase+State minus Coarse phase & miss & -0.0461 & [-0.0605, -0.0330] \\
\bottomrule
\end{tabular}
\end{center}
\begin{center}
\begin{tabular}{lrlllrl}
\toprule
Dataset & $H$ & Model & Comparison & Metric & $\Delta$ & 95\% CI \\
\midrule
Solar & 336 & CISSN & State/Flat paired minus 1 & winkler & -0.2306 & [-0.2438, -0.2137] \\
Solar & 336 & CISSN & Coarse phase+State minus Coarse phase & coverage & -0.0093 & [-0.0118, -0.0070] \\
Solar & 336 & CISSN & Coarse phase+State minus Coarse phase & width & -0.0253 & [-0.0282, -0.0221] \\
Solar & 336 & CISSN & Coarse phase+State minus Coarse phase & winkler & -0.0865 & [-0.0981, -0.0740] \\
Solar & 336 & CISSN & Coarse phase+State minus Coarse phase & miss & -0.0612 & [-0.0728, -0.0491] \\
Solar & 336 & DLinear & State/Flat paired minus 1 & winkler & -0.2341 & [-0.2479, -0.2181] \\
Solar & 336 & DLinear & Coarse phase+State minus Coarse phase & coverage & -0.0068 & [-0.0087, -0.0050] \\
Solar & 336 & DLinear & Coarse phase+State minus Coarse phase & width & -0.0290 & [-0.0310, -0.0268] \\
Solar & 336 & DLinear & Coarse phase+State minus Coarse phase & winkler & -0.0666 & [-0.0819, -0.0513] \\
Solar & 336 & DLinear & Coarse phase+State minus Coarse phase & miss & -0.0375 & [-0.0531, -0.0225] \\
Solar & 336 & PatchTST-lite & State/Flat paired minus 1 & winkler & -0.2852 & [-0.2997, -0.2690] \\
Solar & 336 & PatchTST-lite & Coarse phase+State minus Coarse phase & coverage & -0.0000 & [-0.0013, 0.0012] \\
Solar & 336 & PatchTST-lite & Coarse phase+State minus Coarse phase & width & -0.0155 & [-0.0174, -0.0134] \\
Solar & 336 & PatchTST-lite & Coarse phase+State minus Coarse phase & winkler & -0.0710 & [-0.0815, -0.0608] \\
Solar & 336 & PatchTST-lite & Coarse phase+State minus Coarse phase & miss & -0.0554 & [-0.0661, -0.0452] \\
\bottomrule
\end{tabular}
\end{center}

\begin{center}
\begin{tabular}{lrlllrl}
\toprule
Dataset & $H$ & Model & Comparison & Metric & $\Delta$ & 95\% CI \\
\midrule
ETTh2 & 96 & CISSN & State/Flat paired minus 1 & winkler & -0.0135 & [-0.0301, 0.0027] \\
ETTh2 & 96 & CISSN & Coarse phase+State minus Coarse phase & coverage & -0.0130 & [-0.0159, -0.0103] \\
ETTh2 & 96 & CISSN & Coarse phase+State minus Coarse phase & width & -0.2078 & [-0.2499, -0.1745] \\
ETTh2 & 96 & CISSN & Coarse phase+State minus Coarse phase & winkler & -0.0368 & [-0.1101, 0.0379] \\
ETTh2 & 96 & CISSN & Coarse phase+State minus Coarse phase & miss & 0.1710 & [0.1153, 0.2397] \\
\bottomrule
\end{tabular}
\end{center}
\begin{center}
\begin{tabular}{lrlllrl}
\toprule
Dataset & $H$ & Model & Comparison & Metric & $\Delta$ & 95\% CI \\
\midrule
ETTh2 & 336 & CISSN & State/Flat paired minus 1 & winkler & -0.0221 & [-0.0352, -0.0105] \\
ETTh2 & 336 & CISSN & Coarse phase+State minus Coarse phase & coverage & -0.0151 & [-0.0182, -0.0129] \\
ETTh2 & 336 & CISSN & Coarse phase+State minus Coarse phase & width & -0.4339 & [-0.4578, -0.4095] \\
ETTh2 & 336 & CISSN & Coarse phase+State minus Coarse phase & winkler & -0.2114 & [-0.3024, -0.1275] \\
ETTh2 & 336 & CISSN & Coarse phase+State minus Coarse phase & miss & 0.2225 & [0.1391, 0.2948] \\
\bottomrule
\end{tabular}
\end{center}
\begin{center}
\begin{tabular}{lrlllrl}
\toprule
Dataset & $H$ & Model & Comparison & Metric & $\Delta$ & 95\% CI \\
\midrule
Exchange & 96 & CISSN & State/Flat paired minus 1 & winkler & 0.0148 & [-0.0494, 0.0656] \\
Exchange & 96 & CISSN & Coarse phase+State minus Coarse phase & coverage & -0.0195 & [-0.0306, -0.0060] \\
Exchange & 96 & CISSN & Coarse phase+State minus Coarse phase & width & -0.0064 & [-0.1311, 0.1346] \\
Exchange & 96 & CISSN & Coarse phase+State minus Coarse phase & winkler & 0.0993 & [-0.0446, 0.2151] \\
Exchange & 96 & CISSN & Coarse phase+State minus Coarse phase & miss & 0.1057 & [0.0271, 0.1815] \\
\bottomrule
\end{tabular}
\end{center}
\begin{center}
\begin{tabular}{lrlllrl}
\toprule
Dataset & $H$ & Model & Comparison & Metric & $\Delta$ & 95\% CI \\
\midrule
Exchange & 336 & CISSN & State/Flat paired minus 1 & winkler & -0.0313 & [-0.0685, -0.0222] \\
Exchange & 336 & CISSN & Coarse phase+State minus Coarse phase & coverage & -0.0313 & [-0.0404, -0.0207] \\
Exchange & 336 & CISSN & Coarse phase+State minus Coarse phase & width & -0.1798 & [-0.2627, -0.1219] \\
Exchange & 336 & CISSN & Coarse phase+State minus Coarse phase & winkler & -0.0505 & [-0.1450, -0.0195] \\
Exchange & 336 & CISSN & Coarse phase+State minus Coarse phase & miss & 0.1293 & [0.0477, 0.1737] \\
\bottomrule
\end{tabular}
\end{center}
\begin{center}
\begin{tabular}{lrlllrl}
\toprule
Dataset & $H$ & Model & Comparison & Metric & $\Delta$ & 95\% CI \\
\midrule
Weather & 96 & CISSN & State/Flat paired minus 1 & winkler & -0.0050 & [-0.0113, 0.0010] \\
Weather & 96 & CISSN & Coarse phase+State minus Coarse phase & coverage & -0.0041 & [-0.0051, -0.0032] \\
Weather & 96 & CISSN & Coarse phase+State minus Coarse phase & width & 0.0505 & [0.0413, 0.0610] \\
Weather & 96 & CISSN & Coarse phase+State minus Coarse phase & winkler & 0.0553 & [0.0449, 0.0667] \\
Weather & 96 & CISSN & Coarse phase+State minus Coarse phase & miss & 0.0048 & [-0.0041, 0.0128] \\
\bottomrule
\end{tabular}
\end{center}
\begin{center}
\begin{tabular}{lrlllrl}
\toprule
Dataset & $H$ & Model & Comparison & Metric & $\Delta$ & 95\% CI \\
\midrule
Weather & 336 & CISSN & State/Flat paired minus 1 & winkler & -0.0015 & [-0.0070, 0.0032] \\
Weather & 336 & CISSN & Coarse phase+State minus Coarse phase & coverage & -0.0074 & [-0.0088, -0.0058] \\
Weather & 336 & CISSN & Coarse phase+State minus Coarse phase & width & 0.0274 & [0.0205, 0.0355] \\
Weather & 336 & CISSN & Coarse phase+State minus Coarse phase & winkler & 0.0703 & [0.0507, 0.0910] \\
Weather & 336 & CISSN & Coarse phase+State minus Coarse phase & miss & 0.0429 & [0.0255, 0.0611] \\
\bottomrule
\end{tabular}
\end{center}

\endgroup

\clearpage
\section{Per-horizon-step coverage quantiles}
\label{sec:supp_horizon}
The tables summarize the distribution of cellwise coverage across forecast horizon steps $h\in\{1,\dots,H\}$ (minimum, 5th percentile, and median) for each calibrator across $\alpha\in\{0.05,0.10,0.20\}$.

\begingroup\tiny\renewcommand{\arraystretch}{0.88}
\begin{center}
\begin{tabular}{lrllrrrr}
\toprule
Dataset & $H$ & Model & Method & $\alpha$ & Minimum & 5th percentile & Median \\
\midrule
ECL & 96 & CISSN & ACI & 0.05 & 0.9493 & 0.9504 & 0.9532 \\
ECL & 96 & CISSN & Flat full & 0.05 & 0.9361 & 0.9389 & 0.9462 \\
ECL & 96 & CISSN & Flat paired & 0.05 & 0.9378 & 0.9410 & 0.9480 \\
ECL & 96 & CISSN & Flat scaled & 0.05 & 0.9105 & 0.9140 & 0.9224 \\
ECL & 96 & CISSN & Phase & 0.05 & 0.9312 & 0.9349 & 0.9426 \\
ECL & 96 & CISSN & Coarse phase & 0.05 & 0.9281 & 0.9316 & 0.9382 \\
ECL & 96 & CISSN & Coarse phase+State & 0.05 & 0.9277 & 0.9298 & 0.9355 \\
\bottomrule
\end{tabular}
\end{center}
\begin{center}
\begin{tabular}{lrllrrrr}
\toprule
Dataset & $H$ & Model & Method & $\alpha$ & Minimum & 5th percentile & Median \\
\midrule
ECL & 336 & CISSN & ACI & 0.05 & 0.9446 & 0.9471 & 0.9524 \\
ECL & 336 & CISSN & Flat full & 0.05 & 0.9287 & 0.9341 & 0.9415 \\
ECL & 336 & CISSN & Flat paired & 0.05 & 0.9277 & 0.9330 & 0.9416 \\
ECL & 336 & CISSN & Flat scaled & 0.05 & 0.9003 & 0.9057 & 0.9161 \\
ECL & 336 & CISSN & Phase & 0.05 & 0.9171 & 0.9243 & 0.9330 \\
ECL & 336 & CISSN & Coarse phase & 0.05 & 0.9144 & 0.9221 & 0.9317 \\
ECL & 336 & CISSN & Coarse phase+State & 0.05 & 0.9171 & 0.9216 & 0.9305 \\
\bottomrule
\end{tabular}
\end{center}
\begin{center}
\begin{tabular}{lrllrrrr}
\toprule
Dataset & $H$ & Model & Method & $\alpha$ & Minimum & 5th percentile & Median \\
\midrule
Solar & 96 & CISSN & ACI & 0.05 & 0.9350 & 0.9356 & 0.9388 \\
Solar & 96 & CISSN & Flat full & 0.05 & 0.9047 & 0.9062 & 0.9200 \\
Solar & 96 & CISSN & Flat paired & 0.05 & 0.9065 & 0.9081 & 0.9176 \\
Solar & 96 & CISSN & Flat scaled & 0.05 & 0.9110 & 0.9127 & 0.9218 \\
Solar & 96 & CISSN & Phase & 0.05 & 0.8784 & 0.8822 & 0.8956 \\
Solar & 96 & CISSN & Coarse phase & 0.05 & 0.8678 & 0.8706 & 0.8932 \\
Solar & 96 & CISSN & Coarse phase+State & 0.05 & 0.8627 & 0.8670 & 0.8927 \\
\bottomrule
\end{tabular}
\end{center}
\begin{center}
\begin{tabular}{lrllrrrr}
\toprule
Dataset & $H$ & Model & Method & $\alpha$ & Minimum & 5th percentile & Median \\
\midrule
Solar & 336 & CISSN & ACI & 0.05 & 0.9245 & 0.9265 & 0.9335 \\
Solar & 336 & CISSN & Flat full & 0.05 & 0.8729 & 0.8769 & 0.8999 \\
Solar & 336 & CISSN & Flat paired & 0.05 & 0.8698 & 0.8754 & 0.9006 \\
Solar & 336 & CISSN & Flat scaled & 0.05 & 0.8721 & 0.8778 & 0.9026 \\
Solar & 336 & CISSN & Phase & 0.05 & 0.8320 & 0.8561 & 0.8924 \\
Solar & 336 & CISSN & Coarse phase & 0.05 & 0.8193 & 0.8464 & 0.8888 \\
Solar & 336 & CISSN & Coarse phase+State & 0.05 & 0.8240 & 0.8434 & 0.8867 \\
\bottomrule
\end{tabular}
\end{center}

\begin{center}
\begin{tabular}{lrllrrrr}
\toprule
Dataset & $H$ & Model & Method & $\alpha$ & Minimum & 5th percentile & Median \\
\midrule
ETTh2 & 96 & CISSN & ACI & 0.05 & 0.9229 & 0.9241 & 0.9287 \\
ETTh2 & 96 & CISSN & Flat full & 0.05 & 0.9933 & 0.9945 & 0.9967 \\
ETTh2 & 96 & CISSN & Flat paired & 0.05 & 0.9463 & 0.9502 & 0.9588 \\
ETTh2 & 96 & CISSN & Flat scaled & 0.05 & 0.9721 & 0.9740 & 0.9776 \\
ETTh2 & 96 & CISSN & Phase & 0.05 & 0.9795 & 0.9809 & 0.9841 \\
ETTh2 & 96 & CISSN & Coarse phase & 0.05 & 0.9499 & 0.9524 & 0.9599 \\
ETTh2 & 96 & CISSN & Coarse phase+State & 0.05 & 0.9396 & 0.9415 & 0.9534 \\
ETTh2 & 96 & CISSN & Phase+State & 0.05 & 0.9777 & 0.9780 & 0.9818 \\
ETTh2 & 96 & CISSN & State & 0.05 & 0.9430 & 0.9434 & 0.9514 \\
ETTh2 & 96 & CISSN & ACI & 0.10 & 0.8747 & 0.8753 & 0.8796 \\
ETTh2 & 96 & CISSN & Flat full & 0.10 & 0.9652 & 0.9741 & 0.9796 \\
ETTh2 & 96 & CISSN & Flat paired & 0.10 & 0.9017 & 0.9043 & 0.9124 \\
ETTh2 & 96 & CISSN & Flat scaled & 0.10 & 0.9370 & 0.9392 & 0.9484 \\
ETTh2 & 96 & CISSN & Phase & 0.10 & 0.9182 & 0.9204 & 0.9268 \\
ETTh2 & 96 & CISSN & Coarse phase & 0.10 & 0.9009 & 0.9028 & 0.9099 \\
ETTh2 & 96 & CISSN & Coarse phase+State & 0.10 & 0.8867 & 0.8893 & 0.8981 \\
ETTh2 & 96 & CISSN & Phase+State & 0.10 & 0.9177 & 0.9202 & 0.9285 \\
ETTh2 & 96 & CISSN & State & 0.10 & 0.8873 & 0.8892 & 0.9003 \\
ETTh2 & 96 & CISSN & ACI & 0.20 & 0.7813 & 0.7817 & 0.7844 \\
ETTh2 & 96 & CISSN & Flat full & 0.20 & 0.8577 & 0.8651 & 0.8844 \\
ETTh2 & 96 & CISSN & Flat paired & 0.20 & 0.7985 & 0.8003 & 0.8151 \\
ETTh2 & 96 & CISSN & Flat scaled & 0.20 & 0.8479 & 0.8506 & 0.8651 \\
ETTh2 & 96 & CISSN & Phase & 0.20 & 0.7880 & 0.7933 & 0.8149 \\
ETTh2 & 96 & CISSN & Coarse phase & 0.20 & 0.7904 & 0.7936 & 0.8131 \\
ETTh2 & 96 & CISSN & Coarse phase+State & 0.20 & 0.7853 & 0.7905 & 0.8039 \\
ETTh2 & 96 & CISSN & Phase+State & 0.20 & 0.8068 & 0.8102 & 0.8277 \\
ETTh2 & 96 & CISSN & State & 0.20 & 0.7940 & 0.7956 & 0.8049 \\
\bottomrule
\end{tabular}
\end{center}
\begin{center}
\begin{tabular}{lrllrrrr}
\toprule
Dataset & $H$ & Model & Method & $\alpha$ & Minimum & 5th percentile & Median \\
\midrule
ETTh2 & 336 & CISSN & ACI & 0.05 & 0.8867 & 0.8925 & 0.9007 \\
ETTh2 & 336 & CISSN & Flat full & 0.05 & 0.9941 & 0.9947 & 0.9972 \\
ETTh2 & 336 & CISSN & Flat paired & 0.05 & 0.9264 & 0.9462 & 0.9560 \\
ETTh2 & 336 & CISSN & Flat scaled & 0.05 & 0.9558 & 0.9725 & 0.9781 \\
ETTh2 & 336 & CISSN & Phase & 0.05 & 0.9455 & 0.9668 & 0.9754 \\
ETTh2 & 336 & CISSN & Coarse phase & 0.05 & 0.9205 & 0.9371 & 0.9519 \\
ETTh2 & 336 & CISSN & Coarse phase+State & 0.05 & 0.9135 & 0.9258 & 0.9402 \\
\bottomrule
\end{tabular}
\end{center}
\begin{center}
\begin{tabular}{lrllrrrr}
\toprule
Dataset & $H$ & Model & Method & $\alpha$ & Minimum & 5th percentile & Median \\
\midrule
Exchange & 96 & CISSN & ACI & 0.05 & 0.9046 & 0.9222 & 0.9439 \\
Exchange & 96 & CISSN & Flat full & 0.05 & 0.9763 & 0.9803 & 0.9907 \\
Exchange & 96 & CISSN & Flat paired & 0.05 & 0.9143 & 0.9283 & 0.9611 \\
Exchange & 96 & CISSN & Flat scaled & 0.05 & 0.8804 & 0.8941 & 0.9416 \\
Exchange & 96 & CISSN & Phase & 0.05 & 0.9222 & 0.9382 & 0.9664 \\
Exchange & 96 & CISSN & Coarse phase & 0.05 & 0.9186 & 0.9338 & 0.9645 \\
Exchange & 96 & CISSN & Coarse phase+State & 0.05 & 0.8998 & 0.9114 & 0.9348 \\
\bottomrule
\end{tabular}
\end{center}
\begin{center}
\begin{tabular}{lrllrrrr}
\toprule
Dataset & $H$ & Model & Method & $\alpha$ & Minimum & 5th percentile & Median \\
\midrule
Exchange & 336 & CISSN & ACI & 0.05 & 0.9252 & 0.9418 & 0.9791 \\
Exchange & 336 & CISSN & Flat full & 0.05 & 0.9842 & 0.9879 & 0.9917 \\
Exchange & 336 & CISSN & Flat paired & 0.05 & 0.9513 & 0.9643 & 0.9895 \\
Exchange & 336 & CISSN & Flat scaled & 0.05 & 0.9580 & 0.9705 & 0.9910 \\
Exchange & 336 & CISSN & Phase & 0.05 & 0.9571 & 0.9692 & 0.9908 \\
Exchange & 336 & CISSN & Coarse phase & 0.05 & 0.9548 & 0.9671 & 0.9902 \\
Exchange & 336 & CISSN & Coarse phase+State & 0.05 & 0.9435 & 0.9519 & 0.9820 \\
\bottomrule
\end{tabular}
\end{center}
\begin{center}
\begin{tabular}{lrllrrrr}
\toprule
Dataset & $H$ & Model & Method & $\alpha$ & Minimum & 5th percentile & Median \\
\midrule
Weather & 96 & CISSN & ACI & 0.05 & 0.9332 & 0.9335 & 0.9360 \\
Weather & 96 & CISSN & Flat full & 0.05 & 0.9652 & 0.9660 & 0.9688 \\
Weather & 96 & CISSN & Flat paired & 0.05 & 0.9703 & 0.9706 & 0.9717 \\
Weather & 96 & CISSN & Flat scaled & 0.05 & 0.9785 & 0.9792 & 0.9807 \\
Weather & 96 & CISSN & Phase & 0.05 & 0.9725 & 0.9728 & 0.9765 \\
Weather & 96 & CISSN & Coarse phase & 0.05 & 0.9634 & 0.9639 & 0.9653 \\
Weather & 96 & CISSN & Coarse phase+State & 0.05 & 0.9598 & 0.9600 & 0.9615 \\
\bottomrule
\end{tabular}
\end{center}
\begin{center}
\begin{tabular}{lrllrrrr}
\toprule
Dataset & $H$ & Model & Method & $\alpha$ & Minimum & 5th percentile & Median \\
\midrule
Weather & 336 & CISSN & ACI & 0.05 & 0.9054 & 0.9062 & 0.9137 \\
Weather & 336 & CISSN & Flat full & 0.05 & 0.9526 & 0.9535 & 0.9621 \\
Weather & 336 & CISSN & Flat paired & 0.05 & 0.9555 & 0.9561 & 0.9670 \\
Weather & 336 & CISSN & Flat scaled & 0.05 & 0.9698 & 0.9700 & 0.9788 \\
Weather & 336 & CISSN & Phase & 0.05 & 0.9625 & 0.9641 & 0.9744 \\
Weather & 336 & CISSN & Coarse phase & 0.05 & 0.9496 & 0.9509 & 0.9613 \\
Weather & 336 & CISSN & Coarse phase+State & 0.05 & 0.9465 & 0.9478 & 0.9559 \\
\bottomrule
\end{tabular}
\end{center}

\endgroup

\end{document}